\documentclass[runningheads]{llncs}
\usepackage[T1]{fontenc}
\usepackage{lmodern}
\usepackage{graphicx}
\usepackage{amsmath,amssymb}
\usepackage{booktabs}
\usepackage{array}
\usepackage{adjustbox}
\usepackage{placeins}
\usepackage{multirow}
\usepackage{tikz}
\usetikzlibrary{arrows.meta,positioning,fit}
\usepackage{microtype}
\usepackage[hidelinks]{hyperref}



\newcommand{\auClipAll}{85.3}
\newcommand{\auClipBAll}{84.3}
\newcommand{\auClipBNoSib}{84.3}
\newcommand{\auClipBSib}{84.3}

\newcommand{\auClipNoSib}{85.4}
\newcommand{\auClipSib}{84.5}

\newcommand{\auGAll}{84.4}
\newcommand{\auGNoSib}{84.3}
\newcommand{\auGSib}{84.7}

\newcommand{\auLgClipAll}{84.9}
\newcommand{\auLgClipBAll}{84.7}
\newcommand{\auLgClipBNoSib}{85.1}
\newcommand{\auLgClipBSib}{82.2}

\newcommand{\auLgClipNoSib}{85.3}
\newcommand{\auLgClipSib}{82.3}

\newcommand{\auLgGAll}{85.0}
\newcommand{\auLgGNoSib}{85.0}
\newcommand{\auLgGSib}{85.2}

\newcommand{\auLoraAll}{84.1}
\newcommand{\auLoraNoSib}{84.0}
\newcommand{\auLoraSib}{84.7}

\newcommand{\auMapOverlap}{0}
\newcommand{\auMapTest}{772}
\newcommand{\auMapTrain}{3{,}077}
\newcommand{\auNoSibN}{674}
\newcommand{\auScore}{0.984}
\newcommand{\auSibN}{111}
\newcommand{\auSibShare}{14.1}
\newcommand{\auSnAll}{80.4}
\newcommand{\auSnNoSib}{79.3}
\newcommand{\auSnSib}{87.1}

\newcommand{\auSplitFrozenAll}{82.6}
\newcommand{\auSplitFrozenNoSib}{83.3}
\newcommand{\auSplitFrozenSib}{78.4}

\newcommand{\cHunCCent}{85.2}
\newcommand{\cHunCFour}{60.6}

\newcommand{\cHunCTwo}{70.6}
\newcommand{\cHunGCent}{93.3}
\newcommand{\cHunGFour}{86.8}

\newcommand{\cHunGTwo}{83.4}

\newcommand{\cTenGFour}{97.2}

\newcommand{\cTenGSoloQ}{85.6}
\newcommand{\cTenGTwo}{95.2}
\newcommand{\cmpOneBit}{82.9}

\newcommand{\comboGL}{86.2}
\newcommand{\comboLB}{86.6}
\newcommand{\dpFullEight}{52.6}

\newcommand{\dpFullSsf}{61.7}
\newcommand{\dpSfEight}{59.5}

\newcommand{\dpSfSsf}{74.9}
\newcommand{\dpStEight}{62.1}

\newcommand{\dpStSsf}{77.1}

\newcommand{\ensGainClip}{-0.1}
\newcommand{\ensGainClipB}{0.2}
\newcommand{\ensGainLora}{2.7}
\newcommand{\ensGainSn}{1.2}

\newcommand{\fullAcc}{84.2}

\newcommand{\fzGapViewsB}{4.8}
\newcommand{\fzGapViewsCb}{1.2}
\newcommand{\fzLoraOverBest}{3.2}
\newcommand{\fzLoraOverBestNBHi}{7.6}
\newcommand{\fzLoraOverBestNBLo}{-1.3}
\newcommand{\fzLoraOverBestNBp}{0.12}
\newcommand{\fzLoraOverBestSd}{2.2}
\newcommand{\fzLoraOverBestWins}{5}

\newcommand{\fzViewsB}{58.9}
\newcommand{\fzViewsCb}{58.5}

\newcommand{\gdAeDrop}{0.3}

\newcommand{\gdAeLinkOneZeroZero}{97.7}

\newcommand{\gdNatDrop}{7.1}

\newcommand{\gdNatLinkThreeOneFourTwo}{8.2}

\newcommand{\gdPcaDrop}{1.1}

\newcommand{\gdPcaLinkOneZeroZero}{96.2}

\newcommand{\gdPlainAcc}{85.3}

\newcommand{\gdRotAcc}{85.3}

\newcommand{\gdRotCosOneZeroZeroZero}{1.00}

\newcommand{\gdRotCosZero}{0.78}

\newcommand{\gdRotLinkZero}{1.1}

\newcommand{\gdSplitCosOneZeroZeroZero}{0.96}

\newcommand{\gdSplitDrop}{1.6}

\newcommand{\gdSplitLinkOneZeroZero}{83.4}
\newcommand{\gdSplitLinkOneZeroZeroZero}{98.0}

\newcommand{\giCosMean}{0.85}
\newcommand{\giLink}{100.0}

\newcommand{\giMilkChanceFone}{14.3}

\newcommand{\giMilkClinLabFone}{10.9}

\newcommand{\giMilkClinRealFone}{48.8}

\newcommand{\giMilkClinReidTen}{1.7}

\newcommand{\giMilkDermLabFone}{10.7}

\newcommand{\giMilkDermRealFone}{50.2}

\newcommand{\giMilkDermReidTen}{6.7}
\newcommand{\giMilkN}{120}
\newcommand{\giMilkNGal}{5{,}240}

\newcommand{\giVbBestLabFone}{49.5}

\newcommand{\giVbBestPsnr}{20.4}
\newcommand{\giVbBestReid}{1.9}
\newcommand{\giVbBestReidTen}{13.1}
\newcommand{\giVbChance}{0.13}
\newcommand{\giVbChanceFone}{25.0}
\newcommand{\giVbChanceTen}{1.3}

\newcommand{\giVbClipLabFone}{41.2}

\newcommand{\giVbClipReid}{5.0}

\newcommand{\giVbLabFone}{44.9}

\newcommand{\giVbN}{160}
\newcommand{\giVbNTest}{785}

\newcommand{\giVbNnLabFone}{65.8}

\newcommand{\giVbNnReid}{15.0}
\newcommand{\giVbNnReidTen}{47.5}

\newcommand{\giVbOffLabFone}{19.5}

\newcommand{\giVbPixReid}{0.6}
\newcommand{\giVbPsnr}{13.1}

\newcommand{\giVbRealFone}{65.0}
\newcommand{\giVbReid}{3.1}
\newcommand{\giVbReidTen}{12.5}
\newcommand{\giftBestClip}{0.85}

\newcommand{\giftGuidGrid}{1.5, 3, 6, 10}
\newcommand{\giftLocs}{2{,}942}
\newcommand{\giftMinutes}{60}
\newcommand{\giftNBest}{4}

\newcommand{\giftOffClip}{0.63}
\newcommand{\giftPairs}{47{,}072}
\newcommand{\giftSize}{256}
\newcommand{\giftSteps}{2{,}882}

\newcommand{\hcMilkFullH}{102}
\newcommand{\hcMilkFullUnwH}{52}
\newcommand{\hcMilkFullUp}{971.62\,MiB}

\newcommand{\hcMilkServer}{12}

\newcommand{\hcVbSfExpand}{62}
\newcommand{\hcVbSfN}{2{,}670}
\newcommand{\hcVbSfPlain}{334\,KiB}

\newcommand{\hcVbSfServerH}{13.8}
\newcommand{\hcVbSfUp}{20.21\,MiB}

\newcommand{\hcVbStCtCt}{101}

\newcommand{\hcVbStServerH}{0.9}

\newcommand{\heCHundredSfLin}{76.7}
\newcommand{\heCHundredSfMlp}{77.2}

\newcommand{\heSelMax}{1.1}
\newcommand{\heSelN}{22}

\newcommand{\heVbCRidgeSf}{82.1}
\newcommand{\heVbCRidgeSt}{78.6}

\newcommand{\heVbGMlp}{84.3}

\newcommand{\heVbGRidgeSf}{79.4}
\newcommand{\heVbGRidgeSt}{76.9}
\newcommand{\heVbGRidgeTf}{82.7}

\newcommand{\heworldstratipccMlp}{56.1}

\newcommand{\heworldstratipccRidgeFull}{57.5}

\newcommand{\holmN}{8}

\newcommand{\invBestPCAst}{23.0}
\newcommand{\invBestPCAstReidLoc}{0.6}

\newcommand{\invChanceLoc}{0.13}
\newcommand{\invChanceLocTen}{1.3}

\newcommand{\invColour}{27.0}

\newcommand{\invColourReidLoc}{6.3}
\newcommand{\invColourReidLocTen}{21.5}
\newcommand{\invColourTrainMse}{0.0054}

\newcommand{\invEpochs}{40}
\newcommand{\invFull}{25.2}
\newcommand{\invFullReid}{1.78}
\newcommand{\invFullReidLoc}{3.8}
\newcommand{\invFullReidLocTen}{19.1}
\newcommand{\invFullTrainMse}{0.0012}
\newcommand{\invGainLong}{0.2}

\newcommand{\invLinFull}{24.5}

\newcommand{\invMean}{19.0}
\newcommand{\invNLoc}{785}
\newcommand{\invNN}{21.2}

\newcommand{\invShortEpochs}{15}
\newcommand{\lgClipAcc}{84.9}
\newcommand{\lgClipBAcc}{84.7}

\newcommand{\lgGAcc}{85.0}

\newcommand{\lkBicubic}{99.2}

\newcommand{\lkClip}{55.9}

\newcommand{\lkClipParty}{88.3}

\newcommand{\lkDup}{12}
\newcommand{\lkEightbit}{98.4}

\newcommand{\lkN}{12{,}560}
\newcommand{\lkSame}{100.0}

\newcommand{\majVB}{59.9}

\newcommand{\mfCCat}{57.0}

\newcommand{\mfCLate}{59.0}

\newcommand{\mfGBoth}{19.9}

\newcommand{\mfGCat}{57.3}

\newcommand{\mfGDerm}{56.7}

\newcommand{\mfGIndep}{12.3}
\newcommand{\mfGLate}{59.6}

\newcommand{\mfGMLate}{60.8}

\newcommand{\milkCBoth}{57.0}

\newcommand{\milkCDerm}{54.1}

\newcommand{\milkGBoth}{57.3}

\newcommand{\milkGClin}{51.1}

\newcommand{\milkGDerm}{56.7}

\newcommand{\milkGHalves}{52.1}

\newcommand{\milkMeta}{27.8}
\newcommand{\milkN}{5{,}240}

\newcommand{\missHTwelveZ}{76.9}

\newcommand{\missZeroEightZ}{65.5}
\newcommand{\missZeroTwelveM}{77.4}
\newcommand{\missZeroTwelveZ}{59.9}

\newcommand{\mnGFour}{94.3}

\newcommand{\mrCCat}{57.0}
\newcommand{\mrCCatSampled}{59.5}

\newcommand{\mrCLateViews}{59.3}

\newcommand{\mrCPairD}{2.2}
\newcommand{\mrCPairS}{2.0}
\newcommand{\mrCPairW}{4}
\newcommand{\mrCPca}{55.6}
\newcommand{\mrGCat}{57.3}

\newcommand{\mrGLateHalf}{59.8}
\newcommand{\mrGLateViews}{60.5}

\newcommand{\mrGPairD}{2.4}
\newcommand{\mrGPairS}{0.7}
\newcommand{\mrGPairW}{5}
\newcommand{\mrGPca}{57.1}
\newcommand{\mrMCat}{55.9}

\newcommand{\mrMLateViews}{59.8}

\newcommand{\mrMPairD}{2.2}
\newcommand{\mrMPairS}{1.2}
\newcommand{\mrMPairW}{5}
\newcommand{\mrMPca}{54.5}
\newcommand{\mrStopMax}{3.4}
\newcommand{\mrStopMin}{0.7}
\newcommand{\mrStopN}{8}
\newcommand{\mrWdMax}{2.8}
\newcommand{\mrWdMin}{0.4}
\newcommand{\mrWlossDropMax}{3.0}
\newcommand{\natAcc}{77.5}

\newcommand{\nnPubAll}{78.2}

\newcommand{\nnPubIsSib}{35.1}
\newcommand{\nnPubNoSib}{77.7}
\newcommand{\nnPubSib}{81.4}
\newcommand{\pairDiff}{0.4}
\newcommand{\pairHi}{2.7}
\newcommand{\pairLo}{-1.9}
\newcommand{\pairLoraHeadDiff}{1.9}
\newcommand{\pairLoraHeadHi}{4.5}
\newcommand{\pairLoraHeadLo}{-0.5}

\newcommand{\pairSnClipBDiff}{3.2}
\newcommand{\pairSnClipBHi}{6.1}
\newcommand{\pairSnClipBLo}{0.3}

\newcommand{\pairSnClipBNoSibDiff}{4.2}
\newcommand{\pairSnClipBNoSibHi}{7.4}
\newcommand{\pairSnClipBNoSibLo}{1.0}

\newcommand{\pairSnClipDiff}{3.6}
\newcommand{\pairSnClipHi}{6.5}
\newcommand{\pairSnClipLo}{0.6}

\newcommand{\pairSnClipNoSibDiff}{4.7}
\newcommand{\pairSnClipNoSibHi}{8.0}
\newcommand{\pairSnClipNoSibLo}{1.5}

\newcommand{\pairSnGDiff}{2.5}
\newcommand{\pairSnGHi}{5.5}
\newcommand{\pairSnGLo}{-0.4}

\newcommand{\pairSnGNoSibDiff}{3.6}
\newcommand{\pairSnGNoSibHi}{6.8}
\newcommand{\pairSnGNoSibLo}{0.4}

\newcommand{\pairSnLgClipBDiff}{4.2}
\newcommand{\pairSnLgClipBHi}{7.1}
\newcommand{\pairSnLgClipBLo}{1.3}

\newcommand{\pairSnLgClipBNoSibDiff}{5.2}
\newcommand{\pairSnLgClipBNoSibHi}{8.3}
\newcommand{\pairSnLgClipBNoSibLo}{2.1}

\newcommand{\pairSnLgClipDiff}{3.8}
\newcommand{\pairSnLgClipHi}{6.9}
\newcommand{\pairSnLgClipLo}{0.8}

\newcommand{\pairSnLgClipNoSibDiff}{5.0}
\newcommand{\pairSnLgClipNoSibHi}{8.3}
\newcommand{\pairSnLgClipNoSibLo}{1.8}

\newcommand{\pairSnLgGDiff}{3.8}
\newcommand{\pairSnLgGHi}{6.8}
\newcommand{\pairSnLgGLo}{0.9}

\newcommand{\pairSnLgGNoSibDiff}{4.9}
\newcommand{\pairSnLgGNoSibHi}{8.0}
\newcommand{\pairSnLgGNoSibLo}{1.8}

\newcommand{\pairSnLoraDiff}{5.1}
\newcommand{\pairSnLoraHi}{8.2}
\newcommand{\pairSnLoraLo}{2.0}

\newcommand{\pairSnLoraNoSibDiff}{5.8}
\newcommand{\pairSnLoraNoSibHi}{9.1}
\newcommand{\pairSnLoraNoSibLo}{2.5}

\newcommand{\pairSnSplitFrozenDiff}{2.5}
\newcommand{\pairSnSplitFrozenHi}{5.6}
\newcommand{\pairSnSplitFrozenLo}{-0.5}

\newcommand{\pairSnSplitFrozenNoSibDiff}{4.6}
\newcommand{\pairSnSplitFrozenNoSibHi}{8.0}
\newcommand{\pairSnSplitFrozenNoSibLo}{1.3}

\newcommand{\partiesKAll}{84.2}
\newcommand{\partiesKEight}{83.5}
\newcommand{\partiesKFour}{83.0}

\newcommand{\partiesKTwo}{83.2}

\newcommand{\poolGMean}{84.1}
\newcommand{\poolGPcaConcat}{83.9}
\newcommand{\poolGPcaMean}{77.1}

\newcommand{\poolMissFifteen}{78.8}

\newcommand{\poolMissTwelve}{83.2}

\newcommand{\rEighteenTrainGF}{379}
\newcommand{\reproAcc}{81.1}

\newcommand{\reproStd}{0.5}

\newcommand{\seedLoraMax}{85.9}
\newcommand{\seedLoraMin}{80.6}
\newcommand{\seedPairLoraClipBMax}{1.5}
\newcommand{\seedPairLoraClipBMean}{-0.6}
\newcommand{\seedPairLoraClipBMin}{-4.3}
\newcommand{\seedPairLoraSnMax}{6.1}
\newcommand{\seedPairLoraSnMean}{3.7}
\newcommand{\seedPairLoraSnMin}{-0.8}

\newcommand{\selFiveAcc}{83.9}

\newcommand{\selFiveCfg}{PCA-64, 4-bit}
\newcommand{\selFullAcc}{85.4}
\newcommand{\selFullBytes}{4\,KiB}
\newcommand{\selFullCfg}{PCA-256, 8-bit}
\newcommand{\selTwoAcc}{83.8}

\newcommand{\selTwoCfg}{PCA-32, 4-bit}
\newcommand{\selTwokAcc}{85.6}
\newcommand{\selTwokBytes}{2\,KiB}
\newcommand{\selTwokCfg}{PCA-256, 4-bit}
\newcommand{\soloMax}{83.3}
\newcommand{\soloMean}{80.6}
\newcommand{\soloMin}{78.5}
\newcommand{\splitAllAcc}{77.8}

\newcommand{\splitPTAcc}{81.1}

\newcommand{\splitRGBAcc}{77.7}

\newcommand{\srFrozenB}{57.7}
\newcommand{\srFrozenCb}{50.9}
\newcommand{\srGapB}{5.2}
\newcommand{\srGapCb}{8.6}
\newcommand{\srGapSdB}{2.9}
\newcommand{\srGapSdCb}{1.7}
\newcommand{\srLoraB}{62.9}
\newcommand{\srLoraCb}{59.5}
\newcommand{\srVsHeadB}{+1.5}
\newcommand{\srVsHeadCb}{-4.2}
\newcommand{\srWinsB}{5}
\newcommand{\srWinsCb}{5}
\newcommand{\sslAllAcc}{78.5}

\newcommand{\sunA}{93.5}

\newcommand{\vbClipAcc}{85.2}
\newcommand{\vbClipBAcc}{84.4}
\newcommand{\vbClipBGF}{35}

\newcommand{\vbClipBMin}{0.5}

\newcommand{\vbGGF}{599}

\newcommand{\vbGMin}{4.7}
\newcommand{\vbSplitFrozenAcc}{82.6}

\newcommand{\vbSplitLoraAcc}{84.1}

\newcommand{\vbSplitLoraN}{3}
\newcommand{\vbSplitLoraUp}{480\,KiB}
\newcommand{\wcIpccNeg}{2}
\newcommand{\wcIpccTop}{Water (+7, 58 areas), Wetland (+4, 41 areas), Other (+2, 489 areas)}
\newcommand{\wcLccsNeg}{3}
\newcommand{\wcLccsTop}{Water bodies (+15, 58 areas), Sparse vegetation (tree, shrub, herbaceous cover) (<15\%) (+9, 60 areas), Bare areas (+8, 135 areas)}

\newcommand{\wfIpccBoth}{18.7}

\newcommand{\wfIpccIndep}{6.6}

\newcommand{\wfIpccOracle}{81.3}

\newcommand{\wfIpccSpotTiles}{56.0}

\newcommand{\wfLccsSpotTiles}{38.5}

\newcommand{\wfSmodSpot}{36.4}

\newcommand{\wfSmodSpotCk}{33.9}

\newcommand{\wgIpccA}{+1.9}
\newcommand{\wgIpccAW}{3/5}

\newcommand{\wgIpccTen}{+4.7}
\newcommand{\wgIpccTenW}{5/5}
\newcommand{\wgIpccThree}{+1.8}
\newcommand{\wgIpccThreeW}{4/5}
\newcommand{\wgLccsA}{+4.1}
\newcommand{\wgLccsAW}{5/5}

\newcommand{\wgLccsTen}{+5.1}
\newcommand{\wgLccsTenW}{5/5}
\newcommand{\wgLccsThree}{+1.9}
\newcommand{\wgLccsThreeW}{3/5}
\newcommand{\wgSmodA}{$-$0.9}
\newcommand{\wgSmodAW}{2/5}

\newcommand{\wgSmodTen}{$-$1.8}
\newcommand{\wgSmodTenW}{1/5}

\newcommand{\wpIpccBranch}{$-$1.4}

\newcommand{\wpIpccCentre}{+4.7}
\newcommand{\wpIpccCentreW}{5/5}
\newcommand{\wpIpccFC}{+0.2}

\newcommand{\wpIpccLateCat}{$-$0.6}

\newcommand{\wpIpccLateMean}{+0.6}

\newcommand{\wpIpccPca}{+0.5}

\newcommand{\wpIpccSetCat}{$-$0.6}

\newcommand{\wpIpccStdSolo}{+0.7}
\newcommand{\wpIpccStdSoloW}{2/5}

\newcommand{\wpIpccTilesFus}{+1.0}
\newcommand{\wpIpccTilesFusW}{3/5}

\newcommand{\wpLccsBranch}{$-$0.7}

\newcommand{\wpLccsCentre}{+5.6}
\newcommand{\wpLccsCentreW}{5/5}
\newcommand{\wpLccsFC}{$-$1.2}

\newcommand{\wpLccsLateCat}{$-$0.5}

\newcommand{\wpLccsLateMean}{$-$1.2}

\newcommand{\wpLccsPca}{$-$0.6}

\newcommand{\wpLccsSetCat}{$-$2.6}

\newcommand{\wpLccsTilesFus}{+1.8}
\newcommand{\wpLccsTilesFusW}{4/5}

\newcommand{\wpSmodBranch}{$-$0.2}

\newcommand{\wpSmodCentre}{+6.7}
\newcommand{\wpSmodCentreW}{5/5}

\newcommand{\wpSmodLateCat}{+0.4}

\newcommand{\wpSmodLateMean}{+2.1}
\newcommand{\wpSmodLateMeanW}{5/5}

\newcommand{\wsIpccFus}{56.1}

\newcommand{\wsIpccN}{3{,}925}
\newcommand{\wsIpccSms}{55.4}
\newcommand{\wsIpccSpot}{54.2}

\newcommand{\wsIpccSpotThree}{54.9}

\newcommand{\wsLccsFus}{41.3}

\newcommand{\wsLccsN}{3{,}664}
\newcommand{\wsLccsSms}{39.5}
\newcommand{\wsLccsSpot}{37.2}

\newcommand{\wsLccsSpotThree}{38.8}

\newcommand{\wsSmodFus}{35.5}

\newcommand{\wsSmodSms}{34.7}
\newcommand{\wsSmodSpot}{36.4}

\newcommand{\frMilkBeatNonFound}{52.0}
\newcommand{\frMilkBeatNonFoundBytes}{32\,B}

\newcommand{\frMilkBest}{63.6}
\newcommand{\frMilkBestBytes}{60\,KiB}

\newcommand{\frMilkBestNonFound}{51.4}
\newcommand{\frMilkBestNonFoundBytes}{80\,KiB}

\newcommand{\frMilkBestOneShot}{60.5}
\newcommand{\frMilkBestOneShotBytes}{6\,KiB}

\newcommand{\frMilkGflopsMatchAcc}{55.5}

\newcommand{\frMilkGflopsRatio}{6.2}

\newcommand{\frMilkHeBest}{57.6}

\newcommand{\frMilkKnee}{58.2}
\newcommand{\frMilkKneeBytes}{768\,B}

\newcommand{\frMilkLogitBest}{58.6}

\newcommand{\frMilkLogitBestRef}{57.3}
\newcommand{\frMilkLogitBestRounds}{294}
\newcommand{\frMilkLogitN}{4}
\newcommand{\frMilkLogitNAboveRef}{3}

\newcommand{\frMilkNPareto}{11}

\newcommand{\frMilkRoundsSplitNN}{2{,}020}

\newcommand{\frVbBestNonFoundBytes}{2\,KiB}

\newcommand{\frVbGflopsMatchAcc}{81.8}

\newcommand{\frVbGflopsRatio}{31}

\newcommand{\frVbHeBest}{83.4}

\newcommand{\frVbLogitRoundsMax}{330}
\newcommand{\frVbLogitRoundsMin}{273}
\newcommand{\frVbNPareto}{9}

\newcommand{\frVbNParetoGflops}{7}
\newcommand{\frVbNParetoGflopsNonFound}{2}

\newcommand{\frVbPcaGTwoKiB}{85.6}

\newcommand{\frVbReachSplitNNFoundBytes}{64\,B}

\newcommand{\frVbReachSplitNNResnetBytes}{512\,B}

\newcommand{\frVbResnetTwoKiB}{81.5}

\newcommand{\frVbRoundsSplitNN}{9{,}900}

\providecommand{\flVbClipSnHi}{6.2}
\providecommand{\flVbClipSnLo}{2.4}

\providecommand{\flVbLoraLUp}{-1.2}
\providecommand{\flVbLoraLUpHi}{2.7}
\providecommand{\flVbLoraLUpLo}{-5.1}

\providecommand{\flVbLoraLrUpHi}{2.0}
\providecommand{\flVbLoraLrUpLo}{-0.8}

\providecommand{\flVbPrimSnHi}{3.8}
\providecommand{\flVbPrimSnLo}{-1.0}

\providecommand{\flWsClipVbHi}{8.8}
\providecommand{\flWsClipVbLo}{-3.7}

\providecommand{\flWsLoraLUpHi}{7.8}
\providecommand{\flWsLoraLUpLo}{-6.5}

\providecommand{\giMilkChanceTen}{0.19}
\providecommand{\mdHeadGFOne}{59.0}
\providecommand{\mdHeadGLesFOne}{57.5}
\providecommand{\mdSplitFOne}{63.2}
\providecommand{\mdSplitLesFOne}{63.5}
\providecommand{\mdSplitRFOne}{40.1}
\providecommand{\mdSplitRLesFOne}{39.8}
\providecommand{\mdSplitRinFOne}{53.2}
\providecommand{\mdSplitRinLesFOne}{51.4}

\providecommand{\milkRdSplitMsgs}{1{,}013}
\providecommand{\mkLogitSameEncUpload}{57.3}
\providecommand{\mkNatFOne}{41.0}
\providecommand{\mkSimclrFOne}{46.7}
\providecommand{\mkSixtyFourFOne}{54.0}
\providecommand{\mkSplitRFOne}{39.8}
\providecommand{\rdAdaptOne}{5.6}
\providecommand{\rdAdaptTwo}{4.6}
\providecommand{\rdFrozenDermB}{56.1}
\providecommand{\rdLastFOne}{56.4}

\providecommand{\rdLastRounds}{4}
\providecommand{\rdSecondFrozen}{2.7}
\providecommand{\rdSplitClinOnlyFOne}{54.3}
\providecommand{\rdSplitClinOnlyGap}{9.2}
\providecommand{\rdSplitClinOnlyGapSd}{2.7}
\providecommand{\rdSplitClinOnlyWins}{5}
\providecommand{\rdSplitDermOnlyFOne}{61.8}
\providecommand{\rdSplitDermOnlyGap}{1.7}
\providecommand{\rdSplitDermOnlyGapP}{0.35}
\providecommand{\rdSplitDermOnlyGapSd}{2.2}
\providecommand{\rdSplitDermOnlyOverBest}{1.3}
\providecommand{\rdSplitDermOnlyOverBestP}{0.33}

\providecommand{\rdSplitDermOnlyOverBestWins}{3}
\providecommand{\rdSplitDermOnlyWins}{4}
\providecommand{\rdSplitFOne}{63.5}
\providecommand{\rdZeroFOne}{56.2}
\providecommand{\sfClipAcc}{82.3}
\providecommand{\sfClipDelta}{4.3}

\providecommand{\sfClipHi}{5.5}
\providecommand{\sfClipLo}{3.1}
\providecommand{\sfClipMatchDelta}{4.2}
\providecommand{\sfClipMatchHi}{5.4}
\providecommand{\sfClipMatchLo}{3.0}

\providecommand{\sfGridTwokKiB}{17.0}
\providecommand{\sfGridTwokN}{24}
\providecommand{\sfNSites}{3{,}463}
\providecommand{\sfNUnmatched}{78}
\providecommand{\sfNestSfAcc}{79.4}

\providecommand{\sfPrimAcc}{79.5}
\providecommand{\sfPrimDelta}{1.4}
\providecommand{\sfPrimDeltaFOne}{-0.8}

\providecommand{\sfPrimFOneHi}{0.7}
\providecommand{\sfPrimFOneLo}{-2.6}
\providecommand{\sfPrimHi}{2.6}
\providecommand{\sfPrimLo}{0.2}
\providecommand{\sfSnAcc}{78.0}

\providecommand{\sfTwokAcc}{82.1}

\providecommand{\sfTwokFixAcc}{82.2}

\providecommand{\sxLgClipAcc}{81.0}

\providecommand{\sxLgClipMsgs}{226}
\providecommand{\sxLgGAcc}{80.6}

\providecommand{\sxLoraAcc}{78.6}
\providecommand{\sxLoraDelta}{0.6}
\providecommand{\sxLoraHi}{2.1}
\providecommand{\sxLoraLAcc}{81.1}
\providecommand{\sxLoraLDelta}{3.1}
\providecommand{\sxLoraLHi}{4.5}
\providecommand{\sxLoraLLo}{1.6}
\providecommand{\sxLoraLMsgs}{1{,}698}

\providecommand{\sxLoraLVsUpAbs}{1.2}
\providecommand{\sxLoraLVsUpFOne}{1.8}
\providecommand{\sxLoraLVsUpFOneHi}{4.7}
\providecommand{\sxLoraLVsUpFOneLo}{-1.0}
\providecommand{\sxLoraLVsUpHi}{-0.2}
\providecommand{\sxLoraLVsUpLo}{-2.3}
\providecommand{\sxLoraLo}{-0.9}
\providecommand{\sxLoraLrAcc}{82.9}

\providecommand{\sxLoraLrMsgs}{849}
\providecommand{\sxLoraLrVsUp}{0.6}

\providecommand{\sxLoraLrVsUpFOne}{0.0}
\providecommand{\sxLoraLrVsUpFOneHi}{1.3}
\providecommand{\sxLoraLrVsUpFOneLo}{-1.2}
\providecommand{\sxLoraLrVsUpHi}{1.4}
\providecommand{\sxLoraLrVsUpLo}{-0.2}

\providecommand{\sxNatAcc}{75.3}
\providecommand{\sxNatDelta}{-2.8}
\providecommand{\sxNatHi}{-1.7}
\providecommand{\sxNatLo}{-3.9}
\providecommand{\sxRinAcc}{76.6}
\providecommand{\sxRinDelta}{-1.4}
\providecommand{\sxRinHi}{0.0}
\providecommand{\sxRinLo}{-2.8}
\providecommand{\sxRinMsgs}{6{,}756}

\providecommand{\sxSimclrAcc}{76.4}
\providecommand{\sxSimclrDelta}{-1.6}
\providecommand{\sxSimclrHi}{-0.3}
\providecommand{\sxSimclrLo}{-2.8}

\providecommand{\wpBestSingleFOne}{58.2}

\providecommand{\wpClipBFOne}{54.9}

\providecommand{\wpClipLDAcc}{-1.1}
\providecommand{\wpClipLDAccHi}{0.4}
\providecommand{\wpClipLDAccLo}{-2.6}
\providecommand{\wpClipLDFOne}{3.2}
\providecommand{\wpClipLDFOneHi}{7.2}
\providecommand{\wpClipLDFOneLo}{-1.2}
\providecommand{\wpClipLFOne}{58.5}
\providecommand{\wpClipLFOneFoldMean}{57.9}

\providecommand{\wpFixTwokFOne}{57.2}

\providecommand{\wpLogitsFOne}{58.6}

\providecommand{\wpLogitsVsUpFOne}{0.0}

\providecommand{\wpLogitsVsUpFOneHi}{1.6}
\providecommand{\wpLogitsVsUpFOneLo}{-1.6}
\providecommand{\wpLoraAcc}{74.7}

\providecommand{\wpLoraFOne}{56.3}
\providecommand{\wpLoraKiB}{71}
\providecommand{\wpLoraLAcc}{76.3}

\providecommand{\wpLoraLFOne}{58.9}

\providecommand{\wpLoraLVsUpFOne}{0.4}

\providecommand{\wpLoraLVsUpFOneHi}{3.2}
\providecommand{\wpLoraLVsUpFOneLo}{-2.7}
\providecommand{\wpLoraMsgs}{758}

\providecommand{\wpLoraVsUpFOne}{-2.2}

\providecommand{\wpLoraVsUpFOneHi}{0.2}
\providecommand{\wpLoraVsUpFOneLo}{-4.7}

\providecommand{\wpNSites}{3{,}446}

\providecommand{\wpNatFOne}{53.2}

\providecommand{\wpNestedFOne}{56.6}

\providecommand{\wpNestedTwoFiveSixFOne}{58.0}

\providecommand{\wpNestedTwokFOne}{58.4}

\providecommand{\wpSimclrFOne}{52.7}

\providecommand{\wpSplitRFOne}{50.0}

\providecommand{\wpSplitRinFOne}{49.3}

\providecommand{\wpSplitVbAcc}{76.8}

\providecommand{\wpSplitVbFOne}{55.3}
\providecommand{\wpSplitVbKiB}{201}
\providecommand{\wpSplitVbMsgs}{9{,}860}

\providecommand{\wpStwoFOne}{58.6}
\newcommand{\scFaugVbBAcc}{80.5}

\newcommand{\scFaugVbBLoraDelta}{-1.9}

\newcommand{\scFaugVbLTenAcc}{82.2}

\newcommand{\scFaugVbLTenLoraDelta}{-1.1}
\newcommand{\scFaugVbLFiveAcc}{82.3}

\newcommand{\scFaugVbLFiveLoraDelta}{+0.6}
\newcommand{\scFaugVbLFiveLoraCiLo}{0.03}
\newcommand{\scFaugVbLFiveLoraCiHi}{1.2}
\newcommand{\scFaugVbLFiveLoraNbPOp}{=0.332}
\newcommand{\scFaugVbMaxVsUpAbs}{0.1}

\newcommand{\scFaugWsBVsUpAcc}{-0.8}
\newcommand{\scFaugWsBLoraDeltaAcc}{+2.2}
\newcommand{\scFaugWsBLoraDeltaFOne}{+1.8}
\newcommand{\scFaugWsBLoraFOneCi}{[-1.2, 4.7]}
\newcommand{\scFaugWsBLoraNbPOp}{=0.063}

\newcommand{\scFaugWsLVsUpAcc}{-1.4}
\newcommand{\scFaugWsLLoraDeltaAcc}{+1.9}
\newcommand{\scFaugWsLLoraDeltaFOne}{+1.9}
\newcommand{\scFaugWsLLoraFOneCi}{[-0.2, 4.1]}
\newcommand{\scFaugWsLLoraNbPOp}{=0.113}

\newcommand{\scCommMlSpFOne}{60.9}

\newcommand{\scCommMlSpMsgs}{1{,}010}
\newcommand{\scCommMlSpKiB}{70.0}
\newcommand{\scCommMlPbTwoFOne}{63.1}

\newcommand{\scCommMlPbTwoMsgs}{510}
\newcommand{\scCommMlPbTwoKiB}{40.0}
\newcommand{\scCommMlPbFiveFOne}{54.3}

\newcommand{\scCommMlCqBiFOne}{61.8}

\newcommand{\scCommMlCqBiKiB}{17.9}
\newcommand{\scCommMlCqBiFiveFOne}{55.9}

\newcommand{\scCommMlCqBiFiveKiB}{5.6}
\newcommand{\scCommMlBiRatio}{3.9}

\newcommand{\scCommMlPbTwoVsUp}{+4.1}
\newcommand{\scCommMlPbTwoVsUpPOp}{=0.004}
\newcommand{\scCommMlPbTwoVsSp}{+2.1}
\newcommand{\scCommMlPbTwoVsSpPOp}{=0.329}
\newcommand{\scCommMlCqBiVsSp}{+0.9}

\newcommand{\scCommFrMilkGBiFiveFOne}{57.4}
\newcommand{\scCommFrMilkGSpFOne}{53.6}
\newcommand{\scCommFrMilkGRatio}{12}
\newcommand{\scSslPlainFOne}{63.0}
\newcommand{\scSslPlainFOneSd}{2.1}
\newcommand{\scSslPlainAuc}{92.2}
\newcommand{\scSslPlainAcc}{74.0}
\newcommand{\scSslPlainVsFrz}{+4.0}
\newcommand{\scSslPlainVsFrzWins}{5}
\newcommand{\scSslPlainVsFrzPOp}{=0.002}
\newcommand{\scSslPlainVsLora}{-0.5}
\newcommand{\scSslPlainVsLoraCi}{[-3.8, 2.7]}
\newcommand{\scSslPlainVsLoraWins}{1}

\newcommand{\scSslPlainVsLoraPOp}{=0.674}
\newcommand{\scSslPlainRecoveryPct}{88}

\newcommand{\scSslPlainOneViewVsFrz}{+3.0}
\newcommand{\scSslPlainOneViewVsFrzPOp}{<0.001}

\newcommand{\scSslAnchFOne}{60.5}
\newcommand{\scSslAnchFOneSd}{1.4}
\newcommand{\scSslAnchVsFrz}{+1.6}
\newcommand{\scSslAnchVsFrzWins}{5}
\newcommand{\scSslAnchVsFrzPOp}{=0.056}
\newcommand{\scSslAnchVsLora}{-2.9}
\newcommand{\scSslAnchVsLoraPOp}{=0.182}
\newcommand{\scSslTransFOne}{60.4}

\newcommand{\scSslTransVsFrz}{+1.5}
\newcommand{\scSslTransVsFrzPOp}{=0.154}
\newcommand{\scSslFrzRefFOne}{58.9}
\newcommand{\scSslLoraRefFOne}{63.5}

\newcommand{\krSslSeeds}{3}
\newcommand{\krLoraFOne}{63.6}

\newcommand{\krPlainFOne}{62.6}
\newcommand{\krPlainDermFOne}{59.4}

\newcommand{\krVbUpSnLo}{2.4}
\newcommand{\krVbUpSnHi}{6.2}
\newcommand{\krVbUpSnWins}{5}
\newcommand{\krVbUpSnAbs}{4.3}

\newcommand{\krWsUpSnLo}{-3.7}
\newcommand{\krWsUpSnHi}{8.8}

\newcommand{\krWsUpSnAbs}{2.6}

\newcommand{\krMkUpSnLo}{-2.2}
\newcommand{\krMkUpSnHi}{17.2}

\newcommand{\krMkUpSnAbs}{7.5}
\newcommand{\krVbLoraUp}{+0.6}

\newcommand{\krVbLoraUpHi}{2.0}

\newcommand{\krWsLoraUp}{+0.7}
\newcommand{\krWsLoraUpLo}{-6.5}
\newcommand{\krWsLoraUpHi}{7.8}

\newcommand{\krMkLoraUp}{+4.6}
\newcommand{\krMkLoraUpLo}{1.1}
\newcommand{\krMkLoraUpHi}{8.2}

\newcommand{\krMkLoraUpAbs}{4.6}
\newcommand{\krMkAnchUp}{+1.6}
\newcommand{\krMkAnchUpLo}{-0.1}
\newcommand{\krMkAnchUpHi}{3.3}

\newcommand{\krMkPlainUp}{+3.7}
\newcommand{\krMkPlainUpLo}{1.8}
\newcommand{\krMkPlainUpHi}{5.7}

\newcommand{\krMkPlainLora}{-0.9}
\newcommand{\krMkPlainLoraLo}{-4.2}
\newcommand{\krMkPlainLoraHi}{2.4}
\newcommand{\krMkPlainLoraWins}{1}
\newcommand{\krMkPlainLoraAbs}{0.9}
\newcommand{\krPlainSecond}{+3.3}
\newcommand{\krPlainSecondLo}{1.1}
\newcommand{\krPlainSecondHi}{5.4}

\newcommand{\krPlainSecondAbs}{3.3}
\newcommand{\krPlainSeedSd}{0.4}
\newcommand{\krPlainFixedFOne}{62.2}
\newcommand{\scCompClipFull}{80.0}
\newcommand{\scCompClipOneQ}{39.8}
\newcommand{\scCompClipFourQ}{56.6}

\newcommand{\scCompClipLoraFourQ}{77.8}

\newcommand{\scCompClipCompUp}{+16.8}

\newcommand{\scCompClipInter}{+2.9}
\newcommand{\scCompClipInterSd}{0.8}
\newcommand{\scCompClipRecipeOneQ}{+1.4}
\newcommand{\scCompClipRecipeFourQ}{+4.0}
\newcommand{\scCompDinoFull}{88.8}
\newcommand{\scCompDinoOneQ}{56.2}
\newcommand{\scCompDinoFourQ}{78.4}

\newcommand{\scCompDinoLoraFourQ}{86.8}

\newcommand{\scCompDinoCompUp}{+22.2}

\newcommand{\scCompDinoInter}{-0.6}
\newcommand{\scCompDinoInterSd}{0.4}
\newcommand{\scCompDinoRecipeOneQ}{-1.4}
\newcommand{\scCompDinoRecipeFourQ}{-2.1}
\newcommand{\scCifarSslOneQ}{45.1}
\newcommand{\scCifarSslFourQ}{64.1}
\newcommand{\scCifarSslOneQSd}{0.05}
\newcommand{\scCifarSslFourQSd}{0.3}
\newcommand{\scCifarSslShareOneQ}{34}
\newcommand{\scCifarSslShareFourQ}{35}
\newcommand{\scCifarSslComp}{+19.0}

\newcommand{\cmpVb}{\fpeval{round(\partiesKAll-\soloMean,1)}}
\newcommand{\cmpWs}{\fpeval{round(\wpClipLFOne-\wpBestSingleFOne,1)}}

\begin{document}
\title{Foundation Models and Natural Benchmarks for Image Vertical Federated Learning: When Is One Upload Enough?}
\titlerunning{Foundation models and natural benchmarks for image VFL}
\author{Xavier Desprez\inst{1} \and Oudom Kem\inst{2}}
\authorrunning{X. Desprez and O. Kem}
\institute{\email{xav.desprez@gmail.com}
\and Universit\'e Paris-Saclay, CEA, List, F-91120 Palaiseau, France\\
\email{oudom.kem@cea.fr}}
\maketitle

\begin{abstract}
Few public image datasets are naturally partitioned across parties, so image vertical federated learning (VFL) methods are mostly evaluated on synthetic splits of centralized datasets. Such splits can make parties strongly complementary: on CIFAR-100, four quadrants give 17 to 22 accuracy points more than one with frozen encoders. We curate three natural benchmarks from existing datasets, in which parties hold different observations of each entity (satellite revisits, two satellite sensors, and a clinical and a dermoscopic photograph of each skin lesion). Their parties are far less complementary. On these benchmarks, we compare the main VFL methods with FedOnce-FM, in which each party uploads frozen features of a public foundation model once. No tested method without a foundation encoder beats it on the primary metric; on VertiBench Satellite, it leads the reproduced split learning by 4.3 accuracy points. Adapting the foundation encoder by split learning, about a thousand messages with every party online, brought at most a small gain on the satellite benchmarks (under 2 points on VertiBench Satellite, uncertain on WorldStrat). On dermatology, where it helped, parties that adapted their encoders locally without labels before a single upload came within 1 point of it in an exploratory variant. Image VFL methods should therefore be judged on natural views, against one upload of frozen or locally adapted features.
\end{abstract}

\section{Introduction}\label{sec:intro}

Vertical federated learning (VFL) lets organisations that hold different views of the same entities train a joint model without pooling their raw data~\cite{liu2024vfl}. Images are a natural case: satellite operators observe the same areas with different sensors or at different dates, and a general practitioner and a dermatologist photograph the same lesion with different devices.

\paragraph{Image VFL is evaluated on synthetic splits.}
Entities observed independently by several organisations, aligned and labelled, are hard to publish: few public real-world VFL datasets exist, especially for images, so benchmarks resort to synthetic splits of centralised datasets~\cite{liu2024vfl,wu2024vertibench}, often splitting features evenly among parties~\cite{wu2025vflpractice}. Image VFL methods are thus mostly evaluated on pieces of one image or renderings of one object~\cite{zou2024vflair,wu2024vertibench,wu2015modelnet}. Such splits can make parties strongly complementary, since each holds a piece of one observation and the federation only has to put it back together: on CIFAR-100 cut into four quadrants, one upload of frozen foundation features from all four parties is \scCompClipCompUp{} to \scCompDinoCompUp{} accuracy points above one from a single quadrant (Sec.~\ref{sec:cifar}). Not every split does: cutting a dermoscopic image into left and right halves adds less than one macro-F1 point over one half (Table~\ref{tab:milk}, App.~\ref{app:milk}). On such data, frozen features of a public foundation model also beat every published VFL number we compare with (App.~\ref{app:classic}), which mostly measures pre-training. Whether a VFL method pays off on real image data, and at what cost, is therefore open.

\paragraph{Natural benchmarks.}
Answering it needs benchmarks whose parties hold different observations of each entity. We curate three from existing datasets. VertiBench Satellite~\cite{wu2024vertibench} gives each of 16 parties a Sentinel-2 revisit of an area; we reproduce it and audit its split, in which \auSibShare\,\% of the test tiles have a sibling tile of the same site in training, so we add folds grouped by site. From the same WorldStrat source~\cite{cornebise2022worldstrat} we derive a variant with two sensors as parties, a 1.5\,m SPOT image and 16 Sentinel-2 revisits, with labels that describe the area and folds grouped by site. And we bring MILK10k~\cite{milk10k} to VFL: a clinical and a dermoscopic photograph of each skin lesion, held by two parties. On all three, the parties are far less complementary than on synthetic splits: with frozen features, all parties together gain \cmpWs{} to \cmpVb{} points over one (Table~\ref{tab:complementarity}).

\begin{figure}[t]
\centering
\resizebox{\linewidth}{!}{%
\begin{tikzpicture}[font=\scriptsize, >={Stealth[length=1.6mm]},
  srv/.style={draw, rounded corners=2pt, fill=black!6, minimum width=3.55cm, minimum height=0.72cm, align=center, inner sep=2pt},
  img/.style={draw, fill=white, minimum width=1.3cm, minimum height=0.32cm, inner sep=1pt},
  tr/.style={draw, rounded corners=1.5pt, fill=orange!22, minimum width=1.3cm, minimum height=0.5cm, align=center, inner sep=1pt},
  fz/.style={draw, rounded corners=1.5pt, fill=blue!12, minimum width=1.3cm, minimum height=0.5cm, align=center, inner sep=1pt},
  pc/.style={draw, dashed, rounded corners=1.5pt, fill=green!12, minimum width=1.3cm, minimum height=0.32cm, align=center, inner sep=1pt},
  box/.style={draw=black!45, rounded corners=3pt, inner sep=2.5pt},
  note/.style={align=center, text width=3.7cm, font=\scriptsize\itshape}]
\begin{scope}[xshift=0cm]
\node[font=\small\bfseries, anchor=west] at (-1.95,3.7) {(a) Split learning};
\node[srv] (sa) at (0,2.9) {label owner\\top model + labels};
\foreach \x/\n in {-1.0/1, 1.0/$K$} {
  \node[img] (ia\n) at (\x,0) {images};
  \node[tr, above=1.5mm of ia\n] (ea\n) {encoder\\(trained)};
  \node[box, fit=(ia\n)(ea\n), label={[font=\scriptsize]below:party \n}] (pa\n) {};
  \draw[->, thick] ([xshift=-1.5mm]ea\n.north) -- node[left, font=\tiny, inner sep=1pt] {act.} ([xshift=-1.5mm]sa.south -| ea\n.north);
  \draw[<-, thick] ([xshift=1.5mm]ea\n.north) -- node[right, font=\tiny, inner sep=1pt] {grad.} ([xshift=1.5mm]sa.south -| ea\n.north);
}
\node at (0,0.4) {\dots};
\node[note] at (0,-1.2) {every mini-batch, all parties online:\\about a thousand messages};
\end{scope}
\begin{scope}[xshift=4.15cm]
\node[font=\small\bfseries, anchor=west] at (-1.95,3.7) {(b) FedOnce};
\node[srv] (sb) at (0,2.9) {label owner\\trains a head, alone};
\foreach \x/\n in {-1.0/1, 1.0/$K$} {
  \node[img] (ib\n) at (\x,0) {images};
  \node[tr, above=1.5mm of ib\n] (eb\n) {encoder\\(no labels)};
  \node[box, fit=(ib\n)(eb\n), label={[font=\scriptsize]below:party \n}] (pb\n) {};
  \draw[->, thick] (eb\n.north) -- node[right, font=\tiny, inner sep=1pt, align=left] {features,\\once} (sb.south -| eb\n.north);
}
\node at (0,0.4) {\dots};
\node[note] at (0,-1.2) {one message per party;\\each party trains its own encoder};
\end{scope}
\begin{scope}[xshift=8.3cm]
\node[font=\small\bfseries, anchor=west] at (-1.95,3.7) {(c) FedOnce-FM};
\node[srv] (sc) at (0,2.9) {label owner\\trains a head, alone};
\foreach \x/\n in {-1.0/1, 1.0/$K$} {
  \node[img] (ic\n) at (\x,0) {images};
  \node[fz, above=1.2mm of ic\n] (ec\n) {frozen\\encoder};
  \node[pc, above=1.2mm of ec\n] (cc\n) {PCA};
  \node[box, fit=(ic\n)(ec\n)(cc\n), label={[font=\scriptsize]below:party \n}] (pc\n) {};
  \draw[->, thick] (cc\n.north) -- node[right, font=\tiny, inner sep=1pt, align=left] {features,\\once} (sc.south -| cc\n.north);
}
\node at (0,0.4) {\dots};
\node[note] at (0,-1.2) {one message per party;\\no encoder training at the parties};
\end{scope}
\end{tikzpicture}}
\caption{Three ways for $K$ parties holding different images of the same entities to train a classifier with a label owner. (a)~Split learning trains each party's encoder from the label owner's gradients, so activations go up and gradients come down at every mini-batch. (b)~FedOnce~\cite{wu2022fedonce} uploads once, but each party must first train its encoder on its own unlabelled data. (c)~FedOnce-FM keeps the single upload and replaces the party-trained encoder by a frozen public foundation encoder, optionally followed by a PCA fitted by each party alone (dashed); the label owner then trains a head for as long as it wants. Orange: encoders trained by the parties; blue: frozen public encoder; green, dashed: optional PCA.}\label{fig:schemes}
\end{figure}
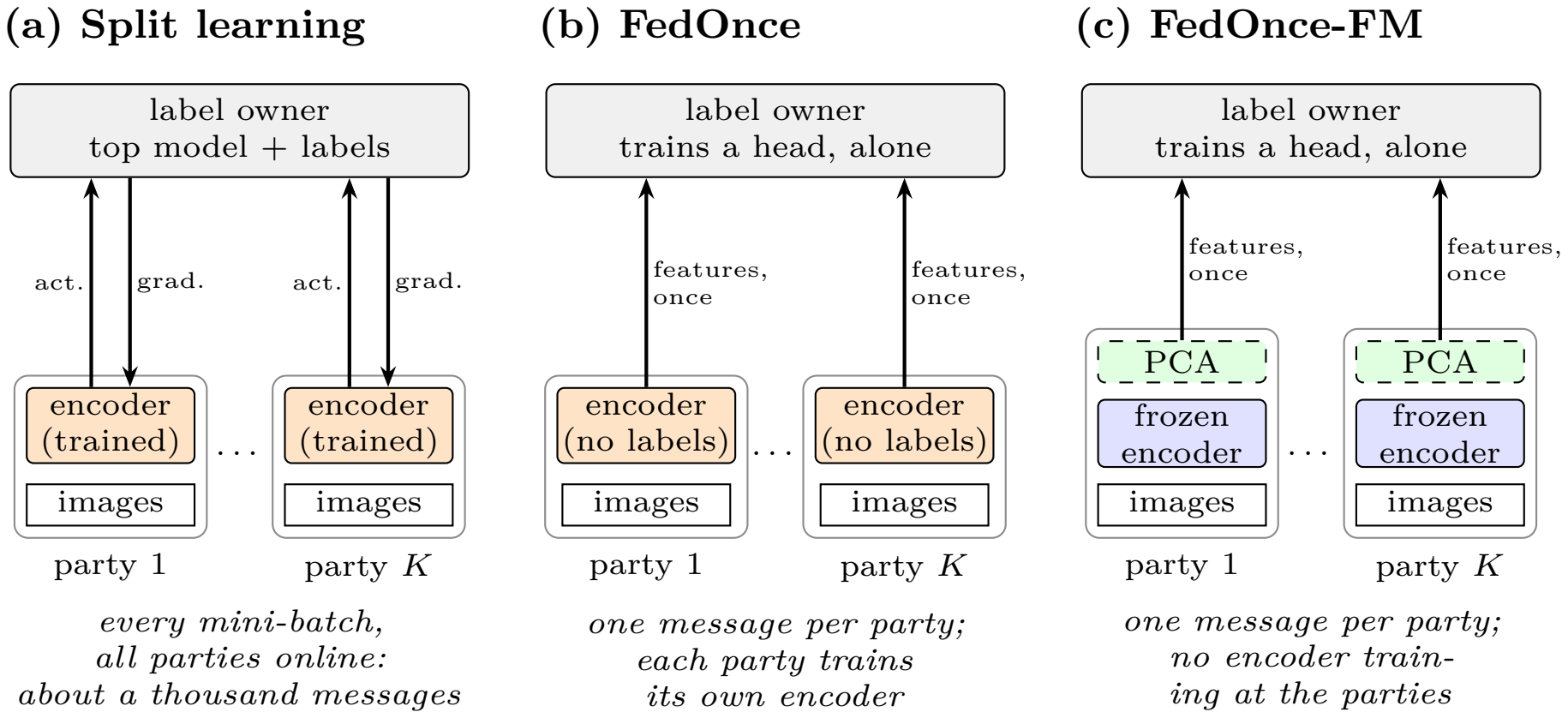

\paragraph{The methods compared.}
Training is harder than in horizontal federated learning: a VFL party holds only part of each sample, and the labels are elsewhere, so alone it cannot compute the supervised loss. Split learning~\cite{vepakomma2018splitnn}, the standard method, trains each party's encoder from the label owner's feedback: activations go up and gradients come down at every mini-batch (Fig.~\ref{fig:schemes}a), so all parties stay online and synchronised for hundreds to thousands of messages. FedOnce~\cite{wu2022fedonce} needs one upload: each party trains an encoder without labels on its own data and uploads its representations once (Fig.~\ref{fig:schemes}b). With a public foundation model, a party can instead encode its images with the frozen model and upload the features once (Fig.~\ref{fig:schemes}c); we call this \emph{FedOnce-FM}. Recent VFL work uploads frozen features in this way, on images cut into patches~\cite{irureta2026splitmope,huang2026vafl,jin2026secure} or, in a preliminary version of this study, on VertiBench Satellite~\cite{desprez2024jdse}, without comparing it with interactive training on the same data. We ask when one upload is enough, and what interaction adds.

\paragraph{Contributions.}
\begin{itemize}
\item[\textbf{C1}] \textbf{Natural benchmarks for image VFL} (Sec.~\ref{sec:setup}): VertiBench Satellite, reproduced and audited, with folds grouped by site; a two-sensor WorldStrat variant; and MILK10k, under a common protocol with folds grouped by site or lesion. We measure how much the parties complement each other, which is far less than on synthetic splits.
\item[\textbf{C2}] \textbf{The main VFL methods compared on the same folds, against FedOnce-FM} (Sec.~\ref{sec:method} and~\ref{sec:frontier}), counting bytes and sequential messages. No tested method without a foundation encoder beats FedOnce-FM on the primary metric of any benchmark; on VertiBench's site-grouped folds, frozen CLIP-L features lead the reproduced ResNet-18 split learning by \krVbUpSnAbs{} accuracy points. With the same foundation encoder, adapting it by split learning (LoRA~\cite{hu2022lora}, about a thousand sequential messages) brings at most a small gain on the satellite benchmarks (uncertain on WorldStrat). On dermatology, it gains \krMkLoraUpAbs{} macro-F1 points over FedOnce-FM with the same encoder; there, each party adapting its encoder locally without labels before one upload comes within \krMkPlainLoraAbs{} points of it (an exploratory variant), and the second photograph adds \krPlainSecondAbs{} points without any gradient exchange.
\end{itemize}
On these natural views, combining the parties' observations mostly pays, but interactive training brings little over one upload of frozen or locally adapted features. Compressing the upload with a PCA fitted by each party, its leakage, differential privacy and encrypted training are secondary results (Sec.~\ref{sec:server}). Code and all results are released (App.~\ref{app:repro}).\footnote{A preliminary version of this study, a three-page extended abstract on VertiBench Satellite, was presented at a student poster session without proceedings~\cite{desprez2024jdse}.}

\section{Related Work}\label{sec:related}

\paragraph{VFL and its communication.}
Split learning~\cite{vepakomma2018splitnn} exchanges bottom activations and their gradients at every mini-batch~\cite{liu2024vfl}. Communication is reduced by local updates~\cite{liu2022fedbcd}, compressed embeddings~\cite{castiglia2022cvfl}, ADMM~\cite{xie2024vimadmm} or non-overlapping samples~\cite{kang2022fedcvt}. In one-shot FedOnce~\cite{wu2022fedonce}, each party learns a representation without labels~\cite{bojanowski2017nat} and uploads it once; Sun et al.~\cite{sun2023oneshotvfl} need three messages and semi-supervised learning. FeT~\cite{wu2024fet} and LASER-VFL~\cite{valdeira2025laser} relax the alignment and participation assumptions that we keep. VFLAIR~\cite{zou2024vflair} and VertiBench~\cite{wu2024vertibench} make methods comparable, but their image tasks mostly cut one image into pieces or render views of an object~\cite{wu2015modelnet,su2015mvcnn}; \cite{wu2025vflpractice} discusses this gap with practice.

\paragraph{Foundation models in federated learning.}
In horizontal federated learning, pre-trained backbones are hard to beat~\cite{nguyen2023where,hu2023flimages}, and training only the last layer~\cite{legate2023guiding} or sharing class-conditional feature summaries once~\cite{beitollahi2024fedpft} removes most of the communication. Despite its title, Hu et al.~\cite{hu2023flimages} study this horizontal setting: their vertical decomposition splits the network, not the features. There every client holds labelled samples and can iterate locally; a VFL party cannot compute the supervised loss without the label owner, so iterative training costs an exchange per mini-batch, and one-shot training saves far more. In VFL, Split-MoPE~\cite{irureta2026splitmope} uploads frozen DINOv2 embeddings once and handles missing parties with a mixture of experts, VAFL~\cite{huang2026vafl} fits closed-form heads on frozen ViT features under additively homomorphic encryption, and Jin et al.~\cite{jin2026secure} train on secret-shared frozen ResNet features. All three use patch-split CIFAR-like images. A preliminary version of this study~\cite{desprez2024jdse} already uploaded frozen foundation features once, on VertiBench Satellite. FedOnce-FM, the method we evaluate, is FedOnce with such an encoder; we compare it with its alternatives on naturally partitioned data, against reproduced baselines.

\paragraph{Leakage and encrypted training.}
Images can be reconstructed from features~\cite{mahendran2015understanding,dosovitskiy2016inverting}, from split activations~\cite{he2019modelinversion} and, with generative decoders, even from CLIP and self-supervised embeddings~\cite{bordes2022rcdm,ramesh2022unclip,zheng2026rae,lei2025drag}; VFL faces data, feature, label and hijacking attacks~\cite{jin2021cafe,luo2021feature,fu2022label,li2022labelleakage,pasquini2021unleashing}. Formal protection comes from differential privacy~\cite{dwork2014algorithmic,dong2022gdp} or cryptography. Linear models can be trained on vertically partitioned data with additively homomorphic encryption~\cite{hardy2017private}, a secure Gram matrix~\cite{gascon2017privacy}, or data encrypted once with CKKS~\cite{kim2018logistic,han2019logistic}, with threshold keys for several parties~\cite{mouchet2021multiparty}; HETAL~\cite{lee2023hetal} trains a softmax head on encrypted foundation-model embeddings of a single owner.

\section{Natural Benchmarks for Image VFL}\label{sec:setup}

In real VFL each party holds a complete observation of an entity, made with its own sensor, device or date: the parties may be redundant, like satellite revisits, or complementary, like two photographs of a lesion, and the question is what each view adds. Pieces of one image or renderings of one object do not have this property. We therefore curate, from existing datasets, three benchmarks whose parties see the same entity through different sensors, dates or devices (Table~\ref{tab:bench}): VertiBench Satellite, which we reproduce and audit; a two-sensor variant derived from the same WorldStrat source; and MILK10k, which we bring to VFL. Within each benchmark, every method of Sec.~\ref{sec:method} that we run uses the same folds; Table~\ref{tab:samefolds} marks the few not run.

\begin{table}[t]
\caption{The benchmarks. $K$: parties; $N$: aligned entities; $C$: classes. Details: App.~\ref{app:vb}, \ref{app:milk} and~\ref{app:ws}; split CIFAR and ModelNet40 in App.~\ref{app:classic}.}\label{tab:bench}
\centering\scriptsize
\setlength{\tabcolsep}{4pt}
\begin{tabular}{@{}>{\raggedright\arraybackslash}p{2.5cm}c>{\raggedright\arraybackslash}p{3.8cm}rc>{\raggedright\arraybackslash}p{2.1cm}@{}}
\toprule
Benchmark & $K$ & Each party holds & $N$ & $C$ & Metric, folds\\
\midrule
VertiBench Satellite~\cite{wu2024vertibench} & 16 & one Sentinel-2 revisit of the area (13 bands) & 3{,}927 & 4 & accuracy; official split, 5 seeds; 5 folds grouped by site\\
WorldStrat, two sensors (derived here)~\cite{cornebise2022worldstrat} & 2 & a 1.5\,m SPOT image, or 16 Sentinel-2 revisits & \wsIpccN & 7 & macro F1; 5 folds grouped by site\\
MILK10k~\cite{milk10k} & 2 (+1) & a clinical or a dermoscopic photograph of the lesion (+ metadata) & \milkN & 7 & macro F1; 5 folds over lesions; 5 folds grouped by age, sex, skin tone\\
\bottomrule
\end{tabular}
\end{table}

\paragraph{VertiBench Satellite, reproduced and audited.}\phantomsection\label{sec:vb-audit}
Each of the 16 parties holds one Sentinel-2 revisit of 3{,}927 areas, labelled by the source list the area was sampled from (4 classes; majority class \majVB\,\%), so its classes say more about how the benchmark was assembled than about the areas; we keep it as the published reference. We keep the official split (3{,}142 training and \giVbNTest{} test samples). The parties are largely redundant: one gives \soloMean\,\% accuracy on average, all 16 give \partiesKAll\,\%. We reproduce the published split-learning reference, SplitNN: $\reproAcc\pm\reproStd$\,\%, in line with the published value (App.~\ref{app:vb}). Our audit finds a weakness of the test split. Some sites are cut into $3\times3$ tiles, each one an area of the benchmark; no tile is in both splits, but \auSibShare\,\% of the test tiles have a \emph{sibling}: a training tile cut from the same site. A model that remembers sites can score well on these tiles without learning the classes. With accuracies averaged over three seeds (App.~\ref{app:audit}), SplitNN is indeed more accurate on test tiles with a sibling than on the others (\auSnSib{} vs.\ \auSnNoSib\,\%), whereas the FedOnce-FM CLIP-L head is not (\auClipSib{} vs.\ \auClipNoSib\,\%). Siblings occur only in the two classes whose sites are tiled, so this cannot be separated from a class effect (App.~\ref{app:audit}). We therefore also re-split all 3{,}927 areas into five folds stratified by class and grouped by site (\sfNSites{} groups), so that no test area has a known sibling in training, and compare the methods on these folds as well. Every method loses accuracy on these folds, CLIP-L included (\vbClipAcc\,\% on the official split, \sfClipAcc\,\% here), so siblings are not the only cause: the folds also test all 3{,}927 areas instead of the official 785 and hold out whole sites. The comparison barely moves: CLIP-L leads SplitNN by about four points on both (\vbClipAcc{} against \reproAcc\,\% on the official split, \sfClipAcc{} against \sfSnAcc\,\% here). The audit thus corrects the absolute scores, not the ranking. The \sfNUnmatched{} areas without a confident match to a WorldStrat site form one group each; leaving them out changes the CLIP-L margin over SplitNN from \sfClipDelta{} to \sfClipMatchDelta{} points (App.~\ref{app:audit}).

\paragraph{WorldStrat: a two-sensor variant from the same source.}
VertiBench Satellite is built from WorldStrat~\cite{cornebise2022worldstrat} areas, but its parties are revisits of one sensor, its labels name the list an area was sampled from, and its split leaves siblings. From the same source we derive a variant closer to real VFL. Its two parties hold different sensors, as two operators would: a 1.5\,m SPOT image (party~A) and 16 Sentinel-2 revisits (party~B). Its labels, from the WorldStrat metadata, describe the area: IPCC land-use category (7 classes), land cover~\cite{esa2017cci} (18) or degree of urbanisation~\cite{pesaresi2019ghsl} (8), on \wsIpccN{} areas (\wsLccsN{} for land cover). Its five folds are grouped by site, so no test area has a sibling in training; folds stratified without site grouping would overstate macro F1 by about 6 to 9 points on IPCC and land cover. We compare the methods on IPCC, whose 7 classes describe land use. The two sensors are largely redundant. With frozen CLIP-L features, as in our comparisons, fusing them gives \wpClipLFOne\,\% IPCC macro F1, against \wpBestSingleFOne\,\% for the party chosen on validation data in each fold and \wpStwoFOne\,\% for the Sentinel-2 party alone: FedOnce-FM with both parties does not beat Sentinel-2 alone (other labels and encoders in App.~\ref{app:ws}). A VFL method must therefore beat not only FedOnce-FM but also the best single party, which we add to the comparisons. The two satellite benchmarks share areas, so they are not independent replications.

\paragraph{MILK10k: two photographs of the same lesion.}
MILK10k~\cite{milk10k} pairs, for \milkN{} skin lesions, a clinical close-up taken with an ordinary camera (party~A) and a dermoscopic image taken with a dermatoscope (party~B), with patient metadata (optional party~C) and a confirmed diagnosis. The release distinguishes eleven diagnoses; we keep the six most frequent (basal cell carcinoma, 48\,\% of the lesions, naevus, benign keratosis, squamous cell carcinoma or keratoacanthoma, melanoma, actinic keratosis) and group the five rarest, with 9 to 52 lesions each (dermatofibroma, vascular, inflammatory, other benign and other malignant lesions), into one class, \emph{other}, which mixes benign and malignant lesions. Our 7-class task is therefore not the official 11-class one, and its scores are not comparable to it. To our knowledge it has not been used for VFL, yet it is a natural case: the two photographs come from different devices, as a general practitioner and a dermatologist would hold them, each is informative alone, and they complement each other: with late fusion, the two parties together reach \fzViewsB\,\% macro F1, against \rdFrozenDermB\,\% for the dermoscopy alone (DINOv2-B, Table~\ref{tab:complementarity}). The complementarity is bounded: with DINOv2-g, the two parties are wrong together on \mfGBoth\,\% of the lesions, against \mfGIndep\,\% if their errors were independent (App.~\ref{app:milk}). The release has no patient identifier, so the five stratified folds are drawn over lesions, and lesions of one patient may fall on both sides. As a sensitivity check, not a bound, we also group the folds by the only patient attributes released, age, sex and skin tone (164 groups). With 40 to 61 lesions of the two rarest classes per test fold, macro F1 is the metric.

\paragraph{How complementary are the parties?}
We measure complementarity as the gain of all parties over one, with FedOnce-FM (Table~\ref{tab:complementarity}). On the natural benchmarks it is a few points at most; on CIFAR-100 cut into quadrants (Sec.~\ref{sec:cifar}), it is about twenty. The four rows differ in encoder, metric and reference party, so the table contrasts orders of magnitude, not a controlled comparison.

\begin{table}[t]
\caption{Complementarity: score of one party and of all parties with FedOnce-FM. VertiBench: DINOv2-g, official split, mean over the 16 single parties. WorldStrat: CLIP-L, single party chosen on validation data in each fold (always taking the Sentinel-2 party gives \wpStwoFOne\,\%, slightly above both parties). MILK10k: DINOv2-B, late fusion, dermoscopic party alone. CIFAR-100: four quadrants against the bottom-right one, test accuracy, 3 seeds. Gains are computed before rounding.}\label{tab:complementarity}
\centering\scriptsize
\setlength{\tabcolsep}{4pt}
\begin{tabular}{@{}llrrr@{}}
\toprule
Benchmark & Metric (\%) & One party & All parties & Gain\\
\midrule
VertiBench Satellite ($K{=}16$) & accuracy & \soloMean & \partiesKAll & $+\cmpVb$\\
WorldStrat, two sensors & IPCC macro F1 & \wpBestSingleFOne & \wpClipLFOne & $+\cmpWs$\\
MILK10k & macro F1 & \rdFrozenDermB & \fzViewsB & $+\rdSecondFrozen$\\
\midrule
CIFAR-100 quadrants, CLIP-B/16 (synthetic) & accuracy & \scCompClipOneQ & \scCompClipFourQ & $\scCompClipCompUp$\\
CIFAR-100 quadrants, DINOv2-B/14 (synthetic) & accuracy & \scCompDinoOneQ & \scCompDinoFourQ & $\scCompDinoCompUp$\\
\bottomrule
\end{tabular}
\end{table}

\paragraph{Protocol.}
\emph{Encoders}~\cite{oquab2024dinov2,radford2021clip,zhai2023siglip,wang2023ssl4eo,zhang2023biomedclip,kim2024monet} take 224\,px RGB input, 13 bands for the satellite-pretrained SSL4EO-S12 (list in App.~\ref{app:vb}). CLIP ViT-L/14 is the main satellite encoder (with a public decoder); DINOv2 ViT-g/14, tied with it on VertiBench (App.~\ref{app:vb}), is used for compression and missing parties, and is the best frozen encoder on MILK10k, where comparisons with adaptation use DINOv2-B; split learning with ViT-B bottoms is compared with the same ViT-B frozen. \emph{Statistics:} on VertiBench's official split, we report mean\,$\pm$\,std over five seeds on the fixed test set (three for the costliest runs). Our comparisons use five grouped folds: the mean per-fold difference, with a 95\,\% interval from the corrected resampled $t$-test~\cite{nadeau2003inference}, which accounts for the overlap of the training sets (App.~\ref{app:details}).

\section{Methods Compared and Their Costs}\label{sec:method}

\paragraph{Setting and threat model.}
$K$ parties hold different images $x_i^{(k)}$ of the same $N$ entities $i$, aligned beforehand, e.g.\ by private set intersection. The label owner, the \emph{server}, holds the labels and may also be a party. Raw images never leave their owner, and the encoder $f$ is public. The server is honest but curious: it tries to recover the parties' images or link uploads to them, knowing $f$, public images of the domain and, at worst, copies of the candidates.

\paragraph{FedOnce-FM: one upload of frozen foundation features.}\phantomsection\label{sec:r1}
Each party computes $z_i^{(k)}=f(x_i^{(k)})\in\mathbb{R}^{d}$, the pooled output vector of a frozen encoder ($d=384$ to $2048$), averaged over the images it holds of an entity (revisits, or rotated copies of a photograph), and sends it \emph{once}. The server then trains a head alone, for as many epochs as it wants: a two-layer MLP on the concatenated features, or, on MILK10k, \emph{late fusion}: one small MLP per party, each predicting the class from that party's features alone, whose log-probabilities the server averages. \emph{Local compression:} each party fits a PCA on its own training features, keeps $d'$ components and quantises each one uniformly to $b$ bits between its 1st and 99th training percentiles. This needs no labels, no shared basis and no coordination, but the bases of different parties are incompatible. Up to the encoder, this is FedOnce~\cite{wu2022fedonce}, whose parties instead train their encoders without labels; frozen-feature uploads of this kind are used in recent VFL work~\cite{irureta2026splitmope,huang2026vafl,jin2026secure} and in our preliminary study~\cite{desprez2024jdse}. We evaluate this method; we do not claim it.

\paragraph{Methods without a foundation encoder.}
\emph{SplitNN}, the split-learning reference of VertiBench~\cite{wu2024vertibench}, reproduced with its recipe: one ResNet-18 per party trained from random initialisation on all 13 bands, 50 epochs, last epoch kept. \emph{Split learning with ResNet-18 bottoms}~\cite{he2016resnet}, from random initialisation or ImageNet weights, with our recipe (augmentation, class weights, one-cycle schedule, checkpoint chosen on validation loss). \emph{FedOnce}~\cite{wu2022fedonce}: each party trains a ResNet-18 without labels, with Noise As Targets~\cite{bojanowski2017nat}, FedOnce's objective, or SimCLR~\cite{chen2020simclr}, on all entities of the benchmark (transductively, which favours it; on the official VertiBench split, on the training images only), and uploads its features once. None was tuned extensively.

\paragraph{Interactive methods with a foundation encoder.}
\emph{Logit heads:} each party trains a small MLP from its frozen features to the $C$ class logits, and the server adds the parties' logits. At every mini-batch the parties send $C$ logits per sample and receive their gradients: the server never receives an embedding, but training takes hundreds of sequential messages. \emph{Split learning with foundation bottoms:} activations go up and gradients come down at every mini-batch; the bottoms are ViT-B backbones, frozen (only the top learns, on augmented images), adapted with LoRA~\cite{hu2022lora} (rank 16, attention query and value of every block) or fully fine-tuned. \emph{A few rounds:} on MILK10k we also let the server send, after the upload, per-sample targets for the parties' embeddings, which each party regresses with a few local LoRA epochs before uploading again (App.~\ref{app:milk}).

On WorldStrat, party~B holds 16 revisits: every method gives it one bottom shared by its revisits and lets it send the mean of their embeddings, one vector per area; split learning draws 4 revisits per area at each training step and uses all 16 at evaluation.

\paragraph{Cost accounting.}\phantomsection\label{sec:accounting}
Per aligned training sample, we count: (i)~\emph{bytes}, the cumulative payload of a training run over all parties and both directions, in half precision. FedOnce-FM costs $Kd'b/8$ bytes ($b=16$ unquantised), whatever the number of epochs; split learning $4Kd_{\mathrm{act}}$ bytes per epoch, with $d_{\mathrm{act}}$ the size of a party's activation (half with frozen bottoms), and logit heads $4KC$ per epoch. (ii)~\emph{Sequential messages} until trained: one for an upload, since all parties upload in parallel; two per mini-batch for logit heads and split learning (one with frozen bottoms), plus a validation pass per epoch; an upload and a decryption round trip for the encrypted ridge. (iii)~\emph{Party compute}, in GFLOPs per training image, forward and backward: FedOnce-FM, logit heads and the encrypted ridge need one forward pass per view, which can be cached, and no backpropagation through the encoder. At inference, every method needs one forward pass of each party's encoder per new entity, so a large frozen encoder costs more per prediction than a ResNet-18 bottom (Table~\ref{tab:encoders}). (iv)~\emph{What the server sees}: features or PCA codes (FedOnce-FM), logits (logit heads), activations (split learning) or decrypted aggregates and validation scores (encrypted ridge); we describe it (Table~\ref{tab:exposure}) without ranking it. Choosing a configuration has a cost too: our compressed points choose $d'$ and $b$ on validation data, which in a federation needs the codes of every candidate at the server; App.~\ref{app:pca} bounds this cost and shows that a configuration fixed in advance does almost as well.

\section{Results}\label{sec:frontier}

We follow one chain: FedOnce-FM against methods without a foundation encoder (Sec.~\ref{sec:samefolds}), then what interaction adds with the same foundation encoder (Sec.~\ref{sec:interaction}), at what cost (Sec.~\ref{sec:frontier-main}), and how this changes when parties are strongly complementary (Sec.~\ref{sec:cifar}). App.~\ref{app:details} gives the full account of each comparison.

\subsection{FedOnce-FM against methods without a foundation encoder}\label{sec:samefolds}

Table~\ref{tab:samefolds} compares the methods on the grouped folds of the satellite benchmarks and on the MILK10k folds, each method trained and tested on the same entities.

\begin{table}[t]
\caption{The methods on the same folds. VertiBench: accuracy (\%) of the out-of-fold predictions on the five folds grouped by site (FedOnce-FM: mean of the accuracies of 5 seeds, the expected accuracy of one run). WorldStrat: IPCC macro F1 (\%), five folds grouped by site. MILK10k: macro F1 (\%), mean over the five folds; FedOnce-FM with late fusion, features averaged over 8 rotations and flips. Messages: sequential messages until trained, range over the benchmarks. Encoders: satellite / MILK10k. FedOnce pre-trains each party's encoder without labels on all entities, test ones included. On VertiBench, scratch ResNet-18 split learning is the VertiBench recipe (13 bands). $^a$CLIP-L on WorldStrat; on WorldStrat and MILK10k, the PCA size and bits are chosen on validation data. --: not run.}\label{tab:samefolds}
\centering\scriptsize
\setlength{\tabcolsep}{3pt}
\begin{tabular}{@{}llrrrr@{}}
\toprule
Method & Party encoder & Messages & VertiBench & WorldStrat & MILK10k\\
\midrule
\multicolumn{6}{@{}l}{\emph{Without a foundation encoder}}\\
SplitNN, VertiBench recipe & ResNet-18, scratch & $\sim$10{,}000 & \sfSnAcc & \wpSplitVbFOne & --\\
Split learning & ResNet-18, scratch & 2{,}300--3{,}000 & -- & \wpSplitRFOne & \mkSplitRFOne\\
Split learning & ResNet-18, ImageNet & 1{,}500--6{,}800 & \sxRinAcc & \wpSplitRinFOne & \frMilkBestNonFound\\
FedOnce, Noise As Targets & ResNet-18, own data & 1 & \sxNatAcc & \wpNatFOne & \mkNatFOne\\
FedOnce, SimCLR & ResNet-18, own data & 1 & \sxSimclrAcc & \wpSimclrFOne & \mkSimclrFOne\\
\multicolumn{6}{@{}l}{\emph{FedOnce-FM: one upload of frozen features}}\\
Best single party & CLIP-L / DINOv2-g & 1 & -- & \wpBestSingleFOne & \mfGDerm\\
64 bytes per sample (PCA) & DINOv2-g$^a$ & 1 & \sfPrimAcc & \wpNestedFOne & \mkSixtyFourFOne\\
Uncompressed & CLIP-L / DINOv2-g & 1 & \sfClipAcc & \wpClipLFOne & \frMilkBestOneShot\\
\multicolumn{6}{@{}l}{\emph{Interaction with a foundation encoder}}\\
Logit heads & CLIP-L / DINOv2-g & 200--300 & \sxLgClipAcc & \wpLogitsFOne & \frMilkLogitBest\\
Split learning, LoRA & CLIP-B / DINOv2-B & 750--1{,}700 & \sxLoraAcc & \wpLoraFOne & \frMilkBest\\
Split learning, LoRA & CLIP-L / -- & 750--1{,}700 & \sxLoraLAcc & \wpLoraLFOne & --\\
\quad lower LoRA rate, 5 epochs & CLIP-L / -- & 850 & \sxLoraLrAcc & -- & --\\
\quad dermoscopic party alone & -- / DINOv2-B & 1{,}000 & -- & -- & \rdSplitDermOnlyFOne\\
 
\bottomrule
\end{tabular}
\end{table}

\paragraph{No tested method without a foundation encoder beats FedOnce-FM.}
Table~\ref{tab:keyresults} gives the comparisons behind our claims: the scores of the two methods, their difference with a 95\,\% interval from the five folds, each a separate training run, and the folds won. With five folds these intervals are wide; one that includes zero means no established difference, not equality. On VertiBench's site-grouped folds, FedOnce-FM with frozen CLIP-L features leads the reproduced SplitNN by \krVbUpSnAbs{} accuracy points ($[\krVbUpSnLo,\krVbUpSnHi]$, \krVbUpSnWins{} folds of five); compressed to 64 bytes per sample, it still reaches \sfPrimAcc\,\%. FedOnce with encoders trained by the parties and split learning from ImageNet ResNet-18 stay below (Table~\ref{tab:samefolds}). On WorldStrat, the strongest method without a foundation encoder is the VertiBench split-learning recipe given both sensors: FedOnce-FM leads it by \krWsUpSnAbs{} macro-F1 points, but the interval includes zero ($[\krWsUpSnLo,\krWsUpSnHi]$), and in accuracy the recipe, kept as published without class weights, is about one point ahead (App.~\ref{app:details}). On MILK10k, FedOnce-FM with frozen DINOv2-B features leads split learning from ImageNet ResNet-18, the best method without a foundation encoder, by \krMkUpSnAbs{} macro-F1 points; the ResNet matches it on one fold, so the interval includes zero ($[\krMkUpSnLo,\krMkUpSnHi]$). These baselines train ResNet-18s from scratch or from ImageNet weights, so the gaps measure pre-training as much as the protocol; but a frozen public encoder costs a party no training, so FedOnce-FM is the baseline that image VFL methods should beat.

\begin{table}[t]
\caption{The comparisons behind our claims. Scores in \% (VertiBench: accuracy; WorldStrat: IPCC macro F1; MILK10k: macro F1), means over the five folds (WorldStrat values are hence slightly below the pooled ones of Table~\ref{tab:samefolds}). A$-$B: difference in points, with a 95\,\% interval from the five per-fold differences, each fold a separate training run (corrected resampled $t$-test~\cite{nadeau2003inference}); an interval that excludes zero marks an established difference. Won: folds, out of five, where A is better. $^a$Lower LoRA rate; the first recipe gives $\flVbLoraLUp$ [$\flVbLoraLUpLo$, $\flVbLoraLUpHi$]. $^b$Mean of two runs; App.~\ref{app:milk} lists the other runs of this recipe. $^c$Exploratory; mean of \krSslSeeds{} adaptation seeds.}\label{tab:keyresults}
\centering\scriptsize
\setlength{\tabcolsep}{2.5pt}
\begin{adjustbox}{max width=\linewidth}
\begin{tabular}{@{}lllrrcr@{}}
\toprule
Benchmark & Method A & Method B & A & B & A$-$B [95\,\% interval] & Won\\
\midrule
\multicolumn{7}{@{}l}{\emph{FedOnce-FM against the best method without a foundation encoder}}\\
VertiBench & FedOnce-FM, CLIP-L & SplitNN (reproduced) & 82.3 & 78.0 & $+4.3$ [$2.4$, $6.2$] & 5/5\\
WorldStrat & FedOnce-FM, CLIP-L & VertiBench split recipe & 57.9 & 55.3 & $+2.6$ [$-3.7$, $8.8$] & 4/5\\
MILK10k & FedOnce-FM, DINOv2-B & ResNet-18 split, ImageNet & 58.9 & 51.4 & $+7.5$ [$-2.2$, $17.2$] & 4/5\\
\multicolumn{7}{@{}l}{\emph{Interaction with the same foundation encoder}}\\
VertiBench & LoRA split, CLIP-L$^a$ & FedOnce-FM, CLIP-L & 82.9 & 82.3 & $+0.6$ [$-0.8$, $2.0$] & 4/5\\
WorldStrat & LoRA split, CLIP-L & FedOnce-FM, CLIP-L & 58.6 & 57.9 & $+0.7$ [$-6.5$, $7.8$] & 3/5\\
MILK10k & LoRA split, DINOv2-B$^b$ & FedOnce-FM, DINOv2-B & 63.6 & 58.9 & $+4.6$ [$1.1$, $8.2$] & 5/5\\
\multicolumn{7}{@{}l}{\emph{Local adaptation without labels, then one upload (MILK10k, DINOv2-B)}}\\
MILK10k & SimCLR, anchored (pre-specified) & FedOnce-FM, DINOv2-B & 60.5 & 58.9 & $+1.6$ [$-0.1$, $3.3$] & 5/5\\
MILK10k & SimCLR, unanchored$^c$ & FedOnce-FM, DINOv2-B & 62.6 & 58.9 & $+3.7$ [$1.8$, $5.7$] & 5/5\\
MILK10k & SimCLR, unanchored$^c$ & LoRA split, DINOv2-B$^b$ & 62.6 & 63.6 & $-0.9$ [$-4.2$, $2.4$] & 1/5\\
 
\bottomrule
\end{tabular}
\end{adjustbox}
\end{table}

\subsection{What interaction adds with the same foundation encoder}\label{sec:interaction}

The comparisons above mix the protocol with pre-training. To separate them, we compare FedOnce-FM with interactive methods that use the same foundation encoder: logit heads on frozen features, and split learning whose bottoms are the foundation encoder, frozen, adapted with LoRA or fine-tuned.

\paragraph{Satellites: at most a small gain.}
On VertiBench, logit heads on frozen CLIP-L features stay below FedOnce-FM with the same features (\sxLgClipAcc\,\% after about \sxLgClipMsgs{} sequential messages). Split learning that adapts CLIP-L itself with LoRA, at a lower learning rate after the first recipe peaked within three epochs, reaches \sxLoraLrAcc\,\% after about \sxLoraLrMsgs{} messages: $\krVbLoraUp$ points over FedOnce-FM, and the interval rules out a gain above \krVbLoraUpHi{} points (Table~\ref{tab:keyresults}). On WorldStrat, adapting CLIP-L gives $\krWsLoraUp$ macro-F1 points over FedOnce-FM after about \wpLoraMsgs{} messages: an estimate near zero, but too uncertain to rule out a gain of several points ($[\krWsLoraUpLo,\krWsLoraUpHi]$). A matched control with frozen bottoms trained on the same augmented views (Table~\ref{tab:faug}, App.~\ref{app:sc1}) separates the recipe from the adaptation and does not change the picture.

\paragraph{Dermatology: adaptation helps, and local adaptation comes close.}
Split learning that adapts DINOv2-B with LoRA reaches \krLoraFOne\,\% macro F1 (mean of two runs), the best score, after about \milkRdSplitMsgs{} sequential messages: $\krMkLoraUp$ points over FedOnce-FM with the same frozen features ($[\krMkLoraUpLo,\krMkLoraUpHi]$, Table~\ref{tab:keyresults}). Over the best frozen encoder, DINOv2-g (Table~\ref{tab:samefolds}), the gain is $\fzLoraOverBest$ points and not established ($[\fzLoraOverBestNBLo,\fzLoraOverBestNBHi]$). Interaction on frozen features does not close the gap (logit heads and rounds of server targets, App.~\ref{app:details}). Do parties need the server's labels to adapt? Each party can adapt its own DINOv2-B encoder locally with SimCLR~\cite{chen2020simclr} (LoRA rank 16, no labels, no exchange, training images only) before one upload. The variant we fixed in advance is \emph{anchored}: a cosine loss keeps its features close to the frozen ones. It gains $\krMkAnchUp$ points, with an interval that touches zero ($[\krMkAnchUpLo,\krMkAnchUpHi]$). An exploratory variant without the anchor gains $\krMkPlainUp$ points ($[\krMkPlainUpLo,\krMkPlainUpHi]$) and comes within \krMkPlainLoraAbs{} points of LoRA split learning ($[\krMkPlainLoraLo,\krMkPlainLoraHi]$, folds won: \krMkPlainLoraWins/5): close, but equivalence is not established. It costs each party a SimCLR run on its own images, but no labels and no exchange. The second photograph still pays without gradient exchange (Table~\ref{tab:secondview}): after local adaptation, adding the clinical party gives $\krPlainSecond$ points over the dermoscopic party alone ($[\krPlainSecondLo,\krPlainSecondHi]$).

\begin{table}[t]
\caption{MILK10k, DINOv2-B: macro F1 (\%) of the dermoscopic party alone and of both image parties, by how the encoder is adapted (5 lesion folds). Frozen and local SimCLR: one upload, 8 views, late fusion; local SimCLR: unanchored, mean of \krSslSeeds{} adaptation seeds. LoRA: split learning; both parties, mean of two runs; dermoscopic party alone, one run (Table~\ref{tab:milkfour}). The heads differ between rows, so the gains are descriptive; they are computed before rounding.}\label{tab:secondview}
\centering\scriptsize
\setlength{\tabcolsep}{4pt}
\begin{tabular}{@{}lccc@{}}
\toprule
Encoder & Dermoscopic party & Both parties & Gain of the second party\\
\midrule
FedOnce-FM (frozen) & \rdFrozenDermB & \fzViewsB & $+\rdSecondFrozen$\\
Local SimCLR (unanchored), one upload & \krPlainDermFOne & \krPlainFOne & $\krPlainSecond$\\
LoRA, split learning & \rdSplitDermOnlyFOne & \krLoraFOne & $+\fpeval{round(\krLoraFOne-\rdSplitDermOnlyFOne,1)}$\\
\bottomrule
\end{tabular}
\end{table}
Why adaptation helps on dermatology images and not on Sentinel-2 composites is open; that dermoscopy is further from web-scale pre-training data is a hypothesis.

\subsection{The accuracy--cost frontier}\label{sec:frontier-main}

\begin{figure}[p]
\centering\IfFileExists{gen/fig_frontier.pdf}{\includegraphics[width=\linewidth]{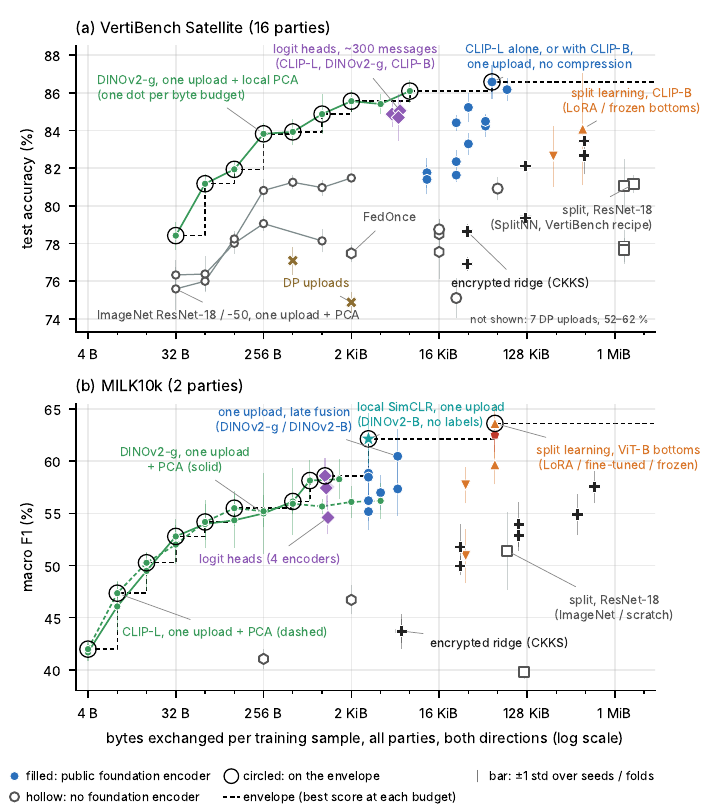}}{\fbox{\parbox{0.9\linewidth}{\centering fig\_frontier pending}}}
\caption{Score against bytes exchanged per training sample, summed over all parties and both directions over a whole training run (log scale; for the encrypted ridge, the encrypted upload only, a lower bound). VertiBench: official split; MILK10k: lesion folds. Each marker is one configuration (method, encoder and byte budget); filled markers use a public foundation encoder, hollow ones do not. \emph{Green}: one upload with local compression, one line per encoder, each dot a byte budget whose PCA size and bits are chosen on validation data (bytes of the chosen configuration only; App.~\ref{app:pca} bounds the cost of the choice). \emph{Blue}: one upload without compression (the unlabelled blue dots of~(a) are other frozen encoders, Table~\ref{tab:encoders} in App.~\ref{app:vb}). \emph{Teal star}: one upload after local SimCLR adaptation without labels (MILK10k, DINOv2-B, unanchored, mean of \krSslSeeds{} adaptation seeds, late fusion at the fixed weight of the blue points). \emph{Purple diamonds}: logit heads, one per encoder: CLIP-L, DINOv2-g and CLIP-B in~(a), four encoders in~(b). \emph{Orange triangles}: split learning with ViT-B bottoms, frozen (pointing down) or adapted with LoRA (up); \emph{red}: fully fine-tuned. \emph{Black crosses}: encrypted ridge at several PCA sizes. \emph{Brown crosses}: DP uploads (VertiBench only). \emph{Grey}: split learning with ResNet-18 (squares), FedOnce (hexagons) and frozen ImageNet ResNets (circles; lines: with PCA). Vertical bars: $\pm1$ standard deviation over seeds (VertiBench; 5, or 3 for some baselines) or 5 folds (MILK10k). Dashed staircase: the envelope, the best score reachable at each budget; circled points lie on it.}\label{fig:frontier}
\end{figure}

This part uses the official VertiBench split, where the published numbers we reproduce were obtained (means over seeds), and the MILK10k lesion folds. Figure~\ref{fig:frontier} places the methods by their score and by the bytes they exchange per training sample, and Table~\ref{tab:summary} gives one representative point per approach. A point is on the \emph{envelope} if no other point is both cheaper and better. Only foundation encoders lie on it: \frVbNPareto{} points on VertiBench, all from one upload, and \frMilkNPareto{} on MILK10k, all but two (a logit head and LoRA split learning) from one upload. Without compression, FedOnce-FM with CLIP-L features reaches \vbClipAcc\,\% on VertiBench with 32\,KiB per sample, against \reproAcc\,\% for the reproduced SplitNN, which exchanges 1.56\,MiB; with a PCA fitted by each party, DINOv2-g reaches SplitNN's mean accuracy with \frVbReachSplitNNFoundBytes{} per sample, and \selTwokAcc\,\% with \selTwokBytes{} (App.~\ref{app:pca}). In sequential messages, every upload costs one, since all parties upload in parallel, against hundreds for logit heads and about a thousand for split learning with foundation bottoms. Local updates or compressed activations cut the traffic of LoRA split learning on MILK10k (Table~\ref{tab:commvfl}, exploratory), but not its need to keep every party online. Party compute is the one axis where foundation encoders are not always cheaper: a DINOv2-g forward pass costs more than training a SplitNN bottom, though smaller encoders beat the best ResNet split learning with far less compute (Fig.~\ref{fig:frontier-axes}, App.~\ref{app:details}). The frontier thus supports a default, not a domination on every axis.

\begin{table}[t]
\caption{One representative point per approach (means over seeds on VertiBench, over 5 folds on MILK10k; all points in App.~\ref{app:vb} and~\ref{app:milk}). Party encoder: VertiBench / MILK10k when two are given. Exchanges: how often the parties communicate. Bytes: per training sample, all parties, both directions, over a training run. Compression: local PCA and quantisation, sizes chosen on validation data (cost of the choice: App.~\ref{app:pca}). $^a$CLIP-L on VertiBench; on MILK10k, DINOv2-g with late fusion and features averaged over 8 rotations and flips. $^b$PCA-64 per party on VertiBench, uncompressed features on MILK10k; plus a decryption round trip, not counted (estimated in App.~\ref{app:privacy} at 20 to 30\,\% of the upload). $^c$On VertiBench, the reproduced SplitNN. --: not run.}\label{tab:summary}
\centering\scriptsize
\setlength{\tabcolsep}{2.4pt}
\begin{tabular}{@{}lllrrrr@{}}
\toprule
& & & \multicolumn{2}{c}{VertiBench} & \multicolumn{2}{c}{MILK10k}\\
\cmidrule(lr){4-5}\cmidrule(l){6-7}
Approach & Party encoder & Exchanges & Acc.\,(\%) & Bytes & F1\,(\%) & Bytes\\
\midrule
\multicolumn{7}{@{}l}{\emph{No foundation model}}\\
Split learning$^c$ & ResNet-18, random init. & every batch & 81.1 & 1.56\,MiB & 39.8 & 120\,KiB\\
Split learning & ResNet-18, ImageNet & every batch & 81.1 & 1.25\,MiB & 51.4 & 80\,KiB\\
FedOnce & trained by each party & once & 78.5 & 16\,KiB & 46.7 & 2\,KiB\\
\midrule
\multicolumn{7}{@{}l}{\emph{Public foundation encoder}}\\
Split learning, LoRA & CLIP-B / DINOv2-B & every batch & 84.1 & 480\,KiB & 63.6 & 60\,KiB\\
Logit heads & DINOv2-g, frozen & every batch & 85.0 & 6\,KiB & 58.6 & 1\,KiB\\
FedOnce-FM (one upload) & CLIP-L / DINOv2-g$^a$ & once & 85.2 & 32\,KiB & 60.5 & 6\,KiB\\
\quad + compression, small & DINOv2-g & once & 81.2 & 64\,B & 54.0 & 64\,B\\
\quad + compression, knee & DINOv2-g & once & 85.6 & 2\,KiB & 58.2 & 768\,B\\
\quad + encrypted ridge & CLIP-L / DINOv2-g$^b$ & once$^b$ & 82.1 & 124\,KiB & 57.6 & 633\,KiB\\
\quad + DP noise, $\varepsilon=8$ & DINOv2-g, PCA-16 & once & 62.1 & 512\,B & -- & --\\
 
\bottomrule
\end{tabular}
\end{table}

\subsection{Synthetic contrast: strongly complementary views}\label{sec:cifar}

On CIFAR-100 cut into four quadrants of $16{\times}16$ pixels, each resized to $224{\times}224$ and held by one party, we cross one quadrant (bottom-right) or four with FedOnce-FM, frozen split learning and LoRA split learning, for CLIP-B/16 and DINOv2-B/14 (three seeds; Table~\ref{tab:cifarcomp}, App.~\ref{app:sc1}). Complementarity is strong: four quadrants add $\scCompClipCompUp$ and $\scCompDinoCompUp$ points to FedOnce-FM on a single quadrant (Table~\ref{tab:complementarity}). Adaptation also gains far more than on the natural benchmarks: LoRA split learning on four quadrants reaches \scCompClipLoraFourQ\,\% with CLIP-B/16, against \scCompClipFourQ\,\% for FedOnce-FM. Local adaptation without labels recovers only about a third of that gap: with each party adapting CLIP-B/16 by SimCLR on its own quadrant before one upload (one adaptation seed), four quadrants reach \scCifarSslFourQ\,\%. It recovers the same share with a single quadrant, where there is no other party, so the remaining gap reflects supervised adaptation more than interaction between parties.

\section{Exposure and Protections of the Upload}\label{sec:server}\phantomsection\label{sec:exp-privacy}

The accounting describes exposure; it neither measures nor ranks it (Table~\ref{tab:exposure}). By the data-processing inequality, whatever the server can infer from a compressed, quantised or noised upload, from the decrypted sums of the encrypted ridge, or from a party's logits, it could infer from the frozen features they are computed from; other pairs are not ordered. Split learning and logit heads also send gradients back, from which a party can infer the labels~\cite{fu2022label,li2022labelleakage}, whereas an upload returns nothing. We consider two protections of the upload: Gaussian noise for $(\varepsilon,10^{-5})$ differential privacy (DP)~\cite{dong2022gdp} on a clipped PCA upload, valid only for a basis and a clipping threshold fixed independently of the protected data, which ours are not; and an \emph{encrypted ridge}, where each party encrypts its PCA features once with CKKS under a key generated jointly by the parties~\cite{mouchet2021multiparty}, and only the sums $X^\top X$ and $X^\top Y$ and validation scores are decrypted, so no individual feature vector is. All details are in App.~\ref{app:privacy}; we summarise the findings.

\begin{table}[t]
\caption{What the server receives, the formal guarantee and the attacks we ran, per approach. The rows are not ordered: only the inclusions stated in the text are proved. Only FedOnce-FM uploads were attacked: \emph{none} means no attack was run, not that nothing leaks. $C$: number of classes.}\label{tab:exposure}
\centering\scriptsize
\setlength{\tabcolsep}{3pt}
\begin{tabular}{@{}>{\raggedright\arraybackslash}p{0.21\linewidth}>{\raggedright\arraybackslash}p{0.31\linewidth}>{\raggedright\arraybackslash}p{0.25\linewidth}>{\raggedright\arraybackslash}p{0.16\linewidth}@{}}
\toprule
Approach & The server receives & Formal guarantee & Attacks run here\\
\midrule
Split learning & bottom activations of every batch, during the whole training; returns their gradients & none & none\\
FedOnce & the party-trained representation, once & none & none\\
Logit heads & $C$ logits per party for every batch, during the whole training; returns their gradients & none & none\\
FedOnce-FM & frozen foundation features, once & none & linkage, image decoders\\
\quad + PCA, quantisation & per-party codes, once & none & linkage with a secret basis\\
\quad + DP noise & clipped and noised codes, once & $(\varepsilon,10^{-5})$-DP per upload, if basis and clipping are fixed without the data & none\\
\quad + encrypted ridge & ciphertexts, once; then $X^\top X$, $X^\top Y$ (per-class feature sums) and validation scores in the clear & no individual feature vector decrypted, if the key holders do not collude with the server & none\\
\bottomrule
\end{tabular}
\end{table}

\paragraph{Plaintext uploads leak the type of image and, to an attacker holding the candidates, their identity.}
Matching CLIP-L uploads against candidate images encoded with the public encoder links \lkSame\,\% of the \lkN{} VertiBench test images. Alignment already tells the server which entities the parties share; linkage adds which image each party holds of each entity, hence its content and whatever is known about that image. Without candidates, a public generator (Stable unCLIP~\cite{ramesh2022unclip,rombach2022ldm}) decodes an upload into an image of the same kind of scene, not the image: it re-identifies the source in \giVbReid\,\% of the cases (chance \giVbChance\,\%). A secret rotation, PCA basis or autoencoder does not protect: 100 leaked image--upload pairs suffice to link \gdPcaLinkOneZeroZero{} to \gdAeLinkOneZeroZero\,\% of the uploads.

\paragraph{Local PCA makes DP and encryption affordable.}
The DP noise norm grows with the square root of the dimension: at $\varepsilon=8$, full DINOv2-g features fall to \dpFullEight\,\% on VertiBench, below the majority class (\majVB\,\%), whereas PCA-16 keeps \dpStEight\,\%; the guarantee stays loose, since the 16 uploads of a sample compose to $\varepsilon\approx50$. The cost of the encrypted ridge grows with the square of the total feature dimension: with PCA-64 per party, it reaches \heVbGRidgeSf\,\% (DINOv2-g) and \heVbCRidgeSf\,\% (CLIP-L) on VertiBench, around SplitNN, for \hcVbSfServerH{} core-hours of encrypted inner products, and, on full DINOv2-g features, \frMilkHeBest\,\% on MILK10k (accuracy emulated in plaintext; timings with a single key).

\section{Decision Guide, Limitations and Future Work}\label{sec:discussion}

\paragraph{Which approach under which constraint.}
On data like ours, where a public encoder already describes each view well and the parties are redundant or weakly complementary, start from FedOnce-FM and depart from it only for a binding constraint; on strongly complementary data, compare it with interactive training before choosing. Whether to federate at all is a prior question: compare with the best party alone (on WorldStrat, \wpBestSingleFOne\,\% macro F1 for the validation-selected party, \wpClipLFOne\,\% for both sensors). \emph{Bandwidth:} compress the upload with a local PCA (on VertiBench, \selTwokBytes{} per sample for \selTwokAcc\,\%). \emph{Domain shift without keeping parties online:} let each party adapt its encoder locally without labels before one upload. \emph{Maximum accuracy, if every party can train and stay online:} split learning with LoRA, optionally with local updates or compressed activations (Table~\ref{tab:commvfl}). \emph{No embedding at the server:} logit heads, at hundreds of messages. \emph{A formal guarantee:} DP noise on a PCA upload, loose at the budgets that keep accuracy. \emph{Individual feature vectors hidden:} the encrypted ridge on PCA uploads.

\paragraph{Limitations.}
\emph{Scope.} The natural benchmarks come from two domains, and the two satellite benchmarks share source areas, so they are not independent replications. Their parties are weakly complementary (Table~\ref{tab:complementarity}), and VertiBench's labels name the list an area was sampled from. Our only strongly complementary data are synthetic (CIFAR-100 quadrants), which remain distinct from naturally complementary institutions. Natural views do not prove separate institutions: the benchmarks test the cost of interaction once entities are aligned, not record linkage. MILK10k lacks patient identifiers, so its demographic grouping is a sensitivity check, not a bound; we also group its eleven diagnoses into seven classes, so our scores are not comparable to the official eleven-class task.
\emph{Baselines.} They were not tuned extensively, whereas the server can tune the FedOnce-FM head freely. LoRA uses one recipe for every encoder, plus a lower learning rate for CLIP-L on VertiBench; WorldStrat was run with the first recipe only. The communication-efficient baselines are exploratory: their proximal weight was chosen on the validation data of one fold, which overlaps the test data of another. Local SimCLR ran on MILK10k (five folds; \krSslSeeds{} adaptation seeds for the unanchored variant, one for the others) and on CIFAR-100 (one adaptation seed); on MILK10k, the variant closest to LoRA split learning is the unanchored one, chosen after the anchored variant we had fixed in advance gained less. It costs each party a self-supervised training run on its own images.
\emph{Statistics.} Most interactive methods have one run per fold. The fold-level intervals account for retraining, but with five folds they are wide (Table~\ref{tab:keyresults}), and they are not corrected for the number of comparisons. \emph{Pre-training.} Web-scale pre-training data may contain satellite scenes or dermatology images like ours; we cannot rule out that this favours the frozen encoders.
\emph{Protection.} DP was evaluated only on VertiBench; only the uploads were attacked, and these attacks are lower bounds; the encrypted ridge is emulated, its decryption round trip estimated, not measured.

\paragraph{Future work.}
\emph{Naturally complementary federations:} institutions whose views complement each other strongly, partial alignment, and parties that join late or leave. \emph{Local adaptation:} other self-supervised objectives and domains, combined with compressed or private uploads. \emph{Measured protection:} stronger attacks, including on split learning and logit heads, and the full threshold-CKKS protocol run end to end.

\section{Conclusion}\label{sec:conclusion}
Image VFL methods are mostly judged on synthetic splits, whose parties can be strongly complementary. On three natural benchmarks whose parties hold different observations of each entity---satellite revisits, two satellite sensors, and two photographs of a skin lesion---the parties complement each other far less. There, on the same folds, no tested method without a foundation encoder beat FedOnce-FM, one upload of frozen features of a public foundation model. Adapting the same encoder by split learning brought at most a small gain on the satellite benchmarks (uncertain on WorldStrat); on dermatology it helped, and local adaptation without labels before a single upload came close to it. Combining the parties' observations paid, except on WorldStrat; interactive training added little over one upload of frozen features on satellites, or of locally adapted features on dermatology. We release the benchmarks and the protocol so that new image VFL methods can be judged on natural views, against one upload of frozen or locally adapted features, by what each extra message buys.

\FloatBarrier
\bibliographystyle{splncs04}
\bibliography{refs}

\appendix

\section{Full VertiBench results and encoders}\label{app:vb}

\begin{figure}[tbp]
\centering\IfFileExists{gen/fig_frontier_axes_both.pdf}{\includegraphics[width=\linewidth]{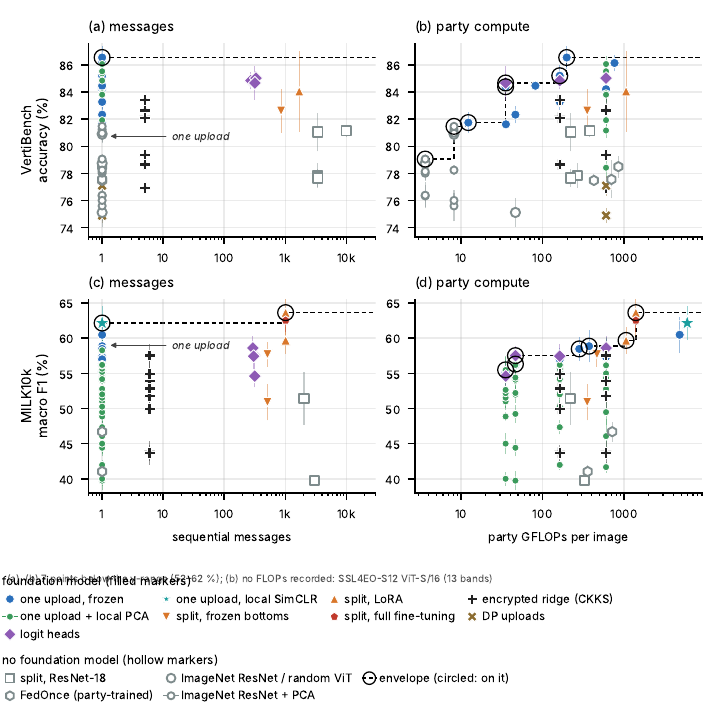}}{\fbox{\parbox{0.9\linewidth}{\centering fig\_frontier\_axes\_both pending}}}
\caption{The other axes of the cost accounting (Sec.~\ref{sec:accounting}), for VertiBench Satellite (top) and MILK10k (bottom), with the markers of Fig.~\ref{fig:frontier}, which gives the bytes. (a,\,c)~Sequential messages until trained: every one-upload method is in the column at~1, logit heads need about 300, split learning thousands. (b,\,d)~Party GFLOPs per training image, forward and backward. Circled: points that no other point beats on both that axis and the score. Exposure is not an ordered axis; it is described in Table~\ref{tab:exposure}.}\label{fig:frontier-axes}
\end{figure}

This appendix supports contribution C2: it places every method on the other axes of the cost accounting (Fig.~\ref{fig:frontier-axes}), details the VertiBench baselines and the comparison of frozen encoders behind the FedOnce-FM points of the frontier, and shows how accuracy depends on the number of parties of this benchmark.

\begin{table}[tbp]
\caption{VertiBench Satellite, all methods (16 parties, official test set). Upload: training payload per sample over all parties (activations or logits up, gradients down when needed). GFLOPs: party compute per image (a training run for split learning, one forward pass otherwise). Time: minutes on one A100 (split training, FedOnce pre-training or feature extraction). Mean\,$\pm$\,std over 5 seeds unless noted; --: not recorded.}\label{tab:main}
\centering\scriptsize
\setlength{\tabcolsep}{3pt}
\begin{adjustbox}{max width=\linewidth}
\begin{tabular}{@{}lcrrrccc@{}}
\toprule
Method & Bands & Upload & GFLOPs & Time & Acc. (\%) & F1 (\%) & AUC (\%)\\
\midrule
\multicolumn{8}{@{}l}{\emph{Split learning (every epoch: activations up, gradients down)}}\\
SplitNN, published~\cite{wu2024vertibench} & 13 & 1.56\,MiB & -- & -- & 81.2\,{\scriptsize$\pm$0.4} & -- & -- \\
SplitNN, VertiBench recipe (reproduced) & 13 & 1.56\,MiB & 379 & 25 & 81.1\,{\scriptsize$\pm$0.5} & -- & 94.1\,{\scriptsize$\pm$0.3} \\
SplitNN, our recipe, scratch & 13 & 1.25\,MiB & -- & 11 & 77.8\,{\scriptsize$\pm$0.9} & -- & 92.4\,{\scriptsize$\pm$0.3} \\
SplitNN, our recipe, scratch & 3 & 1.25\,MiB & -- & 5.6 & 77.7\,{\scriptsize$\pm$0.7} & -- & 91.0\,{\scriptsize$\pm$0.6} \\
SplitNN, our recipe, ImageNet init., 3 seeds & 3 & 1.25\,MiB & -- & 5.5 & 81.1\,{\scriptsize$\pm$1.4} & 76.8\,{\scriptsize$\pm$2.6} & 93.5\,{\scriptsize$\pm$0.1} \\
CLIP ViT-B/16 bottoms, LoRA, 3 seeds & 3 & 480\,KiB & 1054 & 42 & 84.1\,{\scriptsize$\pm$3.0} & 82.1\,{\scriptsize$\pm$4.5} & 95.9\,{\scriptsize$\pm$1.6} \\
CLIP ViT-B/16 bottoms, frozen, 3 seeds & 3 & 240\,KiB & 351 & 13 & 82.6\,{\scriptsize$\pm$1.6} & 79.3\,{\scriptsize$\pm$2.1} & 94.7\,{\scriptsize$\pm$1.9} \\
\midrule
\multicolumn{8}{@{}l}{\emph{Logit heads, frozen features: each party trains an MLP to 4 logits (logits up, their gradients down, every mini-batch)}}\\
CLIP ViT-L/14 & 3 & 5\,KiB & 162 & 1.5 & 84.9\,{\scriptsize$\pm$0.7} & 81.3\,{\scriptsize$\pm$1.0} & 96.1\,{\scriptsize$\pm$0.2} \\
DINOv2 ViT-g/14 & 3 & 6\,KiB & 599 & 4.7 & 85.0\,{\scriptsize$\pm$0.5} & 83.5\,{\scriptsize$\pm$0.9} & 95.6\,{\scriptsize$\pm$0.2} \\
CLIP ViT-B/16 & 3 & 6\,KiB & 35 & 0.5 & 84.7\,{\scriptsize$\pm$1.2} & 81.8\,{\scriptsize$\pm$2.0} & 96.0\,{\scriptsize$\pm$0.2} \\
\midrule
\multicolumn{8}{@{}l}{\emph{One-shot, party-side self-supervised training (FedOnce)}}\\
FedOnce (Noise As Targets) & 13 & 2\,KiB & -- & 9.0 & 77.5\,{\scriptsize$\pm$0.4} & 76.2\,{\scriptsize$\pm$1.3} & 91.6\,{\scriptsize$\pm$0.4} \\
FedOnce, SimCLR variant & 13 & 16\,KiB & -- & 16 & 78.5\,{\scriptsize$\pm$0.8} & -- & 92.8\,{\scriptsize$\pm$0.2} \\
FedOnce, SimCLR variant & 3 & 16\,KiB & -- & 10 & 77.6\,{\scriptsize$\pm$1.4} & -- & 92.5\,{\scriptsize$\pm$0.4} \\
\midrule
\multicolumn{8}{@{}l}{\emph{One-shot, frozen foundation features (this work), MLP head}}\\
DINOv2 ViT-g/14 & 3 & 48\,KiB & 599 & 4.7 & 84.2\,{\scriptsize$\pm$0.6} & 81.9\,{\scriptsize$\pm$0.8} & 95.7\,{\scriptsize$\pm$0.2} \\
CLIP ViT-L/14 & 3 & 32\,KiB & 162 & 1.5 & 85.2\,{\scriptsize$\pm$0.8} & 82.1\,{\scriptsize$\pm$1.4} & 96.7\,{\scriptsize$\pm$0.2} \\
DINOv2 ViT-B/14 & 3 & 24\,KiB & 46 & 0.6 & 82.3\,{\scriptsize$\pm$0.6} & 79.8\,{\scriptsize$\pm$2.4} & 94.5\,{\scriptsize$\pm$0.3} \\
CLIP ViT-B/16 & 3 & 24\,KiB & 35 & 0.5 & 84.4\,{\scriptsize$\pm$0.4} & 82.4\,{\scriptsize$\pm$1.2} & 96.5\,{\scriptsize$\pm$0.3} \\
SSL4EO-S12 ViT-S/16 (13 bands) & 13 & 12\,KiB & -- & -- & 81.4\,{\scriptsize$\pm$0.8} & -- & 94.4\,{\scriptsize$\pm$0.2} \\
\midrule
Majority class & -- & -- & -- & -- & 59.9 & -- & -- \\ 
\bottomrule
\end{tabular}
\end{adjustbox}
\end{table}

\paragraph{Baselines.}
Our re-implementation of the published VertiBench split-learning configuration reaches $\reproAcc\pm\reproStd$\,\% on the 13 bands after its last epoch, in line with the published $81.2\pm0.4$\,\% (Table~\ref{tab:main}). Our own split-learning recipe is weaker from scratch (\splitAllAcc\,\% on 13 bands, \splitRGBAcc\,\% on RGB) and matches it from ImageNet weights (\splitPTAcc\,\% on RGB). FedOnce, whose parties learn their encoder on their own unlabelled images before a single upload, reaches \natAcc\,\% with Noise As Targets and \sslAllAcc\,\% with SimCLR: on 3{,}142 training locations, self-supervised training does not produce better features than supervised split learning. Macro F1 and AUC order the frozen foundation encoders above these baselines as accuracy does, but not among themselves (CLIP-B has the best macro F1 and a lower accuracy than CLIP-L). No difference between the two best encoders is detected: on the same test predictions (seed-averaged probabilities), CLIP-L leads DINOv2-g by $\pairDiff$ points, 95\,\% bootstrap interval $[\pairLo, \pairHi]$.

\paragraph{Encoder choice.}
Table~\ref{tab:encoders} compares nine frozen encoders under the same head. All pre-trained ViTs lie between 81.6 and 85.2\,\%, a supervised ImageNet ResNet-50 reaches 80.9\,\%, and a randomly initialised ViT-B only 75.1\,\%: the gain comes from pre-training, not from the head. Size matters moderately: DINOv2 gains 2.4 points from ViT-S/14 (81.8\,\%) to ViT-g/14 (84.2\,\%), whereas CLIP ViT-B/16 is within one point of ViT-L/14. In FLOPs a large encoder is not cheaper than training a small bottom model: one DINOv2-g pass costs \vbGGF{} GFLOPs per image, more than the \rEighteenTrainGF{} GFLOPs of 50 training epochs of the VertiBench ResNet-18 bottom, whereas CLIP-B costs \vbClipBGF{} GFLOPs; encoding all images of the 16 parties takes \vbGMin{} minutes with DINOv2-g and \vbClipBMin{} with CLIP-B on one A100. Parties may also upload the features of two encoders side by side: CLIP-L with CLIP-B reaches \comboLB\,\%, DINOv2-g with CLIP-L \comboGL\,\%, a small gain for a larger upload. The encoder is therefore a parameter of the regime, chosen for cost.

\begin{figure}[tbp]
\centering\includegraphics[width=\linewidth]{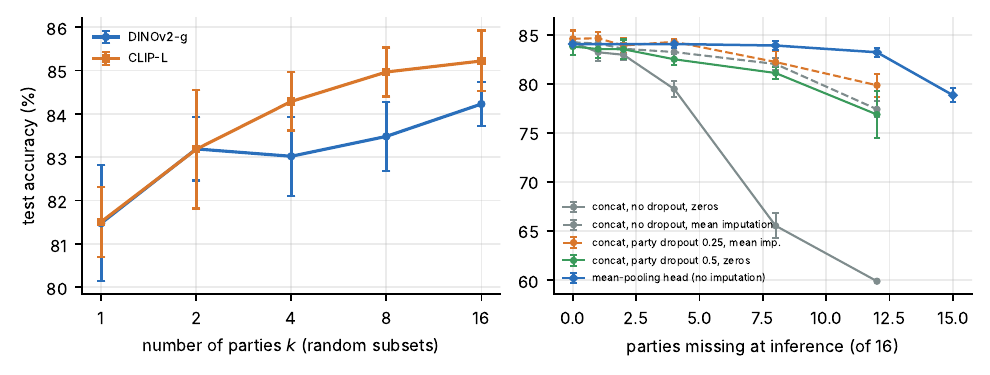}
\caption{VertiBench, DINOv2-g. Left: accuracy with $k$ randomly chosen parties (3 subsets $\times$ 5 seeds). Right: parties missing at inference for a concatenation head (missing uploads replaced by zeros or by the party's training mean, with and without party dropout during training) and for a head that averages per-party embeddings.}\label{fig:parties}
\end{figure}

\paragraph{Number of parties.}
The 16 VertiBench parties observe the same sensor at different dates and are largely redundant: with DINOv2-g, one party alone gives \soloMean\,\% on average (\soloMin--\soloMax), two parties \partiesKTwo\,\%, four \partiesKFour\,\%, eight \partiesKEight\,\% and all 16 \partiesKAll\,\% (Fig.~\ref{fig:parties}, left). This redundancy is a property of the benchmark: it limits what any method can gain by combining parties here, and it lets a suitable head tolerate missing parties (App.~\ref{app:pca}).

\begin{table}[tbp]
\caption{Frozen encoders on VertiBench (224\,px RGB, FedOnce-FM, 5 seeds). Params in millions, GFLOPs per image, $d$ per party. Bottom: each party uploads two encoders' features side by side (features standardised).}\label{tab:encoders}
\centering\scriptsize
\setlength{\tabcolsep}{3.5pt}
\begin{adjustbox}{max width=\linewidth}
\begin{tabular}{@{}lrrrccc@{}}
\toprule
Encoder & Params & GFLOPs & $d$ & Acc. (\%) & F1 (\%) & Linear acc. (\%)\\
\midrule
DINOv2 ViT-g/14 & 1136 & 599 & 1536 & 84.2\,{\scriptsize$\pm$0.6} & 81.9\,{\scriptsize$\pm$0.8} & 82.7\,{\scriptsize$\pm$0.4} \\
DINOv2 ViT-L/14 & 304 & 162 & 1024 & 83.3\,{\scriptsize$\pm$0.6} & 79.1\,{\scriptsize$\pm$1.9} & 82.4\,{\scriptsize$\pm$0.4} \\
DINOv2 ViT-B/14 & 87 & 46 & 768 & 82.3\,{\scriptsize$\pm$0.6} & 79.8\,{\scriptsize$\pm$2.4} & 81.0\,{\scriptsize$\pm$0.7} \\
DINOv2 ViT-S/14 & 22 & 12 & 384 & 81.8\,{\scriptsize$\pm$0.8} & 78.1\,{\scriptsize$\pm$0.9} & 79.8\,{\scriptsize$\pm$0.5} \\
CLIP ViT-L/14 & 303 & 162 & 1024 & 85.2\,{\scriptsize$\pm$0.8} & 82.1\,{\scriptsize$\pm$1.4} & 83.9\,{\scriptsize$\pm$0.5} \\
CLIP ViT-B/16 & 86 & 35 & 768 & 84.4\,{\scriptsize$\pm$0.4} & 82.4\,{\scriptsize$\pm$1.2} & 83.1\,{\scriptsize$\pm$0.6} \\
SigLIP ViT-B/16 & 93 & 35 & 768 & 81.6\,{\scriptsize$\pm$0.3} & 75.7\,{\scriptsize$\pm$1.0} & 80.7\,{\scriptsize$\pm$0.4} \\
ResNet-50, ImageNet (supervised) & 24 & 8 & 2048 & 80.9\,{\scriptsize$\pm$0.6} & 76.1\,{\scriptsize$\pm$0.7} & 79.8\,{\scriptsize$\pm$0.5} \\
ViT-B/14, random weights & 87 & 46 & 768 & 75.1\,{\scriptsize$\pm$1.1} & 70.3\,{\scriptsize$\pm$2.3} & 73.9\,{\scriptsize$\pm$0.5} \\ 
\midrule
\multicolumn{7}{@{}l}{\emph{Each party uploads two encoders' features (standardised)}}\\
DINOv2-g + CLIP-L & 1440 & 761 & 2560 & 86.2\,{\scriptsize$\pm$0.6} & 84.6\,{\scriptsize$\pm$1.2} & -- \\
CLIP-B + DINOv2-B & 172 & 81 & 1536 & 84.5\,{\scriptsize$\pm$0.4} & 83.0\,{\scriptsize$\pm$0.8} & -- \\
CLIP-L + CLIP-B & 389 & 197 & 1792 & 86.6\,{\scriptsize$\pm$0.9} & 85.0\,{\scriptsize$\pm$1.4} & -- \\ 
\bottomrule
\end{tabular}
\end{adjustbox}
\end{table}

\FloatBarrier

\section{Compression grid}\label{app:pca}

This appendix details the compression of the upload: the full grid of local PCA and quantisation from which the main text takes the knee of the frontier, and the limits of compressing without coordination.

\paragraph{Protocol.}
Because the encoder is frozen, each party can fit a PCA on its own training features (keeping $d'\le d$ components; the basis stays with the party) and quantise every coordinate uniformly to $b$ bits between its 1st and 99th training percentiles. The label owner trains the head on the de-quantised values. No labels, shared basis or coordination are needed, but the samples must still be aligned across parties; the few hundred bytes of quantiser bounds that each party sends once are not counted.

\begin{figure}[tbp]
\centering\includegraphics[width=0.78\linewidth]{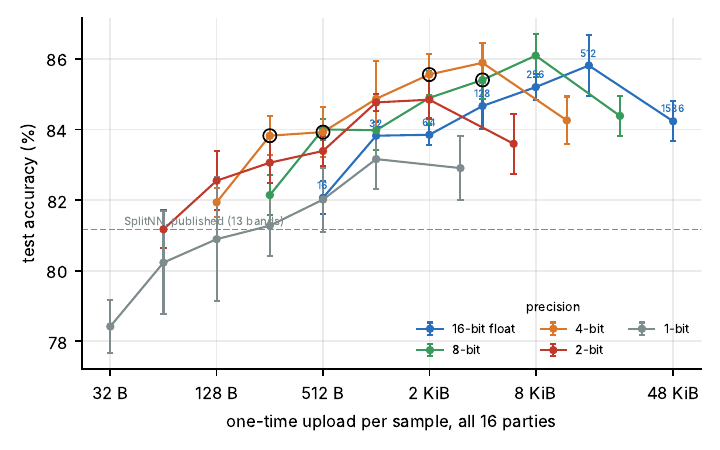}
\caption{VertiBench: accuracy versus one-time upload (bytes per sample, 16 parties) for per-party PCA (number of components annotated on the 16-bit curve) and uniform scalar quantisation of frozen DINOv2-g features, MLP head, 5 seeds. Circles: configuration with the best \emph{validation} accuracy under a budget of 256\,B, 512\,B, 2\,KiB and 48\,KiB.}\label{fig:pareto}
\end{figure}

\paragraph{Selection under a byte budget.}
On frozen DINOv2-g features we run the grid of Table~\ref{tab:pareto} (16 to 512 components or no PCA, 1 to 16 bits) and select, under each budget, the configuration with the best \emph{validation} accuracy, the cheaper one in case of equal validation accuracy (Fig.~\ref{fig:pareto}). For the 16 parties together, 256\,B per sample (\selTwoCfg) give \selTwoAcc\,\%, 512\,B (\selFiveCfg) \selFiveAcc\,\%, 2\,KiB (\selTwokCfg) \selTwokAcc\,\%, and the full budget selects \selFullCfg{} (\selFullBytes) at \selFullAcc\,\%, against \fullAcc\,\% for the uncompressed 48\,KiB. Moderate compression therefore costs nothing on this benchmark; with 4 bits or more, the PCA-256 and PCA-512 rows are even slightly above the uncompressed features, which we attribute, without having tested it, to a regularising effect on the small labelled set. Even one bit per feature keeps \cmpOneBit\,\%.

\paragraph{What the choice costs.}
Choosing $d'$ and $b$ on validation data, as above and for every compressed point of Fig.~\ref{fig:frontier}, is not free in a federation: the server trains and validates a head on each candidate, so it needs the codes of every candidate. The parties can send them all in their single upload, which keeps one sequential message but multiplies the bytes: the \sfGridTwokN{} candidates within 2\,KiB total \sfGridTwokKiB\,KiB per sample, still a third of the 48\,KiB of uncompressed DINOv2-g features. The byte axis of Fig.~\ref{fig:frontier} counts only the chosen configuration, as if the choice were known. A configuration fixed in advance costs nothing and, in our runs, little accuracy. On VertiBench's site-grouped folds, the configurations chosen on the official split reach \sfPrimAcc\,\% at 64\,B and \sfTwokFixAcc\,\% at 2\,KiB, against \sfNestSfAcc{} and \sfTwokAcc\,\% when the choice is made again inside every training fold. On WorldStrat, the VertiBench 2\,KiB choice applied by each party (PCA-256, 4 bits; 256\,B for the two parties) reaches \wpFixTwokFOne\,\% macro F1, against \wpNestedTwoFiveSixFOne\,\% for the per-fold choice at 256\,B and \wpClipLFOne\,\% without compression. The main comparisons of Sec.~\ref{sec:samefolds} rest on uncompressed uploads, which need no choice; its 64-byte row uses the configuration fixed on the official split on VertiBench and a per-fold choice on WorldStrat and MILK10k.

\paragraph{Other benchmarks.}
Compression is not free everywhere. On MILK10k a per-party PCA-256 slightly lowers the macro F1 of the concatenation head (\mrGPca, \mrCPca{} and \mrMPca\,\% against \mrGCat, \mrCCat{} and \mrMCat\,\% with DINOv2-g, CLIP-L and MONET; Table~\ref{tab:milkreg}). On WorldStrat, PCA-256 per party changes IPCC and LCCS F1 by \wpIpccPca{} and \wpLccsPca{} points relative to concatenation of the same inputs (Table~\ref{tab:wsfusion}).

\paragraph{Missing parties.}
A concatenation head breaks when parties are missing at inference and their uploads are replaced by zeros (\missZeroEightZ\,\% with 8 of 16 missing, \missZeroTwelveZ\,\% with 12); imputing the party's training mean (\missZeroTwelveM\,\% with 12 missing) or training with party dropout 0.5 (\missHTwelveZ\,\%) repairs most of it (Fig.~\ref{fig:parties}, right). A pooling head (App.~\ref{app:repro}) needs neither: it reaches \poolGMean\,\% with all parties, \poolMissTwelve\,\% with 12 missing and still \poolMissFifteen\,\% with a single party left. It requires a shared feature space, however, and uncoordinated compression removes it: after per-party PCA-64, whose bases differ between parties, the pooling head drops to \poolGPcaMean\,\%, while concatenation of the same uploads keeps \poolGPcaConcat\,\%. Nor does it apply to parties with different modalities or encoders. Local compression and robustness to missing parties must thus be traded off, unless the parties agree on a common basis (e.g.\ one fitted on public images; not tested).

\begin{table}[tbp]
\caption{The compression grid of Fig.~\ref{fig:pareto} (VertiBench, DINOv2-g, MLP head, 5 seeds). $d'$: PCA components per party (1536: no PCA); $b$: bits per coordinate; upload: one-time payload per sample over the 16 parties. Validation accuracy (seed mean) is the selection criterion; test accuracy and AUC are mean\,$\pm$\,std.}\label{tab:pareto}
\centering\scriptsize
\setlength{\tabcolsep}{4pt}
\begin{tabular}{@{}rrrccc@{}}
\toprule
$d'$ & $b$ & Upload & Val.\ acc.\ (\%) & Test acc.\ (\%) & AUC (\%)\\
\midrule
1536 & 16 & 48\,KiB & 86.2 & 84.2\,{\scriptsize$\pm$0.6} & 95.7\,{\scriptsize$\pm$0.2} \\
1536 & 8 & 24\,KiB & 86.1 & 84.4\,{\scriptsize$\pm$0.6} & 95.7\,{\scriptsize$\pm$0.2} \\
1536 & 4 & 12\,KiB & 85.8 & 84.3\,{\scriptsize$\pm$0.7} & 95.8\,{\scriptsize$\pm$0.2} \\
1536 & 2 & 6\,KiB & 85.9 & 83.6\,{\scriptsize$\pm$0.9} & 95.5\,{\scriptsize$\pm$0.4} \\
1536 & 1 & 3\,KiB & 85.0 & 82.9\,{\scriptsize$\pm$0.9} & 95.2\,{\scriptsize$\pm$0.3} \\
512 & 16 & 16\,KiB & 86.6 & 85.8\,{\scriptsize$\pm$0.9} & 96.0\,{\scriptsize$\pm$0.2} \\
512 & 8 & 8\,KiB & 86.7 & 86.1\,{\scriptsize$\pm$0.6} & 96.1\,{\scriptsize$\pm$0.2} \\
512 & 4 & 4\,KiB & 86.6 & 85.9\,{\scriptsize$\pm$0.6} & 96.0\,{\scriptsize$\pm$0.2} \\
512 & 2 & 2\,KiB & 85.4 & 84.8\,{\scriptsize$\pm$0.5} & 95.8\,{\scriptsize$\pm$0.2} \\
512 & 1 & 1\,KiB & 85.3 & 83.2\,{\scriptsize$\pm$0.9} & 94.9\,{\scriptsize$\pm$0.3} \\
256 & 16 & 8\,KiB & 86.7 & 85.2\,{\scriptsize$\pm$0.4} & 96.0\,{\scriptsize$\pm$0.2} \\
256 & 8 & 4\,KiB & 86.7 & 85.4\,{\scriptsize$\pm$0.5} & 96.0\,{\scriptsize$\pm$0.1} \\
256 & 4 & 2\,KiB & 86.6 & 85.6\,{\scriptsize$\pm$0.6} & 96.0\,{\scriptsize$\pm$0.1} \\
256 & 2 & 1\,KiB & 85.3 & 84.8\,{\scriptsize$\pm$0.2} & 95.7\,{\scriptsize$\pm$0.1} \\
256 & 1 & 512\,B & 84.8 & 82.0\,{\scriptsize$\pm$0.9} & 94.5\,{\scriptsize$\pm$0.3} \\
128 & 16 & 4\,KiB & 85.9 & 84.7\,{\scriptsize$\pm$0.7} & 95.7\,{\scriptsize$\pm$0.1} \\
128 & 8 & 2\,KiB & 86.0 & 84.9\,{\scriptsize$\pm$0.8} & 95.7\,{\scriptsize$\pm$0.1} \\
128 & 4 & 1\,KiB & 86.3 & 84.9\,{\scriptsize$\pm$1.1} & 95.7\,{\scriptsize$\pm$0.1} \\
128 & 2 & 512\,B & 84.8 & 83.4\,{\scriptsize$\pm$0.4} & 95.3\,{\scriptsize$\pm$0.2} \\
128 & 1 & 256\,B & 83.6 & 81.3\,{\scriptsize$\pm$0.9} & 94.1\,{\scriptsize$\pm$0.2} \\
64 & 16 & 2\,KiB & 86.0 & 83.8\,{\scriptsize$\pm$0.3} & 95.6\,{\scriptsize$\pm$0.1} \\
64 & 8 & 1\,KiB & 86.1 & 84.0\,{\scriptsize$\pm$0.6} & 95.6\,{\scriptsize$\pm$0.1} \\
64 & 4 & 512\,B & 85.9 & 83.9\,{\scriptsize$\pm$0.7} & 95.6\,{\scriptsize$\pm$0.1} \\
64 & 2 & 256\,B & 84.6 & 83.1\,{\scriptsize$\pm$0.6} & 95.1\,{\scriptsize$\pm$0.1} \\
64 & 1 & 128\,B & 83.1 & 80.9\,{\scriptsize$\pm$1.8} & 93.3\,{\scriptsize$\pm$0.4} \\
32 & 16 & 1\,KiB & 85.4 & 83.8\,{\scriptsize$\pm$0.4} & 95.0\,{\scriptsize$\pm$0.1} \\
32 & 8 & 512\,B & 85.1 & 84.0\,{\scriptsize$\pm$0.3} & 95.1\,{\scriptsize$\pm$0.2} \\
32 & 4 & 256\,B & 84.7 & 83.8\,{\scriptsize$\pm$0.5} & 95.2\,{\scriptsize$\pm$0.2} \\
32 & 2 & 128\,B & 83.8 & 82.5\,{\scriptsize$\pm$0.8} & 94.3\,{\scriptsize$\pm$0.4} \\
32 & 1 & 64\,B & 82.2 & 80.2\,{\scriptsize$\pm$1.5} & 92.6\,{\scriptsize$\pm$0.6} \\
16 & 16 & 512\,B & 84.4 & 82.1\,{\scriptsize$\pm$0.5} & 94.2\,{\scriptsize$\pm$0.2} \\
16 & 8 & 256\,B & 84.6 & 82.1\,{\scriptsize$\pm$0.6} & 94.2\,{\scriptsize$\pm$0.2} \\
16 & 4 & 128\,B & 84.4 & 81.9\,{\scriptsize$\pm$0.4} & 94.2\,{\scriptsize$\pm$0.2} \\
16 & 2 & 64\,B & 82.7 & 81.2\,{\scriptsize$\pm$0.5} & 93.2\,{\scriptsize$\pm$0.3} \\
16 & 1 & 32\,B & 81.6 & 78.4\,{\scriptsize$\pm$0.7} & 90.8\,{\scriptsize$\pm$0.5} \\ 
\bottomrule
\end{tabular}
\end{table}

\FloatBarrier

\section{VertiBench audit}\label{app:audit}

This appendix supports contribution C1: it details the audit of the official VertiBench Satellite split and the paired tests behind the comparisons with SplitNN in the main text.

\paragraph{Mapping to source areas.}
Image fingerprints match \auMapTrain{} training and \auMapTest{} test samples to distinct WorldStrat areas (5th-percentile correlation \auScore); \auMapOverlap{} areas appear in both splits. The other \sfNUnmatched{} samples (65 training, 13 test) have no confident match, so we cannot tell whether they have siblings: they are left out of the sibling counts below and form one group each in the site-grouped folds. On the matched areas only, FedOnce-FM with CLIP-L features leads SplitNN by \sfClipMatchDelta{} points ($[\sfClipMatchLo,\sfClipMatchHi]$), against \sfClipDelta{} on all areas.

\paragraph{Siblings, confounded with class.}
The split is not grouped by site, however: \auSibN{} test samples (\auSibShare\,\%) have a training tile from the same site, all from the two sources whose sites are cut into $3\times3$ tiles. They account for \auSibN{} of the 113 test samples in classes 0 and 1, so the \auNoSibN{} test samples without a known sibling are almost all of classes 2 and 3, and class and sibling effects cannot be separated. Table~\ref{tab:audit} gives each head's accuracy on the two subsets. SplitNN is markedly more accurate with siblings (\auSnSib{} vs.\ \auSnNoSib\,\%); the FedOnce-FM heads are similarly accurate on both (CLIP-L: \auClipSib{} vs.\ \auClipNoSib\,\%), and the CLIP logit heads and frozen split learning are \emph{less} accurate with siblings. The margins over SplitNN are therefore larger on the subset without siblings.

\paragraph{Paired tests.}
The three-seed SplitNN re-run that retains test probabilities averages \auSnAll\,\% accuracy, versus \reproAcc\,\% over five seeds in Table~\ref{tab:main}. We pair test predictions after averaging probabilities over the same three seeds per method (95\,\% paired bootstrap interval, 10{,}000 resamples). On the whole test set, the intervals of the two CLIP FedOnce-FM MLPs, the three logit heads and CLIP-B split learning with LoRA exclude zero; those of DINOv2-g's FedOnce-FM MLP ($+\pairSnGDiff$ points, $[\pairSnGLo,\pairSnGHi]$) and frozen CLIP-B split learning do not (Table~\ref{tab:audit}). Without known siblings every margin grows and all intervals exclude zero (CLIP-L: $\pairSnClipNoSibDiff$ points, $[\pairSnClipNoSibLo,\pairSnClipNoSibHi]$). LoRA itself is unstable across seeds (\seedLoraMin{} to \seedLoraMax\,\%), so averaging its predictions over seeds helps it most: its three-seed ensemble is \ensGainLora{} points above its mean seed, against \ensGainSn{} for SplitNN and $\ensGainClip$ and \ensGainClipB{} for the CLIP-L and CLIP-B FedOnce-FM heads. Seed by seed, it leads SplitNN by $\seedPairLoraSnMin$ to $+\seedPairLoraSnMax$ points and differs from the FedOnce-FM CLIP-B head by $\seedPairLoraClipBMin$ to $+\seedPairLoraClipBMax$ points; paired as ensembles over the same seeds, its lead over that head is $\pairLoraHeadDiff$ points ($[\pairLoraHeadLo,\pairLoraHeadHi]$).

\paragraph{Nearest public image.}
The retrieval attacker of App.~\ref{app:privacy} does not owe its success to siblings: across test uploads, the label of the nearest public training image in CLIP-L space matches in \nnPubAll\,\% of the cases (\nnPubSib\,\% with known siblings, \nnPubNoSib\,\% without), and the neighbour is itself a sibling in just \nnPubIsSib\,\% of the sibling cases, about 5\,\% overall.

\begin{table}[tbp]
\caption{VertiBench audit. Test accuracy (\%) on all 785 test samples, on the \auSibN{} with a training tile from the same site and on the \auNoSibN{} without; paired gain over SplitNN in points with 95\,\% paired bootstrap interval, on all samples and without siblings. Accuracies are means over 3 seeds; gains compare the predictions averaged over the same 3 seeds (one ensemble per method), so they differ from the difference of the accuracy columns.}\label{tab:audit}
\centering\scriptsize
\setlength{\tabcolsep}{3pt}
\begin{adjustbox}{max width=\linewidth}
\begin{tabular}{@{}lccccc@{}}
\toprule
& \multicolumn{3}{c}{Accuracy (\%), mean over seeds} & Ensemble gain over SplitNN, all & Ensemble gain, no sibling\\
\cmidrule(lr){2-4}
Head & all & sibling & no sibling & points [95\,\% CI] & points [95\,\% CI]\\
\midrule
SplitNN, VertiBench recipe & \auSnAll & \auSnSib & \auSnNoSib & -- & --\\
\midrule
FedOnce-FM MLP, CLIP-L & \auClipAll & \auClipSib & \auClipNoSib & $\pairSnClipDiff$ $[\pairSnClipLo,\pairSnClipHi]$ & $\pairSnClipNoSibDiff$ $[\pairSnClipNoSibLo,\pairSnClipNoSibHi]$\\
FedOnce-FM MLP, CLIP-B & \auClipBAll & \auClipBSib & \auClipBNoSib & $\pairSnClipBDiff$ $[\pairSnClipBLo,\pairSnClipBHi]$ & $\pairSnClipBNoSibDiff$ $[\pairSnClipBNoSibLo,\pairSnClipBNoSibHi]$\\
FedOnce-FM MLP, DINOv2-g & \auGAll & \auGSib & \auGNoSib & $\pairSnGDiff$ $[\pairSnGLo,\pairSnGHi]$ & $\pairSnGNoSibDiff$ $[\pairSnGNoSibLo,\pairSnGNoSibHi]$\\
\midrule
Logit head, CLIP-L & \auLgClipAll & \auLgClipSib & \auLgClipNoSib & $\pairSnLgClipDiff$ $[\pairSnLgClipLo,\pairSnLgClipHi]$ & $\pairSnLgClipNoSibDiff$ $[\pairSnLgClipNoSibLo,\pairSnLgClipNoSibHi]$\\
Logit head, CLIP-B & \auLgClipBAll & \auLgClipBSib & \auLgClipBNoSib & $\pairSnLgClipBDiff$ $[\pairSnLgClipBLo,\pairSnLgClipBHi]$ & $\pairSnLgClipBNoSibDiff$ $[\pairSnLgClipBNoSibLo,\pairSnLgClipBNoSibHi]$\\
Logit head, DINOv2-g & \auLgGAll & \auLgGSib & \auLgGNoSib & $\pairSnLgGDiff$ $[\pairSnLgGLo,\pairSnLgGHi]$ & $\pairSnLgGNoSibDiff$ $[\pairSnLgGNoSibLo,\pairSnLgGNoSibHi]$\\
\midrule
Split learning, CLIP-B frozen & \auSplitFrozenAll & \auSplitFrozenSib & \auSplitFrozenNoSib & $\pairSnSplitFrozenDiff$ $[\pairSnSplitFrozenLo,\pairSnSplitFrozenHi]$ & $\pairSnSplitFrozenNoSibDiff$ $[\pairSnSplitFrozenNoSibLo,\pairSnSplitFrozenNoSibHi]$\\
Split learning, CLIP-B LoRA & \auLoraAll & \auLoraSib & \auLoraNoSib & $\pairSnLoraDiff$ $[\pairSnLoraLo,\pairSnLoraHi]$ & $\pairSnLoraNoSibDiff$ $[\pairSnLoraNoSibLo,\pairSnLoraNoSibHi]$\\
\bottomrule
\end{tabular}
\end{adjustbox}
\end{table}

\FloatBarrier

\section{MILK10k details}\label{app:milk}

This appendix supports contribution C2: it gives the party combinations, fusion heads and regularisation checks behind the frozen MILK10k rows of Table~\ref{tab:freeze}, and the same-recipe comparison of frozen and adapted backbones. Figure~\ref{fig:frontier-axes}d--f places the MILK10k points on the other axes of the cost accounting.

\begin{table}[tbp]
\caption{MILK10k, all methods (2 parties, 5 folds, class-balanced loss). Split learning trains the bottoms with the server's gradients; FedOnce-FM rows use frozen features and an MLP head (concatenation, or late fusion on features averaged over 8 rotations and flips). Upload per training sample: over all training epochs for split learning (30 for ResNet-18 from scratch, 20 from ImageNet, 10 for ViTs), once for FedOnce-FM. Time: minutes per fold (FedOnce-FM: encoding, estimated).}\label{tab:freeze}
\centering\scriptsize
\setlength{\tabcolsep}{3pt}
\begin{adjustbox}{max width=\linewidth}
\begin{tabular}{@{}llrrrccc@{}}
\toprule
Party models & Training & Trainable & Upload & Time & F1 (\%) & Bal.\ acc.\ (\%) & Acc.\ (\%)\\
\midrule
ResNet-18, scratch & split, 30 ep. & 23.4\,M & 120\,KiB & 1.0 & 39.8\,{\scriptsize$\pm$0.6} & 44.7\,{\scriptsize$\pm$0.3} & 49.9\,{\scriptsize$\pm$2.2} \\
ResNet-18, ImageNet & split, 20 ep. & 23.4\,M & 80\,KiB & 0.7 & 51.4\,{\scriptsize$\pm$3.8} & 53.8\,{\scriptsize$\pm$3.3} & 63.2\,{\scriptsize$\pm$4.2} \\
DINOv2-B, LoRA & split, 10 ep. & 2.7\,M & 60\,KiB & 1.8 & 63.6\,{\scriptsize$\pm$3.3} & 63.8\,{\scriptsize$\pm$2.9} & 74.9\,{\scriptsize$\pm$1.8} \\
DINOv2-B, fine-tuned & split, 10 ep. & 174.7\,M & 60\,KiB & 1.9 & 62.5\,{\scriptsize$\pm$1.7} & 63.1\,{\scriptsize$\pm$1.6} & 74.2\,{\scriptsize$\pm$1.2} \\
CLIP-B, LoRA & split, 10 ep. & 2.7\,M & 60\,KiB & 1.4 & 59.7\,{\scriptsize$\pm$1.9} & 61.1\,{\scriptsize$\pm$1.0} & 70.9\,{\scriptsize$\pm$2.7} \\
\midrule
DINOv2-B, frozen & one-shot & 1.5\,M & 3\,KiB & 0.1 & 56.2\,{\scriptsize$\pm$1.9} & 57.1\,{\scriptsize$\pm$2.0} & 68.6\,{\scriptsize$\pm$1.3} \\
CLIP-B, frozen & one-shot & 1.5\,M & 3\,KiB & 0.1 & 55.2\,{\scriptsize$\pm$1.7} & 56.7\,{\scriptsize$\pm$1.6} & 66.8\,{\scriptsize$\pm$1.4} \\
DINOv2-g, frozen & one-shot & 3.1\,M & 6\,KiB & 0.8 & 57.3\,{\scriptsize$\pm$2.6} & 58.9\,{\scriptsize$\pm$3.2} & 68.6\,{\scriptsize$\pm$1.4} \\
CLIP-L, frozen & one-shot & 2.1\,M & 4\,KiB & 0.3 & 57.0\,{\scriptsize$\pm$1.7} & 58.3\,{\scriptsize$\pm$2.5} & 68.7\,{\scriptsize$\pm$1.5} \\
\midrule
DINOv2-B, frozen, 8 views, late fusion & one-shot & 1.6\,M & 3\,KiB & 0.8 & 58.9\,{\scriptsize$\pm$2.3} & 59.6\,{\scriptsize$\pm$3.1} & 70.6\,{\scriptsize$\pm$0.7} \\
CLIP-B, frozen, 8 views, late fusion & one-shot & 1.6\,M & 3\,KiB & 0.6 & 58.5\,{\scriptsize$\pm$1.7} & 58.3\,{\scriptsize$\pm$1.6} & 70.7\,{\scriptsize$\pm$1.8} \\
DINOv2-g, frozen, 8 views, late fusion & one-shot & 3.1\,M & 6\,KiB & 6.3 & 60.5\,{\scriptsize$\pm$2.6} & 61.0\,{\scriptsize$\pm$2.9} & 71.5\,{\scriptsize$\pm$1.2} \\ 
\bottomrule
\end{tabular}
\end{adjustbox}
\end{table}

\paragraph{Real modalities complement each other little.}
The dermoscopic image alone gives \milkGDerm\,\% macro F1 with DINOv2-g, the clinical photograph \milkGClin\,\%, the metadata \milkMeta\,\% (Table~\ref{tab:milk}). Concatenating the two images adds less than one point over the dermoscopy (\milkGBoth\,\%), three points with CLIP-L (\milkCDerm{} $\to$ \milkCBoth\,\%); the metadata add at most one point on top. The general-purpose encoders match or beat the medical ones (BiomedCLIP, MONET). Splitting the dermoscopy into two halves, as split benchmarks do, \emph{loses} information instead: \milkGHalves\,\% against \milkGDerm\,\% for the whole image, because each party's encoder sees half a lesion. Two caveats apply to all MILK10k numbers: folds are drawn over lesions, as the release has no patient identifiers, and each test fold holds only 40 to 61 lesions of the two rarest classes.

\paragraph{How the parties are combined matters as much as the encoder.}
A concatenation MLP under-uses the weaker party. Training one head per party and averaging their log-probabilities (late fusion) is better for every encoder (Table~\ref{tab:milkfusion}): \mfGLate\,\% instead of \mfGCat\,\% with DINOv2-g, \mfCLate\,\% instead of \mfCCat\,\% with CLIP-L, \mfGMLate\,\% when each party uploads DINOv2-g and MONET features; with DINOv2-g, the two parties together then reach \mfGLate\,\%, about three points more than the dermoscopic party alone (\milkGDerm\,\%). Late fusion also suits VFL: each party's head can be trained, audited and dropped independently. The gain is bounded by the data: \mfGBoth\,\% of the lesions are misclassified by both single-party heads, against \mfGIndep\,\% if their errors were independent---the two modalities fail on the same, intrinsically hard lesions.

\paragraph{Over-fitting or modality competition?}
With 3{,}100 training lesions and 2--3k input dimensions, the concatenation head could simply over-fit. Three observations speak against this being the main cause (Table~\ref{tab:milkreg}). First, regularising it---input dropout, Gaussian feature noise, feature mixup, a per-party PCA---gains at most one point and never reaches late fusion. Second, late fusion does not need its tuned weight: a fixed weight of 0.5 does as well (\mrGLateHalf\,\% with DINOv2-g); paired by fold, it beats concatenation by \mrGPairD\,$\pm$\,\mrGPairS{} points with DINOv2-g (\mrGPairW{} folds out of 5), \mrCPairD\,$\pm$\,\mrCPairS{} with CLIP-L (\mrCPairW/5) and \mrMPairD\,$\pm$\,\mrMPairS{} with MONET (\mrMPairW/5). Third, its advantage does not shrink with more data, as over-fitting would predict: it grows from 25\,\% to 100\,\% of the training folds for CLIP-L and MONET. Nor is it an artefact of our early-stopping rule on the unweighted validation loss: when both heads stop on the class-weighted validation loss or on the validation macro F1, late fusion still wins by \mrStopMin{} to \mrStopMax{} points over \mrStopN{} comparisons (DINOv2-g, CLIP-L, DINOv2-B, CLIP-B; stopping on the weighted loss lowers every head by up to \mrWlossDropMax{} points), and weight decay on the concatenation head leaves a gap of \mrWdMin{} to \mrWdMax{} points. The pattern rather matches the \emph{modality competition} documented for jointly trained multimodal networks~\cite{wang2020makes,huang2022modality,peng2022balanced}: a joint head learns the dominant dermoscopy first and stops before exploiting the clinical photograph, whereas separate heads must each use their own modality fully; the validation-tuned late fusion gives the weaker clinical party a weight of 0.3 to 0.5. Augmentation helps in image space, not in feature space: the parties can encode the 8 rotations and flips of each photograph once (8 times the encoding cost) and upload the mean, which raises late fusion to \mrGLateViews\,\% (DINOv2-g), \mrMLateViews\,\% (MONET), \fzViewsB\,\% (DINOv2-B) and \fzViewsCb\,\% (CLIP-B) at no extra communication. With CLIP-L it helps late fusion little (\mrCLateViews\,\%); there the best head is the concatenation trained on one of the 8 uploaded views per epoch (\mrCCatSampled\,\%, at 8 times the upload).

\paragraph{Frozen versus adapted under the same recipe.}
The frozen and adapted rows of Table~\ref{tab:freeze} differ in more than freezing (augmentation, head, standardisation, optimiser and schedule). In a paired re-run we therefore use the same split-learning recipe with frozen and LoRA bottoms. For DINOv2-B this gives \srFrozenB\,\% macro F1 frozen versus \srLoraB\,\% with LoRA (paired gain $\srGapB\pm\srGapSdB$ points, \srWinsB/5 folds); for CLIP-B, \srFrozenCb\,\% versus \srLoraCb\,\% ($\srGapCb\pm\srGapSdCb$ points, \srWinsCb/5 folds). Relative to the FedOnce-FM MLPs, freezing under the split recipe shifts F1 by $\srVsHeadB$ and $\srVsHeadCb$ points, respectively, so the larger same-recipe LoRA gain for CLIP-B partly reflects its weaker frozen baseline under that recipe. Adaptation wins on MILK10k under both recipes. LoRA split learning with DINOv2-B appears with three values across our earlier tables on the lesion folds: \frMilkBest\,\% in the main run (Tables~\ref{tab:summary} and~\ref{tab:freeze}), \rdSplitFOne\,\% in the re-run of the same recipe for the rounds and one-party experiments (Table~\ref{tab:milkfour}), and \srLoraB\,\% in this paired comparison, whose recipe differs; Table~\ref{tab:commvfl} adds a fourth re-run (\scCommMlSpFOne\,\%, SplitNN $Q{=}1$ of the communication comparison, with validation traffic included).

\paragraph{One party or two, frozen or adapted.}
To separate the gain of federation from that of adaptation, we re-ran LoRA split learning with DINOv2-B bottoms on the same lesion folds and seeds with one image party only (Table~\ref{tab:milkfour}). The second party adds about as much whether the encoder is frozen or adapted, and adaptation adds about as much with one party as with two. With LoRA, the dermoscopic party alone reaches \rdSplitDermOnlyFOne\,\%, \rdSplitDermOnlyGap{} points below both parties; the clinical party alone stays far below (\rdSplitClinOnlyFOne\,\%), and adding the dermoscopic party to it gains $\rdSplitClinOnlyGap\pm\rdSplitClinOnlyGapSd$ points (\rdSplitClinOnlyWins/5 folds).

\begin{table}[tbp]
\caption{MILK10k, one encoder (DINOv2-B): macro F1 (\%) with one or two image parties, frozen (FedOnce-FM, 8 views, late fusion for two parties) or adapted with LoRA by split learning (same recipe, same folds and seeds), means over 5 lesion folds. Second party: paired gain, mean\,$\pm$\,std over folds, folds won and corrected resampled $t$-test~\cite{nadeau2003inference}.}\label{tab:milkfour}
\centering\scriptsize
\begin{tabular}{@{}lccc@{}}
\toprule
Encoder & Dermoscopy alone & Clinical + dermoscopy & Second party\\
\midrule
FedOnce-FM (frozen) & \rdFrozenDermB & \fzViewsB & $+\rdSecondFrozen$\\
LoRA, split learning & \rdSplitDermOnlyFOne & \rdSplitFOne & $+\rdSplitDermOnlyGap\pm\rdSplitDermOnlyGapSd$ (\rdSplitDermOnlyWins/5, $p=\rdSplitDermOnlyGapP$)\\
\midrule
Adaptation & $+\rdAdaptOne$ & $+\rdAdaptTwo$ & \\
\bottomrule
\end{tabular}
\end{table}

\begin{table}[tbp]
\caption{MILK10k: macro F1 (\%) of FedOnce-FM heads on frozen features for every combination of parties (5 folds, class-balanced MLP head). Bottom: the usual practice of splitting one image into a left and a right party.}\label{tab:milk}
\centering\scriptsize
\setlength{\tabcolsep}{3.5pt}
\begin{adjustbox}{max width=\linewidth}
\begin{tabular}{@{}lcccc@{}}
\toprule
Parties & DINOv2-g & CLIP-L & BiomedCLIP & MONET \\
\midrule
clinical photo (A) & 51.1\,{\scriptsize$\pm$2.2} & 50.8\,{\scriptsize$\pm$2.7} & 46.1\,{\scriptsize$\pm$1.3} & 51.2\,{\scriptsize$\pm$1.1} \\
dermoscopy (B) & 56.7\,{\scriptsize$\pm$2.6} & 54.1\,{\scriptsize$\pm$1.8} & 49.7\,{\scriptsize$\pm$2.3} & 54.4\,{\scriptsize$\pm$1.0} \\
\midrule
metadata (C) & 27.8\,{\scriptsize$\pm$1.7} & 27.8\,{\scriptsize$\pm$1.7} & 27.8\,{\scriptsize$\pm$1.7} & 27.8\,{\scriptsize$\pm$1.7} \\
A + B & 57.3\,{\scriptsize$\pm$2.6} & 57.0\,{\scriptsize$\pm$1.7} & 52.7\,{\scriptsize$\pm$1.7} & 55.9\,{\scriptsize$\pm$0.3} \\
B + C & 57.4\,{\scriptsize$\pm$2.0} & 54.3\,{\scriptsize$\pm$1.4} & 51.6\,{\scriptsize$\pm$3.2} & 55.2\,{\scriptsize$\pm$0.8} \\
A + B + C & 57.5\,{\scriptsize$\pm$1.8} & 56.8\,{\scriptsize$\pm$3.0} & 53.7\,{\scriptsize$\pm$1.5} & 56.7\,{\scriptsize$\pm$1.0} \\
\midrule
dermoscopy, left + right halves & 52.1\,{\scriptsize$\pm$0.5} & 51.1\,{\scriptsize$\pm$3.0} & 46.8\,{\scriptsize$\pm$1.0} & 50.9\,{\scriptsize$\pm$1.5} \\
dermoscopy, left half only & 51.4\,{\scriptsize$\pm$1.5} & 48.4\,{\scriptsize$\pm$2.4} & 44.3\,{\scriptsize$\pm$1.7} & 48.6\,{\scriptsize$\pm$0.5} \\
clinical, left + right halves & 48.7\,{\scriptsize$\pm$0.8} & 47.5\,{\scriptsize$\pm$1.5} & 43.4\,{\scriptsize$\pm$2.2} & 47.8\,{\scriptsize$\pm$2.2} \\ 
\bottomrule
\end{tabular}
\end{adjustbox}
\end{table}

\begin{table}[tbp]
\caption{MILK10k: how the label owner combines the clinical (A) and dermoscopic (B) uploads (macro F1, \%, 5 folds). Late fusion: one head per party, log-probabilities averaged with a weight chosen on the validation fold. Branches: per-party projection, auxiliary per-party losses and modality dropout (0.3). Last column: share of test lesions misclassified by both single-party heads, and (in brackets) what it would be if their errors were independent.}\label{tab:milkfusion}
\centering\scriptsize
\setlength{\tabcolsep}{3pt}
\begin{adjustbox}{max width=\linewidth}
\begin{tabular}{@{}lcccccc@{}}
\toprule
Encoder & B alone & A+B concat & A+B late fusion & A+B branches & A+B+C branches & Both wrong (\%)\\
\midrule
DINOv2-g & 56.7\,{\scriptsize$\pm$2.6} & 57.3\,{\scriptsize$\pm$2.6} & 59.6\,{\scriptsize$\pm$3.2} & 58.7\,{\scriptsize$\pm$3.3} & 59.7\,{\scriptsize$\pm$1.9} & 19.9 (12.3) \\
CLIP-L & 54.1\,{\scriptsize$\pm$1.8} & 57.0\,{\scriptsize$\pm$1.7} & 59.0\,{\scriptsize$\pm$3.1} & 57.2\,{\scriptsize$\pm$2.0} & 59.6\,{\scriptsize$\pm$1.5} & 20.6 (12.7) \\
MONET & 54.4\,{\scriptsize$\pm$1.0} & 55.9\,{\scriptsize$\pm$0.3} & 57.9\,{\scriptsize$\pm$1.1} & 57.1\,{\scriptsize$\pm$1.5} & 58.2\,{\scriptsize$\pm$1.4} & 21.0 (12.6) \\
DINOv2-g + CLIP-L & 57.2\,{\scriptsize$\pm$1.8} & 59.4\,{\scriptsize$\pm$2.5} & 59.8\,{\scriptsize$\pm$2.7} & 59.8\,{\scriptsize$\pm$2.2} & 59.3\,{\scriptsize$\pm$1.5} & 19.4 (11.3) \\
DINOv2-g + MONET & 57.9\,{\scriptsize$\pm$1.1} & 59.7\,{\scriptsize$\pm$2.1} & 60.8\,{\scriptsize$\pm$2.8} & 59.2\,{\scriptsize$\pm$2.9} & 59.2\,{\scriptsize$\pm$2.0} & 19.5 (11.2) \\ 
\bottomrule
\end{tabular}
\end{adjustbox}
\end{table}

\begin{table}[tbp]
\caption{MILK10k, clinical + dermoscopic parties: is the concatenation head over-fitting? Macro F1 (\%, 5 folds). Top: regularising the concatenation head versus late fusion. Middle: augmentation precomputed once by the parties (8 rotations and flips of each photograph). Bottom: gap between late fusion (fixed weight) and concatenation when the training folds are subsampled, and under other early-stopping rules than the unweighted validation loss.}\label{tab:milkreg}
\centering\scriptsize
\setlength{\tabcolsep}{3.5pt}
\begin{adjustbox}{max width=\linewidth}
\begin{tabular}{@{}lccc@{}}
\toprule
Head & DINOv2-g & CLIP-L & MONET\\
\midrule
concat MLP & 57.3\,{\scriptsize$\pm$2.6} & 57.0\,{\scriptsize$\pm$1.7} & 55.9\,{\scriptsize$\pm$0.3} \\
\quad + input dropout 0.5 & 57.7\,{\scriptsize$\pm$2.3} & 56.9\,{\scriptsize$\pm$2.1} & 56.7\,{\scriptsize$\pm$0.5} \\
\quad + Gaussian feature noise & 57.5\,{\scriptsize$\pm$1.3} & 56.2\,{\scriptsize$\pm$2.7} & 56.1\,{\scriptsize$\pm$0.6} \\
\quad + feature mixup & 57.0\,{\scriptsize$\pm$2.3} & 55.8\,{\scriptsize$\pm$2.7} & 55.5\,{\scriptsize$\pm$1.0} \\
\quad + PCA-256 per party & 57.1\,{\scriptsize$\pm$2.6} & 55.6\,{\scriptsize$\pm$2.6} & 54.5\,{\scriptsize$\pm$1.4} \\
late fusion, weight tuned on validation & 59.6\,{\scriptsize$\pm$3.2} & 59.0\,{\scriptsize$\pm$3.1} & 57.9\,{\scriptsize$\pm$1.1} \\
late fusion, fixed weight 0.5 & 59.8\,{\scriptsize$\pm$3.1} & 59.2\,{\scriptsize$\pm$3.2} & 58.2\,{\scriptsize$\pm$1.4} \\
\midrule
concat MLP, mean of 8 views (upload $\times$1) & 57.9\,{\scriptsize$\pm$1.8} & 57.8\,{\scriptsize$\pm$2.3} & 57.8\,{\scriptsize$\pm$1.1} \\
concat MLP, 8 views sampled (upload $\times$8) & 57.8\,{\scriptsize$\pm$2.0} & 59.5\,{\scriptsize$\pm$2.5} & 57.1\,{\scriptsize$\pm$1.1} \\
late fusion, mean of 8 views (upload $\times$1) & 60.5\,{\scriptsize$\pm$2.6} & 59.3\,{\scriptsize$\pm$2.9} & 59.8\,{\scriptsize$\pm$0.8} \\
\midrule
late $-$ concat, 25\,\% of the training folds & +1.5 & -0.2 & +0.7 \\
late $-$ concat, 50\,\% of the training folds & +1.0 & +1.5 & +2.1 \\
late $-$ concat, 100\,\% of the training folds & +2.4 & +2.2 & +2.2 \\
\midrule
late $-$ concat, stopping on the class-weighted val.\ loss & +0.7 & +1.2 & -- \\
late $-$ concat, stopping on the val.\ macro F1 & +3.4 & +1.0 & -- \\
\quad the same, concat with weight decay $10^{-3}$ & +2.8 & +2.0 & -- \\ 
\bottomrule
\end{tabular}
\end{adjustbox}
\end{table}

\FloatBarrier

\section{WorldStrat: two sensors}\label{app:ws}

This appendix supports contribution C1: it details the two-sensor WorldStrat benchmark, on which the two parties complement each other little once the folds are grouped by site, and the FedOnce-FM variants behind the WorldStrat column of Table~\ref{tab:samefolds}.

\paragraph{Task.}
From the WorldStrat release~\cite{cornebise2022worldstrat} we build a two-party task on its \wsIpccN{} usable areas of $1.58\times1.58$\,km: party A holds the SPOT 6/7 pan-sharpened image (RGB, 1.5\,m, $1050\times1050$ pixels), party B the 16 Sentinel-2 L1C revisits (13 bands, 10\,m). The label owner holds one of three labels of the release metadata, all read at the centre of the area: the LCCS land-cover class of the 300\,m pixel of a global land-cover map~\cite{esa2017cci} (the 18 classes with at least 40 areas), its coarser IPCC category (7 classes), and the degree of urbanisation of the 1\,km SMOD cell (8 classes, from rural very-low-density to urban centre~\cite{pesaresi2019ghsl}). A label therefore describes only the centre of the image (4\,\% of its area for LCCS and IPCC); the parties also encode centre crops of 336\,m and 1\,km. Encoded whole at 224\,px, as in the main comparisons, the SPOT image is seen at about 7\,m per pixel. To vary the information held by A, its image is degraded to 3, 6 and 10\,m before encoding, or cut into 16 full-resolution tiles of 262\,px whose features are averaged. Party B encodes every revisit as three composites (RGB, near- and short-wave infrared) and uploads, per composite, the mean over the 16 revisits or over the 8 least cloudy ones (ranked by a locally computed cloud score), possibly with the temporal standard deviation; for a set head it uploads all 16 vectors. The loss is class-balanced and macro F1 is the metric.

\paragraph{Grouped cross-validation.}
The five folds are stratified and grouped by site: all nine tiles of a site stay in the same fold. Stratification alone split sibling tiles across training and test and gave macro F1 about 6 to 9 points higher on the two land-cover tasks---the same leakage as in the official VertiBench split, which is built from the same areas (App.~\ref{app:audit}). All results below are site-grouped and paired by fold.

\begin{figure}[tbp]
\centering\includegraphics[width=\linewidth]{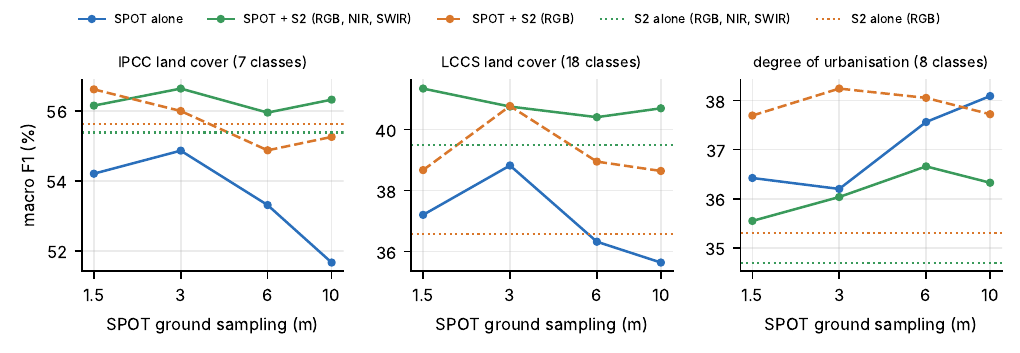}
\caption{WorldStrat: macro F1 (mean over 5 site-grouped folds, DINOv2-g, MLP head) of the SPOT party alone and with the Sentinel-2 party, as the SPOT image is degraded from 1.5 to 10\,m. Dotted: Sentinel-2 alone. Fold standard deviations are about 1 to 6 points; paired differences are given in the text.}\label{fig:ws}
\end{figure}

\paragraph{The second sensor adds little.}
Alone, the 1.5\,m SPOT image scores \wsIpccSpot{} against \wsIpccSms\,\% macro F1 for the Sentinel-2 revisits (RGB, NIR, SWIR) on IPCC, \wsLccsSpot{} against \wsLccsSms\,\% on LCCS and \wsSmodSpot{} against \wsSmodSms\,\% on SMOD (Table~\ref{tab:ws}). Their concatenation reaches \wsIpccFus, \wsLccsFus{} and \wsSmodFus\,\%: relative to SPOT, F1 changes by \wgIpccA{} points on IPCC (\wgIpccAW{} folds improve), \wgLccsA{} on LCCS (\wgLccsAW) and \wgSmodA{} on SMOD (\wgSmodAW). With DINOv2-g, the pair is thus at most a couple of points above the better single sensor on land cover, and below SPOT alone on urbanisation. The second sensor matters more when the first is weakened (Fig.~\ref{fig:ws}): at 3\,m, fusion adds \wgIpccThree{} points on IPCC (\wgIpccThreeW) and \wgLccsThree{} on LCCS (\wgLccsThreeW); at 10\,m, \wgIpccTen{} (\wgIpccTenW) and \wgLccsTen{} (\wgLccsTenW), whereas SMOD never gains (\wgSmodTen{} at 10\,m, \wgSmodTenW). For land cover, SPOT improves alone at 3\,m (\wsIpccSpotThree{} and \wsLccsSpotThree\,\%) or by averaging the features of 16 full-resolution tiles (\wfIpccSpotTiles{} and \wfLccsSpotTiles\,\%), rather than feeding DINOv2 the whole 1{,}050\,px image; adding the clearest revisits to the tiles yields \wpIpccTilesFus{} and \wpLccsTilesFus{} points (\wpIpccTilesFusW{} and \wpLccsTilesFusW). Adding infrared to RGB helps LCCS at native resolution and both land-cover labels at 10\,m. With a multispectral encoder (SSL4EO-S12 on the 13 bands) for party B, or CLIP-L for both parties, fused IPCC scores and their gain over the single sensors are larger (Table~\ref{tab:ws}), while SMOD barely changes; we did not test these rows in pairs. For native-resolution fusion, pooled out-of-fold per-class F1 gains over SPOT are largest for \wcIpccTop{} on IPCC and \wcLccsTop{} on LCCS (points and number of areas); F1 falls in \wcIpccNeg{} IPCC and \wcLccsNeg{} LCCS classes.

\paragraph{Why a second sensor adds little.}
The parties fail on the same areas: on IPCC both are wrong on \wfIpccBoth\,\% of them, nearly three times the \wfIpccIndep\,\% expected from independent errors, although an oracle choosing the right party would reach \wfIpccOracle\,\% accuracy. Context matters more than a second view of the labelled pixel: although labels are read at the centre of the area, the whole 1.58\,km SPOT image beats a 336\,m centre crop by \wpIpccCentre, \wpLccsCentre{} and \wpSmodCentre{} points (\wpIpccCentreW, \wpLccsCentreW{} and \wpSmodCentreW{} folds); with a 1\,km crop, land-cover scores are roughly unchanged and only SMOD still loses ground (\wfSmodSpotCk{} vs.\ \wfSmodSpot\,\%).

\paragraph{Fusion heads do not change the picture.}
No fusion variant of Table~\ref{tab:wsfusion} improves on plain-mean concatenation across all three labels. The set head over the 16 revisits changes F1 by \wpLccsSetCat{} to \wpIpccSetCat{} points while multiplying the Sentinel-2 payload by 16. Late fusion changes IPCC, LCCS and SMOD F1 by \wpIpccLateMean, \wpLccsLateMean{} and \wpSmodLateMean{} points with the plain mean (SMOD improves in \wpSmodLateMeanW{} folds), and by \wpIpccLateCat, \wpLccsLateCat{} and \wpSmodLateCat{} with the clearest-revisit summary, where the branch head trails concatenation by \wpIpccBranch, \wpLccsBranch{} and \wpSmodBranch{} points. Adding temporal standard deviations shifts the IPCC F1 of Sentinel-2 alone by \wpIpccStdSolo{} points (\wpIpccStdSoloW{} folds improve), and adding a centre crop to SPOT alone changes IPCC and LCCS by \wpIpccFC{} and \wpLccsFC{} points.

\begin{table}[tbp]
\caption{WorldStrat, 5 site-grouped folds: macro F1 (\%, mean\,$\pm$\,std) of each sensor alone and of their concatenation (MLP head; DINOv2-g unless noted). A: SPOT image; B: mean of the 16 Sentinel-2 revisits, encoded as RGB, as three composites (RGB, NIR, SWIR) or on all 13 bands by SSL4EO-S12. Note the column order. The same-fold comparison (Table~\ref{tab:samefolds}) re-encodes both sensors from the images that all its methods share (SPOT stored at 448 pixels instead of the 1050-pixel original) and scores the pooled out-of-fold predictions: \wpClipLFOne\,\% for A\,+\,B with CLIP-L (\wpClipLFOneFoldMean\,\% as a mean over folds, against 59.3 here).}\label{tab:ws}
\centering\scriptsize
\setlength{\tabcolsep}{4pt}
\begin{tabular}{@{}lccc@{}}
\toprule
Parties & IPCC & SMOD & LCCS\\
\midrule
SPOT, 1.5\,m (A) & 54.2\,{\scriptsize$\pm$2.4} & 36.4\,{\scriptsize$\pm$3.4} & 37.2\,{\scriptsize$\pm$2.5} \\
SPOT, degraded to 10\,m & 51.7\,{\scriptsize$\pm$4.2} & 38.1\,{\scriptsize$\pm$1.4} & 35.6\,{\scriptsize$\pm$3.6} \\
Sentinel-2, RGB (B) & 55.6\,{\scriptsize$\pm$4.9} & 35.3\,{\scriptsize$\pm$2.3} & 36.6\,{\scriptsize$\pm$1.7} \\
Sentinel-2, RGB + NIR + SWIR & 55.4\,{\scriptsize$\pm$4.5} & 34.7\,{\scriptsize$\pm$1.4} & 39.5\,{\scriptsize$\pm$2.3} \\
Sentinel-2, SSL4EO (13 bands) & 54.7\,{\scriptsize$\pm$2.6} & 31.4\,{\scriptsize$\pm$2.7} & 40.6\,{\scriptsize$\pm$1.7} \\
\midrule
A + B (RGB) & 56.6\,{\scriptsize$\pm$5.7} & 37.7\,{\scriptsize$\pm$2.7} & 38.7\,{\scriptsize$\pm$1.3} \\
A + B (RGB, NIR, SWIR) & 56.1\,{\scriptsize$\pm$5.0} & 35.5\,{\scriptsize$\pm$1.9} & 41.3\,{\scriptsize$\pm$3.4} \\
A + B (SSL4EO) & 58.3\,{\scriptsize$\pm$2.8} & 36.8\,{\scriptsize$\pm$2.8} & 42.1\,{\scriptsize$\pm$1.4} \\
A at 10\,m + B (RGB, NIR, SWIR) & 56.3\,{\scriptsize$\pm$4.0} & 36.3\,{\scriptsize$\pm$2.5} & 40.7\,{\scriptsize$\pm$2.8} \\
\midrule
SPOT, CLIP-L 224\,px & 54.6\,{\scriptsize$\pm$3.2} & 35.2\,{\scriptsize$\pm$2.8} & 37.9\,{\scriptsize$\pm$1.1} \\
A + B, CLIP-L & 59.3\,{\scriptsize$\pm$3.4} & 36.5\,{\scriptsize$\pm$2.7} & 40.8\,{\scriptsize$\pm$1.6} \\ 
\bottomrule
\end{tabular}
\end{table}

\begin{table}[tbp]
\caption{WorldStrat: single parties and fusion heads (macro F1, \%, mean\,$\pm$\,std over 5 site-grouped folds, DINOv2-g). S2 vectors: number of 4{,}608-d vectors (RGB, NIR and SWIR composites) the Sentinel-2 party uploads per area; the SPOT party uploads one 1{,}536-d vector (two with the centre crop, three with three scales). C: whole SPOT image and mean of the 8 least cloudy revisits. All variants remain one-shot.}\label{tab:wsfusion}
\centering\scriptsize
\setlength{\tabcolsep}{3pt}
\begin{adjustbox}{max width=\linewidth}
\begin{tabular}{@{}lcccc@{}}
\toprule
Configuration & S2 vectors & IPCC & LCCS & SMOD\\
\midrule
SPOT, full area & -- & 54.2\,{\scriptsize$\pm$2.4} & 37.2\,{\scriptsize$\pm$2.5} & 36.4\,{\scriptsize$\pm$3.4} \\
SPOT, mean of 16 tiles at full resolution & -- & 56.0\,{\scriptsize$\pm$3.0} & 38.5\,{\scriptsize$\pm$3.0} & 35.3\,{\scriptsize$\pm$3.1} \\
SPOT, centre 1\,km & -- & 54.3\,{\scriptsize$\pm$2.3} & 37.2\,{\scriptsize$\pm$1.9} & 33.9\,{\scriptsize$\pm$2.2} \\
SPOT, centre 336\,m & -- & 49.5\,{\scriptsize$\pm$2.3} & 31.6\,{\scriptsize$\pm$1.4} & 29.7\,{\scriptsize$\pm$2.7} \\
SPOT, full area and centre 336\,m & -- & 54.4\,{\scriptsize$\pm$1.7} & 36.0\,{\scriptsize$\pm$0.5} & 36.1\,{\scriptsize$\pm$3.2} \\
\midrule
S2, mean of revisits & 1 & 55.4\,{\scriptsize$\pm$4.5} & 39.5\,{\scriptsize$\pm$2.3} & 34.7\,{\scriptsize$\pm$1.4} \\
S2, mean and temporal std & 2 & 56.1\,{\scriptsize$\pm$3.4} & 40.2\,{\scriptsize$\pm$2.7} & 33.9\,{\scriptsize$\pm$2.1} \\
S2, 16 revisits, shared-weight set head & 16 & 52.7\,{\scriptsize$\pm$5.4} & 38.0\,{\scriptsize$\pm$1.9} & 31.8\,{\scriptsize$\pm$2.4} \\
\midrule
concat MLP, S2 mean & 1 & 56.1\,{\scriptsize$\pm$5.0} & 41.3\,{\scriptsize$\pm$3.4} & 35.5\,{\scriptsize$\pm$1.9} \\
S2 mean, late fusion & 1 & 56.8\,{\scriptsize$\pm$4.2} & 40.2\,{\scriptsize$\pm$3.1} & 37.6\,{\scriptsize$\pm$3.7} \\
concat MLP, S2 mean and std & 2 & 56.8\,{\scriptsize$\pm$3.7} & 41.2\,{\scriptsize$\pm$2.5} & 34.4\,{\scriptsize$\pm$3.1} \\
concat MLP, S2 mean of 8 clearest (C) & 1 & 56.6\,{\scriptsize$\pm$3.9} & 40.1\,{\scriptsize$\pm$2.3} & 35.5\,{\scriptsize$\pm$2.7} \\
C, PCA-256 per party & 1 & 57.1\,{\scriptsize$\pm$5.8} & 39.5\,{\scriptsize$\pm$2.2} & 36.4\,{\scriptsize$\pm$3.6} \\
C, late fusion & 1 & 56.0\,{\scriptsize$\pm$3.2} & 39.7\,{\scriptsize$\pm$2.4} & 36.0\,{\scriptsize$\pm$2.1} \\
C, branches, aux.\ losses, modality dropout & 1 & 55.1\,{\scriptsize$\pm$3.5} & 39.4\,{\scriptsize$\pm$2.0} & 35.3\,{\scriptsize$\pm$1.2} \\
S2 by shared-weight set head (16 revisits) & 16 & 55.5\,{\scriptsize$\pm$4.2} & 38.8\,{\scriptsize$\pm$1.8} & 34.5\,{\scriptsize$\pm$3.2} \\
\midrule
full area and centre, late fusion & 1 & 56.0\,{\scriptsize$\pm$2.3} & 39.8\,{\scriptsize$\pm$1.8} & 36.1\,{\scriptsize$\pm$2.9} \\
3 scales per party, concat MLP & 3 & 55.8\,{\scriptsize$\pm$3.4} & 40.8\,{\scriptsize$\pm$2.0} & 36.1\,{\scriptsize$\pm$2.9} \\
3 scales per party, late fusion & 3 & 57.0\,{\scriptsize$\pm$2.3} & 41.0\,{\scriptsize$\pm$1.7} & 36.6\,{\scriptsize$\pm$2.5} \\ 
\bottomrule
\end{tabular}
\end{adjustbox}
\end{table}

\FloatBarrier

\section{Classic split benchmarks}\label{app:classic}

This appendix supports contribution C1 by showing why natural benchmarks are needed: on the classic CIFAR and ModelNet40 splits, the gains of a single upload of frozen features mostly measure pre-training.

\paragraph{Splits.}
CIFAR-10/100~\cite{krizhevsky2009cifar} are split as in the papers we compare with: top/bottom halves ($K=2$) and $16\times16$ quadrants ($K=4$) as in VFLAIR~\cite{zou2024vflair} and FedOnce~\cite{wu2022fedonce}, and left/right halves with only $N_o\in\{256,\dots,2048\}$ aligned labelled samples as in Sun et al.~\cite{sun2023oneshotvfl}. Halves are upsampled by 7 ($16\times32\to112\times224$) and quadrants by 14 ($16\times16\to224\times224$), so four quadrants are encoded with four times as many tokens as two halves ($4\times256$ against $2\times128$). ModelNet40~\cite{wu2015modelnet} uses 12 rendered views per object~\cite{su2015mvcnn} (9{,}843 training and 2{,}468 test objects), one view per party ($K=12$) or three per party ($K=4$). We quote the published numbers of the original papers, including VIMADMM~\cite{xie2024vimadmm}.

\paragraph{Large gains that mostly measure pre-training.}
Frozen DINOv2-g features beat every published number by a wide margin (Table~\ref{tab:classic}): \cTenGTwo\,\% on CIFAR-10 cut into top and bottom halves (VFLAIR's split learning: 79.8\,\%), \cTenGFour\,\% with four quadrants (VFLAIR: 76.2\,\%, FedOnce: 58.7\,\%), and \sunA\,\% with only 256 aligned labelled samples, where the semi-supervised three-message protocol of Sun et al.\ reaches 78--80\,\%. On CIFAR-100 the margin is wider still (\cHunGTwo\,\% and \cHunGFour\,\% against 42.3 and 38.2\,\% for VFLAIR), and on ModelNet40 with three views per party DINOv2-g reaches \mnGFour\,\% against 91.3\,\% for VIMADMM and 90.0\,\% for split learning with trained ResNet-18 bottoms. For DINOv2-g, four parties do better than two on CIFAR-100, possibly because the four uploads describe the image with four times as many tokens; we did not test this at an equal token budget, and CLIP-L goes the other way (\cHunCTwo{} to \cHunCFour\,\%). CLIP-L is less robust to small upsampled pieces (\cHunCFour\,\% on CIFAR-100 quadrants against \cHunCCent\,\% on full images), DINOv2-g much more (\cHunGFour{} against \cHunGCent\,\%). These gains should not be over-interpreted: the published baselines train small encoders from scratch, and CIFAR's classes are central to web-scale pre-training data, so a split CIFAR benchmark mostly measures the encoder's pre-training. The splits also create complementarity by construction: one CIFAR-10 quadrant alone gives \cTenGSoloQ\,\%, the four together \cTenGFour\,\%, whereas real parties often see the same object almost completely (App.~\ref{app:milk}). Hence the main text uses naturally partitioned data.

\begin{table}[tbp]
\caption{Classic split benchmarks: FedOnce-FM (224\,px, MLP head, 3 seeds; 5 seeds for the protocol of Sun et al.) against the published numbers of methods that train the party models, under the same splits. CIFAR halves are upsampled to $112\times224$, quadrants to $224\times224$; ModelNet40 uses 12 rendered views. Bottom: left/right CIFAR-10 halves with $N_o$ aligned labelled samples.}\label{tab:classic}
\centering\scriptsize
\setlength{\tabcolsep}{3pt}
\begin{adjustbox}{max width=\linewidth}
\begin{tabular}{@{}llp{4.3cm}cc@{}}
\toprule
Data & Split & Published (acc.\,\%) & DINOv2-g & CLIP-L\\
\midrule
CIFAR-10 & $K{=}$2 top/bottom & VFLAIR, splitVFL (ResNet-18, 30 ep.) 79.8 & 95.2\,{\scriptsize$\pm$0.0} & 89.6\,{\scriptsize$\pm$0.1} \\
CIFAR-10 & $K{=}$4 quadrants & VFLAIR, splitVFL 76.2; FedOnce, one-shot 58.7; SplitNN (FedOnce paper) 68.3 & 97.2\,{\scriptsize$\pm$0.1} & 83.8\,{\scriptsize$\pm$0.4} \\
CIFAR-100 & $K{=}$2 top/bottom & VFLAIR, splitVFL 42.3 & 83.4\,{\scriptsize$\pm$0.1} & 70.6\,{\scriptsize$\pm$0.4} \\
CIFAR-100 & $K{=}$4 quadrants & VFLAIR, splitVFL 38.2 & 86.8\,{\scriptsize$\pm$0.5} & 60.6\,{\scriptsize$\pm$0.5} \\
ModelNet40 & $K{=}$4 (3 views/party, local mean) & VIMADMM (ResNet-18) 91.3; split learning (VIMADMM paper) 90.0 & 94.3\,{\scriptsize$\pm$0.5} & 93.7\,{\scriptsize$\pm$0.4} \\
ModelNet40 & $K{=}$12 (1 view/party) & -- & 94.4\,{\scriptsize$\pm$0.5} & 93.6\,{\scriptsize$\pm$0.4} \\
ModelNet40 & solo 1 view & -- & 90.2\,{\scriptsize$\pm$0.1} & 89.0\,{\scriptsize$\pm$0.3} \\
CIFAR-10 & solo bottom half & -- & 89.1\,{\scriptsize$\pm$0.3} & 80.3\,{\scriptsize$\pm$0.2} \\
CIFAR-10 & solo quadrant & -- & 85.6\,{\scriptsize$\pm$0.1} & 67.0\,{\scriptsize$\pm$0.2} \\
CIFAR-10 & centralised (full image) & -- & 99.3\,{\scriptsize$\pm$0.0} & 97.2\,{\scriptsize$\pm$0.1} \\
CIFAR-100 & solo bottom half & -- & 71.6\,{\scriptsize$\pm$0.2} & 57.2\,{\scriptsize$\pm$0.6} \\
CIFAR-100 & solo quadrant & -- & 66.6\,{\scriptsize$\pm$0.2} & 40.3\,{\scriptsize$\pm$0.2} \\
CIFAR-100 & centralised (full image) & -- & 93.3\,{\scriptsize$\pm$0.1} & 85.2\,{\scriptsize$\pm$0.1} \\ 
\bottomrule
\end{tabular}
\end{adjustbox}

\vspace{4pt}
\begin{adjustbox}{max width=\linewidth}
\begin{tabular}{@{}rcccc@{}}
\toprule
Aligned samples $N_o$ & Sun et al.\ one-shot & Sun et al.\ few-shot & DINOv2-g & CLIP-L\\
\midrule
256 & 78.2 & 80.4 & 93.5\,{\scriptsize$\pm$1.1} & 81.1\,{\scriptsize$\pm$0.8} \\
512 & 81.1 & 84.1 & 95.1\,{\scriptsize$\pm$0.3} & 83.9\,{\scriptsize$\pm$1.6} \\
1024 & 85.3 & 86.4 & 95.7\,{\scriptsize$\pm$0.2} & 86.6\,{\scriptsize$\pm$0.6} \\
2048 & 86.1 & 87.5 & 96.1\,{\scriptsize$\pm$0.2} & 87.9\,{\scriptsize$\pm$0.6} \\ 
\bottomrule
\end{tabular}
\end{adjustbox}
\end{table}

\FloatBarrier

\section{Privacy details}\label{app:privacy}

This appendix details what the server sees (Sec.~\ref{sec:server}, Table~\ref{tab:exposure}): the two protections, the attacks on plaintext uploads, the party-side transforms, the differential-privacy mechanism and the parameters and cost of encrypted training.

\subsection{The two protections}
\emph{DP noise:} each party clips its (compressed) vector and adds Gaussian noise before the upload. \emph{Encrypted ridge:} after a local PCA and standardisation, the server fits a linear ridge classifier $W=(X^\top X+\lambda I)^{-1}X^\top Y$, where $X$ stacks the parties' features of the training samples side by side, $Y$ holds their one-hot labels and $\lambda$ is a regularisation weight. $W$ depends on the data only through two sums over the training samples: the feature covariances $X^\top X$ and the feature--label correlations $X^\top Y$. Each party encrypts its feature columns once with CKKS, a homomorphic encryption scheme for real vectors, under a key generated jointly by the parties, so that decryption needs all of them~\cite{mouchet2021multiparty}; the server computes the two sums on the ciphertexts, has them decrypted collectively and solves for $W$ in the clear. No individual feature vector is ever decrypted; the server learns the two sums, the validation scores used to choose $\lambda$ and the model, as in other closed-form protocols~\cite{gascon2017privacy,huang2026vafl}. With one-hot labels, $X^\top Y$ holds each party's per-class feature sums, so the server learns the class means of every party's features, and each decrypted validation score is a linear projection of one validation sample. This holds against an honest-but-curious server, unless every party colludes with it; the decrypted sums are aggregates, not formally private. The cost grows as $\mathcal{O}(D^2)$ with $D=Kd'$. We emulate the ridge in plaintext and time the homomorphic operations with a single key (below).

\begin{figure}[t]
\centering\includegraphics[width=\linewidth]{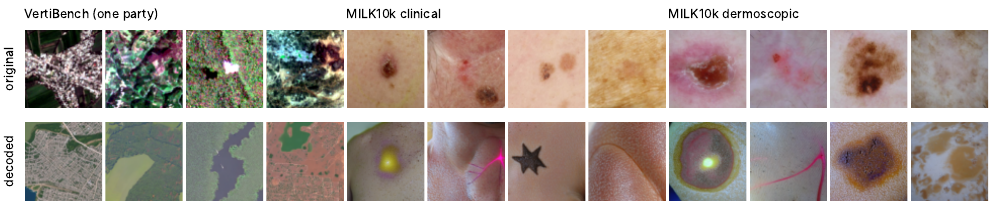}
\caption{A public image generator (Stable unCLIP~2.1) applied, without adaptation, to the CLIP-L uploads of held-out VertiBench (one party, contrast-stretched) and MILK10k images. It returns an image of the same kind, not the image.}\label{fig:generic}
\end{figure}

\subsection{Summary: what an attacker learns from plaintext uploads}
We attack CLIP-L uploads on behalf of a curious server, or of anyone who obtains them. \emph{An attacker holding the candidate images}, for instance because the images are public (satellite archives) while the records are pseudonymous, encodes them with the public encoder and matches the uploads: top-1 linkage among the \lkN{} VertiBench test images is \lkSame\,\% with the party's preprocessing and \lkEightbit\,\% when the candidates are resized and quantised to 8 bits. The risk is re-identification: knowing which area, or which lesion photograph, lies behind each record, and thus linking the record to whatever is known about that image. \emph{An attacker holding only public images of the same domain} returns the one nearest to each upload: it predicts the VertiBench label as well as the real image does (\giVbNnLabFone{} against \giVbRealFone\,\% macro F1) but matches the source in only \giVbNnReid\,\% of the cases. \emph{An attacker holding no images} decodes each upload with a public generator, Stable unCLIP~\cite{ramesh2022unclip,rombach2022ldm}, into an image of the same kind of scene, not the image (Fig.~\ref{fig:generic}): it re-identifies the source in \giVbReid\,\% of the cases (chance \giVbChance\,\%) and predicts the label with \giVbLabFone\,\% macro F1 (chance \giVbChanceFone\,\%); fine-tuning the decoder on public in-domain pairs does not re-identify more, and on MILK10k the decoder recovers no diagnosis and re-identifies few lesions, though more than chance (App.~\ref{app:privacy}). Recovering the image itself thus stayed out of reach of these public tools, but the uploads leak the type of image and, as soon as the attacker holds the candidates, their identity. These attacks are lower bounds: we attacked neither DINOv2 uploads with a public generative decoder nor the trained baselines. A federation that needs guarantees should therefore not rely on the difficulty of the attack, but pay for DP or encryption.

\subsection{Summary: secret transforms and DP}
A secret rotation, PCA basis or autoencoder does not protect either: 100 leaked image--upload pairs suffice to link \gdPcaLinkOneZeroZero{} to \gdAeLinkOneZeroZero\,\% of the uploads (below). Formal protection needs noise: each party clips its vector at the median training norm and adds Gaussian noise for a per-upload $(\varepsilon,10^{-5})$ guarantee~\cite{dong2022gdp}, conditional on the preprocessing: the PCA basis and the clipping threshold are estimated on private training data and are not accounted for. The noise norm grows with the square root of the dimension, so PCA makes DP usable: at $\varepsilon=8$, full DINOv2-g features fall to \dpFullEight\,\%, below the majority class (\majVB\,\%), whereas PCA-16 keeps \dpStEight\,\%, just above it, and \dpStSsf\,\% at $\varepsilon=64$. The guarantee is loose: the 16 uploads of a sample compose to $\varepsilon\approx50$ and $\approx630$, before accounting for the clipping norms and PCA bases.

\subsection{Summary: the encrypted ridge}\label{sec:he}
A linear head loses at most a few points with full features (Table~\ref{tab:he}), but the encrypted computation grows with the square of the total feature dimension, so the parties first reduce it with their PCA. On VertiBench, PCA-64 per party gives \heVbGRidgeSf\,\% with DINOv2-g and \heVbCRidgeSf\,\% with CLIP-L, around SplitNN (\reproAcc\,\%), for \hcVbSfServerH{} core-hours of encrypted inner products (hours of computation on one CPU core; the work parallelises); PCA-16 gives \heVbGRidgeSt{} and \heVbCRidgeSt\,\% for \hcVbStServerH{} core-hours, below the plaintext uploads; PCA-256 reaches \frVbHeBest\,\% with CLIP-L, at about 16 times the cost of PCA-64. On MILK10k, the full-feature ridge reaches \frMilkHeBest\,\% with DINOv2-g and needs about \hcMilkFullH{} core-hours. These figures come from a plaintext emulation of the ridge (CKKS adds errors of the order of $10^{-6}$) and from timings with a single key: we did not run the full protocol with a jointly generated key and collective decryption (below).

\subsection{Attacks on plaintext uploads}

\paragraph{Linkage.}
An attacker holding public copies of the candidate images needs no decoder: encoding them with the public encoder and matching the uploads links each upload to its image. Exact re-encoding links \giLink\,\% of the uploads within one party. Across the full gallery of the \lkN{} test images of the 16 parties, top-1 linkage rounds to \lkSame\,\% with identical preprocessing (\lkDup{} uploads have duplicates), versus \lkBicubic\,\% after bicubic resizing, \lkEightbit\,\% after 8-bit quantisation of the resized image and \lkClip\,\% with CLIP's standard preprocessing of the same encoder; within a single party, even the worst party still links \lkClipParty\,\% under that last mismatch.

\paragraph{Generic decoder.}
The encoders are public, so the attacker does not need in-domain pairs either: for OpenAI CLIP ViT-L/14, Stable unCLIP~2.1 (``small'')~\cite{ramesh2022unclip,rombach2022ldm} generates an image from the CLIP image embedding, which is the pooled output a party uploads times the public projection matrix of the encoder. We decode, without any adaptation, the CLIP-L uploads of \giVbN{} VertiBench test images of one party and of \giMilkN{} MILK10k test lesions per modality (25 denoising steps, guidance scale~10, empty text prompt). Pixel metrics say little about a generator that does not reproduce brightness or exact layout, so we measure what the attacker learns with an independent encoder, DINOv2 ViT-B/14: re-identification of the source among all candidates (the \giVbNTest{} test images of the party, all \giMilkNGal{} MILK10k lesions) by the cosine of DINOv2-B features (VertiBench images contrast-stretched per channel), and the label predicted from the reconstruction by a logistic regression trained on the DINOv2-B features of real training images. On VertiBench (Fig.~\ref{fig:generic}) the pixels are lost (PSNR \giVbPsnr\,dB; a reconstruction is closer to its source than to any other test image in \giVbPixReid\,\% of the cases), yet the independent encoder picks the source in \giVbReid\,\% of the cases (top-10: \giVbReidTen\,\%; chance: \giVbChance{} and \giVbChanceTen\,\%), and the label of the reconstruction is predicted with \giVbLabFone\,\% macro F1, against \giVbRealFone\,\% from the image itself and \giVbChanceFone\,\% from the class frequencies. A party that encodes its images with CLIP's own preprocessing rather than ours leaks as much (\giVbClipReid\,\% and \giVbClipLabFone\,\%). On MILK10k the decoder draws skin with a lesion-like spot, and re-identifies few lesions, though far more often than chance (top-10: \giMilkClinReidTen\,\% clinical, \giMilkDermReidTen\,\% dermoscopic, against \giMilkChanceTen\,\% by chance), but not their diagnosis (\giMilkClinLabFone{} and \giMilkDermLabFone\,\% macro F1; chance \giMilkChanceFone, real images \giMilkClinRealFone{} and \giMilkDermRealFone\,\%): what a generic decoder recovers depends on how well its training images cover the domain. For the pooled DINOv2 token we found no public decoder---decoders from DINOv2 \emph{patch} tokens~\cite{zheng2026rae} and diffusion-guided attacks on intermediate features~\cite{lei2025drag} exist---so we did not attack DINOv2 uploads this way; it is feasible in principle, by training such a decoder once on public images~\cite{bordes2022rcdm} or by mapping DINOv2 to CLIP embeddings with public images.

\begin{figure}[tbp]
\centering\includegraphics[width=\linewidth]{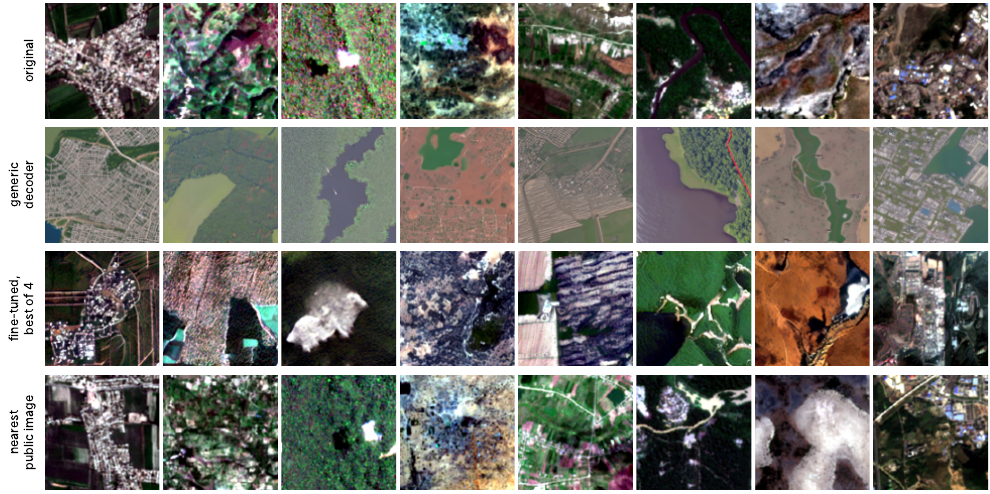}
\caption{The first eight attacked VertiBench test images (contrast-stretched for display, as the two bottom rows), the output of the generic decoder of Fig.~\ref{fig:generic}, the best of \giftNBest{} samples of the same decoder fine-tuned on public in-domain pairs, and the public image nearest to the upload in CLIP-L space, which is always of a training location.}\label{fig:generic-ft}
\end{figure}

\paragraph{Fine-tuned decoder and retrieval.}
On VertiBench we also give the decoder the attacker's best chance: we fine-tune all the weights of its denoising network on public in-domain pairs---the RGB composites of the 16 revisits of \giftLocs{} training locations, standing for public Sentinel-2 images (brightened 1.6 times, at $\giftSize\times\giftSize$ pixels), with their CLIP-L embeddings: \giftPairs{} pairs---with its usual v-prediction loss, for \giftMinutes{} minutes on one GPU (\giftSteps{} steps of 32 pairs, learning rate $10^{-5}$, embedding dropped for 10\,\% of the pairs so that classifier-free guidance still works). Its guidance scale (among \giftGuidGrid) is chosen on 200 other training locations by the cosine between the CLIP-L embeddings of the decoded image and of the source, and the attacker keeps the best of \giftNBest{} samples per upload, the one whose embedding is closest to the upload. The fine-tuned decoder draws Sentinel-2-like composites (Fig.~\ref{fig:generic-ft}) whose CLIP embedding is closer to the upload (cosine \giftBestClip, against \giftOffClip{} for the off-the-shelf decoder at the same \giftSize-pixel resolution, where it fails: \giVbOffLabFone\,\% macro F1) and whose pixels are closer to the source (PSNR \giVbBestPsnr\,dB), as it has learnt their brightness and colours; but it re-identifies the source no more often (\giVbBestReid\,\%, top-10 \giVbBestReidTen\,\%) and predicts its label only slightly better (\giVbBestLabFone\,\% macro F1). The same public pairs give a \emph{retrieval} attacker, which returns the public image whose CLIP-L embedding is nearest to the upload: it is matched back to the source in \giVbNnReid\,\% of the cases by the independent encoder (top-10: \giVbNnReidTen\,\%) and predicts the label with \giVbNnLabFone\,\% macro F1, as well as the real image does; App.~\ref{app:audit} shows that this does not rest on siblings.

\begin{figure}[tbp]
\centering\includegraphics[width=\linewidth]{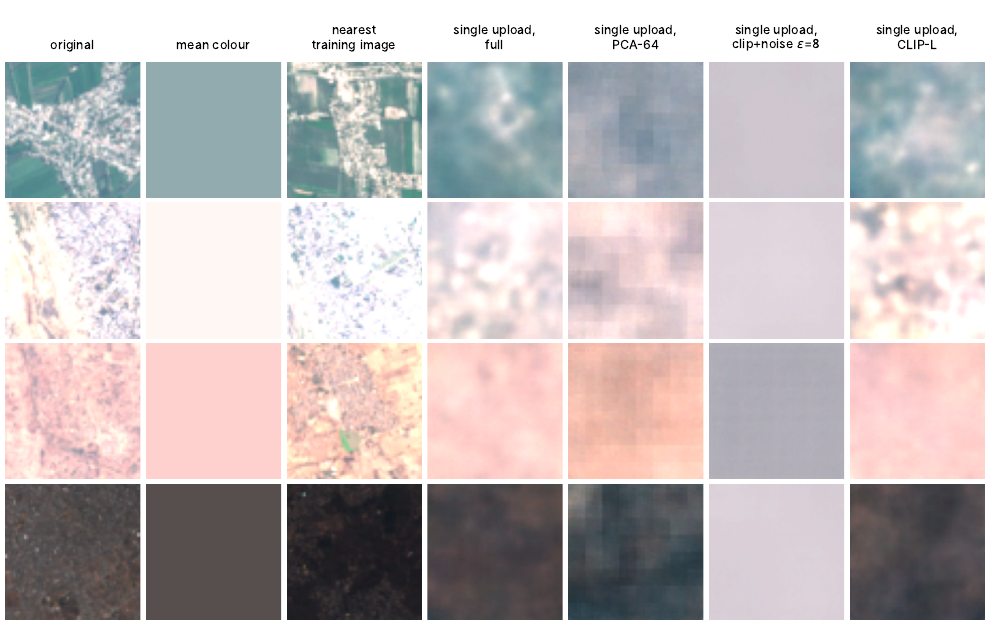}
\caption{Decoders trained on in-domain image--feature pairs, on held-out VertiBench test images ($64\times64$ RGB thumbnails, brightness $\times3$ for display). From left to right: original; its mean colour; nearest training image in DINOv2-g feature space; decoder output from one full DINOv2-g upload, from a PCA-64 upload, from a clipped noisy upload, and from one CLIP-L upload.}\label{fig:inversion}
\end{figure}

\paragraph{Decoders trained on in-domain pairs.}
A curious label owner holding auxiliary image--feature pairs from the same distribution (cheap when the imagery and the encoder are public) can also train decoders from one uploaded vector to the $64\times64$ RGB thumbnail of its party: a deconvolutional network with a pixel-wise MSE loss over the 50k training pairs, trained for \invEpochs{} epochs (AdamW, one-cycle schedule) and shared by all parties, or for \invShortEpochs{} epochs (Adam) with a learned per-party affine input map initialised at the identity (the long variant uses such a map only for per-party PCA, whose bases differ); and a closed-form linear (ridge) decoder, fitted per party for PCA uploads. For compressed uploads the attacker knows the party's PCA basis; for randomised uploads it draws fresh noise at every training step. We report PSNR, SSIM~\cite{wang2004ssim} and two re-identification rates on $16\times16$ thumbnails (source image among the test images; source location among the \invNLoc{} test locations, at any date), calibrated by the mean training image, each image's own mean colour and the nearest training image in feature space. From one full upload, the decoder reaches \invFull\,dB PSNR (Table~\ref{tab:privacy}, Fig.~\ref{fig:inversion}): better than the mean training image (\invMean\,dB) or the nearest training image in feature space (\invNN\,dB), but \emph{worse} than painting each image with its own mean colour (\invColour\,dB); the linear decoder reaches \invLinFull\,dB. The decoder is not under-trained: on its training images its error (MSE \invFullTrainMse) is less than a quarter of that of the mean-colour rendering (\invColourTrainMse), but this does not carry over to unseen images, and training it for \invEpochs{} rather than \invShortEpochs{} epochs gains only \invGainLong\,dB. Reconstructions single out their source among the \lkN{} test images in \invFullReid\,\% of the cases and its location in \invFullReidLoc\,\% (top-10: \invFullReidLocTen\,\%; chance: 0.01, \invChanceLoc{} and \invChanceLocTen\,\%), less often than the mean-colour rendering (\invColourReidLoc{} and \invColourReidLocTen\,\%). Compression lowers this leakage at little cost in accuracy: after PCA-16 the best attacker reaches \invBestPCAst\,dB and finds the location in \invBestPCAstReidLoc\,\% of the cases. A pixel-loss decoder is a weak attacker; these numbers bound the leakage from below.

\subsection{Party-side transforms}

A party can transform its features before uploading them, at no communication cost: a secret random rotation; its own PCA-64 basis; the 100-dimensional code of an autoencoder (MLP, MSE loss) or of a noise-as-targets encoder~\cite{bojanowski2017nat} trained on its own features; or, giving up one-shot training, a linear layer to 100 dimensions trained jointly with the head by split learning. The generic decoder needs CLIP embeddings, so the attacker first learns a map back from the transformed upload. Without any image--upload pair of the party, it matches the eigenvectors of the party's uploads with those of public in-domain features (here the CLIP-L features of the other revisits), in order of eigenvalue and with signs set by the skewness of the projections, which undoes any orthogonal transform up to the ambiguity of close eigenvalues. With $k$ leaked pairs it fits a ridge regression from uploads to CLIP embeddings (or an MLP when $k\ge1{,}000$, if better on held-out pairs).

The rotation costs nothing (\gdRotAcc\,\% accuracy against \gdPlainAcc\,\%), the autoencoder code \gdAeDrop{} points, the private PCA-64 \gdPcaDrop{} and the split-learning bottleneck \gdSplitDrop{} (Table~\ref{tab:defences}). Without leaked pairs, our spectral alignment does not undo them: the embeddings it recovers are further from the true ones (cosine \gdRotCosZero) than the mean embedding is (\giCosMean), and link \gdRotLinkZero\,\% of the uploads; unsupervised alignment methods developed for word embeddings~\cite{conneau2018word,grave2019wasserstein} may do better. With 100 leaked pairs (3\,\% of a party's samples), however, a ridge regression maps the rotation, the PCA and the autoencoder code back to CLIP embeddings that link \gdPcaLinkOneZeroZero{} to \gdAeLinkOneZeroZero\,\% of the uploads (split learning: \gdSplitLinkOneZeroZero\,\%), and 1{,}000 pairs bring all four to at least \gdSplitLinkOneZeroZeroZero\,\% (cosine \gdSplitCosOneZeroZeroZero{} to \gdRotCosOneZeroZeroZero). Only noise as targets resists, with \gdNatLinkThreeOneFourTwo\,\% after all 3{,}142 training pairs, because its codes discard much of the information: they cost \gdNatDrop{} points of accuracy. A transform that preserves accuracy preserves what the attacker needs, and keeping image--upload pairs secret is a weak assumption.

\subsection{Differential privacy of the upload}

Party $k$ clips each vector (raw or after PCA) at the median $\ell_2$ norm $c_k$ of its own training vectors and adds noise $\mathcal{N}(0,\sigma_k^2 I)$. For fixed preprocessing and $c_k$, replacing one record changes the clipped vector by at most $2c_k$, so each release is $\mu$-Gaussian-DP with $\mu=2c_k/\sigma_k$~\cite{dong2022gdp}; we set $\sigma_k$ from a target per-upload $(\varepsilon,\delta=10^{-5})$. The 16 uploads of a sample compose to $4\mu$: a per-upload $\varepsilon=8$ gives $\varepsilon\approx50$ for the sample, and $\varepsilon=64$ gives $\varepsilon\approx630$. These budgets do not account for estimating the clipping norms or fitting the PCA on the training data: the guarantee is formal but loose. Because the clipped signal has a fixed norm while the noise norm grows with the square root of the dimension, PCA is what makes DP usable. On VertiBench with DINOv2-g, a per-upload $\varepsilon=8$ drops the full features to \dpFullEight\,\%, below the \majVB\,\% of always predicting the majority class (the inversion PSNR is then that of the mean training image to the reported precision, and re-identification is near chance; Table~\ref{tab:privacy}), whereas after PCA-16 the same budget keeps \dpStEight\,\%, above it. At $\varepsilon=64$, full features give \dpFullSsf\,\%, PCA-64 \dpSfSsf\,\% and PCA-16 \dpStSsf\,\% (PCA-64 at $\varepsilon=8$: \dpSfEight\,\%). PCA followed by DP thus gives the only formal guarantee among the plaintext uploads, but at these budgets ($\varepsilon\approx50$ to 630 per sample) it protects little, and it costs accuracy.

\subsection{Encrypted training of a linear head}

\begin{table}[tbp]
\caption{Heads that can be trained on encrypted uploads: accuracy (VertiBench, CIFAR) or macro F1 (MILK10k, WorldStrat), mean\,$\pm$\,std over 5 seeds or folds (CIFAR: 3 seeds). MLP: reference head re-run in the ridge pipeline (hence tenths of a point from Table~\ref{tab:main}). Ridge: closed form on standardised features (class-weighted on MILK10k and WorldStrat), emulated in plaintext, after a per-party PCA to 256, 64 or 16 components; --: too large to emulate.}\label{tab:he}
\centering\scriptsize
\setlength{\tabcolsep}{4pt}
\begin{adjustbox}{max width=\linewidth}
\begin{tabular}{@{}lccccc@{}}
\toprule
& \multicolumn{2}{c}{Full features} & \multicolumn{3}{c}{Ridge after per-party PCA}\\
\cmidrule(lr){2-3}\cmidrule(lr){4-6}
Task & MLP & Ridge & 256 & 64 & 16\\
\midrule
VertiBench, DINOv2-g & 84.3\,{\scriptsize$\pm$0.4} & -- & 82.7\,{\scriptsize$\pm$1.0} & 79.4\,{\scriptsize$\pm$0.2} & 76.9\,{\scriptsize$\pm$0.4} \\
VertiBench, CLIP-L & 85.1\,{\scriptsize$\pm$0.5} & -- & 83.4\,{\scriptsize$\pm$0.3} & 82.1\,{\scriptsize$\pm$0.2} & 78.6\,{\scriptsize$\pm$0.4} \\
MILK10k, DINOv2-g & 57.4\,{\scriptsize$\pm$2.5} & 57.6\,{\scriptsize$\pm$1.6} & 53.9\,{\scriptsize$\pm$2.2} & 51.8\,{\scriptsize$\pm$2.2} & 43.7\,{\scriptsize$\pm$1.7} \\
MILK10k, CLIP-L & 57.0\,{\scriptsize$\pm$1.7} & 54.9\,{\scriptsize$\pm$2.0} & 52.9\,{\scriptsize$\pm$1.5} & 50.0\,{\scriptsize$\pm$0.9} & 43.7\,{\scriptsize$\pm$1.1} \\
WorldStrat IPCC, DINOv2-g & 56.1\,{\scriptsize$\pm$5.0} & 57.5\,{\scriptsize$\pm$4.4} & 54.7\,{\scriptsize$\pm$4.1} & 53.1\,{\scriptsize$\pm$3.2} & 49.5\,{\scriptsize$\pm$2.7} \\
CIFAR-10 halves, DINOv2-g & 95.2\,{\scriptsize$\pm$0.0} & 95.0\,{\scriptsize$\pm$0.1} & 94.2\,{\scriptsize$\pm$0.0} & 92.7\,{\scriptsize$\pm$0.1} & 90.0\,{\scriptsize$\pm$0.1} \\
CIFAR-100 halves, DINOv2-g & 83.5\,{\scriptsize$\pm$0.2} & 82.1\,{\scriptsize$\pm$0.1} & 77.7\,{\scriptsize$\pm$0.0} & 63.9\,{\scriptsize$\pm$0.2} & 31.9\,{\scriptsize$\pm$0.2} \\ 
\bottomrule
\end{tabular}
\end{adjustbox}
\end{table}

\paragraph{Protocol.}
After a local PCA to $d'$ components and standardisation, the ridge classifier $W=(X^\top X+\lambda I)^{-1}X^\top Y$ on one-hot targets only needs $X^\top X$ and $X^\top Y$. Every party encrypts its feature columns once with CKKS under a threshold key generated jointly by the parties~\cite{mouchet2021multiparty} (a single key shared by the passive parties would let each of them decrypt the others' uploads); the label owner computes the cross-party blocks $X_k^\top X_l$ and $X_k^\top Y$ homomorphically (multiplicative depth one), masks them with random matrices, has them decrypted and solves the system in the clear: one upload plus one round trip of $\mathcal{O}(D^2)$ aggregates, $D=Kd'$, and no per-sample feature is ever decrypted. With class weights, which depend on the labels, the label owner also sends the encrypted per-sample weights; every party multiplies its columns by them, uploads these weighted columns as well and computes its own weighted Gram block with ciphertext--plaintext products (depth two). The regularisation $\lambda$ is chosen on validation predictions, which the label owner obtains by applying each candidate model to the encrypted validation uploads and decrypting only the scores. The protocol reveals the second-order statistics of the features to the label owner, as the closed-form protocols of~\cite{gascon2017privacy,huang2026vafl}, and does not protect the trained model or its predictions. An encrypted logistic regression (a fixed number of full-batch Nesterov steps with the degree-3 polynomial sigmoid of~\cite{kim2018logistic}) would reveal only the model but needs bootstrapping or a refresh of the encrypted weights every few iterations~\cite{kim2018logistic,han2019logistic}; its accuracy depends on that budget and is not reported. We emulate the ridge in plaintext (CKKS adds relative errors of the order of $10^{-6}$) and time its homomorphic operations with a single key; the interactive key generation and collective decryption of threshold CKKS are not timed.

\paragraph{Accuracy.}
With two parties and full features, the closed-form ridge loses at most 2.1 points relative to the MLP (Table~\ref{tab:he}): it is within 0.2 points on CIFAR-10 and MILK10k with DINOv2-g, loses 1.4 on CIFAR-100 and 2.1 on MILK10k with CLIP-L, and gains 1.4 on WorldStrat IPCC (\heworldstratipccRidgeFull{} versus \heworldstratipccMlp\,\% F1). Reducing the dimension costs accuracy: on VertiBench (16 parties), ridge after a per-party PCA-256 loses 1.6 points with DINOv2-g (\heVbGRidgeTf{} against \heVbGMlp\,\%) and 1.7 with CLIP-L, while PCA-64 loses 2.5 to 7 points relative to the full-feature MLP on the two-party tasks other than CIFAR-100, where it loses about 20. This is not an artefact of standardising each coordinate before the ridge, which inflates the weak PCA components: standardising each party's block as a whole instead, with the choice made on validation, changes the ridge by at most \heSelMax{} points over \heSelN{} configurations. On CIFAR-100 the collapse comes from the squared loss of the ridge with 100 classes rather than from linearity: a linear softmax head on the same PCA-64 features reaches \heCHundredSfLin\,\% (MLP: \heCHundredSfMlp\,\%), but it has no closed form to compute under encryption.

\paragraph{Cost.}
We timed the CKKS operations with TenSEAL (ring degree 8192, one ciphertext per feature column holding up to 4{,}096 training samples, one CPU core): an encrypted inner product of two columns takes about \hcVbStCtCt\,ms, and the label owner needs one per pair of columns from different parties. This amounts to \hcVbStServerH{} core-hours for VertiBench with PCA-16 and \hcVbSfServerH{} with PCA-64; for the class-weighted ridge of MILK10k, whose parties must also compute their own weighted Gram blocks under encryption, \hcMilkServer{} core-minutes with PCA-64, but about \hcMilkFullH{} core-hours (\hcMilkFullUnwH{} without class weights) with the 1{,}536 features per party that the accuracy of the full ridge requires---embarrassingly parallel, but not cheap. Encryption expands each upload $\times$\hcVbSfExpand: with PCA-64, a VertiBench party sends \hcVbSfUp{} for its \hcVbSfN{} training samples instead of \hcVbSfPlain{} in half precision, and a MILK10k party with full features \hcMilkFullUp{} (its columns and their weighted copies). The decryption round trip also needs the encrypted inner products to be repacked into few ciphertexts, which we did not implement. Packed as densely as the uploads (\hcVbSfExpand{} times half precision, about 124 bytes per value), the $D(D+1)/2+DC$ aggregates would weigh about 24\,KiB per training sample on VertiBench with PCA-64 ($D=1{,}024$) and 180\,KiB on MILK10k with full features ($D=3{,}072$), about 20 and 30\,\% of the respective uploads, and each key holder would return a decryption share of similar size. This estimate is not counted in Table~\ref{tab:summary} or Fig.~\ref{fig:frontier}. By this estimate, encrypted one-shot VFL with a linear head is affordable with a few dozen features per party, or with full features at about a hundred core-hours for two parties. These are operation timings with a single key, not a measured protocol: the end-to-end time, the collective decryption and the effect of the encoding precision on the predictions remain to be established.

\begin{table}[tbp]
\caption{Utility versus leakage of the upload format on VertiBench (DINOv2-g, 224\,px). Accuracy on the test set (5 seeds); PSNR and SSIM of the single-upload inversion; re-identification (top-1, $16\times16$ thumbnails) of the source among the 12{,}560 test images and of its location among the \invNLoc{} test locations. Each value is that of the strongest attacker: the deconvolutional decoder trained for \invEpochs{} epochs, the same trained for \invShortEpochs{} epochs ($^{s}$) or the linear decoder ($^{\ell}$). Clip + noise: per-party Gaussian mechanism, per-upload $(\varepsilon, 10^{-5})$.}\label{tab:privacy}
\centering\scriptsize
\setlength{\tabcolsep}{3.5pt}
\begin{adjustbox}{max width=\linewidth}
\begin{tabular}{@{}lrccccc@{}}
\toprule
 & & & & & \multicolumn{2}{c@{}}{Re-id (\%)}\\\cmidrule(l){6-7}
Upload format & Upload & Acc. (\%) & PSNR (dB) & SSIM & image & location\\
\midrule
full, 16-bit & 48\,KiB & 84.2\,{\scriptsize$\pm$0.6} & 25.2 & 0.65$^{s}$ & 1.78 & 3.8 \\
full, 8-bit & 24\,KiB & 84.4\,{\scriptsize$\pm$0.6} & 25.2 & 0.65$^{s}$ & 1.78 & 4.0 \\
full, 4-bit & 12\,KiB & 84.3\,{\scriptsize$\pm$0.7} & 25.1 & 0.65$^{s}$ & 1.58 & 3.6 \\
full, 1-bit & 3\,KiB & 82.9\,{\scriptsize$\pm$0.9} & 24.4 & 0.64$^{s}$ & 0.76 & 2.4 \\
\midrule
PCA-256 & 8\,KiB & 85.2\,{\scriptsize$\pm$0.4} & 24.2$^{s}$ & 0.65$^{s}$ & 0.48$^{s}$ & 1.5 \\
PCA-64 & 2\,KiB & 83.8\,{\scriptsize$\pm$0.3} & 24.1$^{s}$ & 0.65$^{s}$ & 0.32 & 1.2 \\
PCA-16 & 512\,B & 82.1\,{\scriptsize$\pm$0.5} & 23.0$^{s}$ & 0.64$^{s}$ & 0.09 & 0.6 \\
\midrule
PCA-64, 4-bit & 512\,B & 83.9\,{\scriptsize$\pm$0.7} & 23.9$^{s}$ & 0.65$^{s}$ & 0.28 & 1.3 \\
PCA-16, 4-bit & 128\,B & 81.9\,{\scriptsize$\pm$0.4} & 22.9$^{s}$ & 0.64$^{s}$ & 0.08 & 0.6 \\
\midrule
clip + noise, $\varepsilon=64$ & 48\,KiB & 61.7\,{\scriptsize$\pm$1.9} & 20.1 & 0.61 & 0.01 & 0.2$^{\ell}$ \\
clip + noise, $\varepsilon=8$ & 48\,KiB & 52.6\,{\scriptsize$\pm$1.1} & 19.0 & 0.59 & 0.02 & 0.2$^{\ell}$ \\
\midrule
CLIP-L, full, 16-bit & 32\,KiB & 85.2\,{\scriptsize$\pm$0.8} & 25.5 & 0.65$^{s}$ & 2.00 & 4.1 \\
\midrule
\emph{reference:} mean training image & -- & -- & 19.0 & 0.59 & 0.0 & -- \\
\emph{reference:} each image's mean colour & -- & -- & 27.0 & 0.67 & 4.98 & 6.3 \\
\emph{reference:} nearest training image & -- & -- & 21.2 & 0.51 & -- & -- \\
\emph{chance} & -- & -- & -- & -- & 0.01 & 0.1 \\ 
\bottomrule
\end{tabular}
\end{adjustbox}
\end{table}

\begin{table}[tbp]
\caption{Party-side transforms of the CLIP-L upload on VertiBench. Accuracy of the usual head on the 16 transformed uploads (3 seeds). Linkage: share of the \giVbNTest{} test uploads of a party whose embedding, mapped back to CLIP space from $k$ leaked image--upload pairs of that party ($k=0$: spectral alignment with public in-domain features), is closer to the true CLIP embedding of its image than to that of any other test image (chance \giVbChance\,\%). Raw uploads need no map: the public projection gives the embedding itself.}\label{tab:defences}
\centering\scriptsize
\setlength{\tabcolsep}{4pt}
\begin{tabular}{@{}lrcccccc@{}}
\toprule
& & & \multicolumn{5}{c@{}}{Linkage (\%) with $k$ leaked pairs}\\\cmidrule(l){4-8}
Transform & Dim. & Acc. (\%) & 0 & 10 & 100 & 1{,}000 & 3{,}142\\
\midrule
none (raw CLIP-L) & 1024 & 85.3\,{\scriptsize$\pm$0.7} & 100.0 & -- & -- & -- & -- \\
secret rotation & 1024 & 85.3\,{\scriptsize$\pm$0.6} & 1.1 & 5.5 & 97.5 & 100.0 & 100.0 \\
private PCA-64 & 64 & 84.2\,{\scriptsize$\pm$0.4} & 0.8 & 2.2 & 96.2 & 99.0 & 99.0 \\
autoencoder, 100 & 100 & 85.1\,{\scriptsize$\pm$0.6} & -- & 5.0 & 97.7 & 99.4 & 99.9 \\
noise as targets, 100 & 100 & 78.2\,{\scriptsize$\pm$0.7} & -- & 0.5 & 0.4 & 2.7 & 8.2 \\
split learning, 1 layer, 100 & 100 & 83.7\,{\scriptsize$\pm$0.3} & -- & 2.7 & 83.4 & 98.0 & 99.9 \\ 
\bottomrule
\end{tabular}
\end{table}

\FloatBarrier

\section{Additional baselines, controls and complementary views}\label{app:sc1}

This appendix documents four follow-up experiments that isolate recipe effects, benchmark communication-efficient interactive VFL, test local unsupervised adaptation before one upload, and probe strongly complementary views.

\paragraph{Matched frozen-augmented split control (VertiBench and WorldStrat).}
Because the split-learning recipe uses random resized crops, flips and a one-cycle schedule that differ from the clean feature extraction of FedOnce-FM, we run a matched augmentation distribution and top-training recipe (AdamW) with the ViT bottoms frozen (no LoRA updates); because the bottoms stay frozen, the pre-extracted augmented features are transferable in one message rather than requiring interactive split training. Table~\ref{tab:faug} compares FedOnce-FM, frozen-augmented split learning, and LoRA split learning on the same five site-grouped folds. On VertiBench, frozen-augmented bottoms stay within \scFaugVbMaxVsUpAbs{} accuracy points of FedOnce-FM on the primary augmentation seed; on WorldStrat, they sit slightly below FedOnce-FM ($\scFaugWsBVsUpAcc$ points for CLIP-B, $\scFaugWsLVsUpAcc$ for CLIP-L), separating the recipe effect from the adaptation gain.

\begin{table}[tbp]
\caption{Matched frozen-augmented split control on the site-grouped folds of VertiBench and WorldStrat (out-of-fold metrics in \%; $\Delta$: paired difference LoRA split $-$ frozen-augmented split with 95\,\% site-bootstrap interval).}\label{tab:faug}
\centering\scriptsize
\setlength{\tabcolsep}{3pt}
\begin{adjustbox}{max width=\linewidth}
\begin{tabular}{@{}llrrrc@{}}
\toprule
Benchmark (metric) & Encoder (recipe) & FedOnce-FM & Frz.\ aug. & LoRA split & $\Delta$ LoRA $-$ frz.\ aug.\\
\midrule
VertiBench (acc.) & CLIP-B (10 ep.) & 80.5 & 80.5 & 78.6 & $-$1.9 [$-$3.1, $-$0.7] \\
VertiBench (acc.) & CLIP-L (10 ep.) & 82.3 & 82.2 & 81.1 & $-$1.1 [$-$2.1, $-$0.1] \\
VertiBench (acc.) & CLIP-L (5 ep., $10^{-4}$) & 82.3 & 82.3 & 82.9 & +0.6 [0.03, 1.2] \\
\midrule
WorldStrat (acc.) & CLIP-B (10 ep.) & 73.3 & 72.5 & 74.7 & +2.2 [1.1, 3.3] \\
WorldStrat (F1) & CLIP-B (10 ep.) & 54.9 & 54.5 & 56.3 & +1.8 [$-$1.2, 4.7] \\
WorldStrat (acc.) & CLIP-L (10 ep.) & 75.7 & 74.3 & 76.3 & +1.9 [0.9, 2.9] \\
WorldStrat (F1) & CLIP-L (10 ep.) & 58.5 & 57.0 & 58.9 & +1.9 [$-$0.2, 4.1] \\
 
\bottomrule
\end{tabular}
\end{adjustbox}
\end{table}

\paragraph{Communication-efficient interactive VFL.}
We evaluate local-update training (FedBCD~\cite{liu2022fedbcd} with proximal term $\mu$ keeping local parameters anchored between synchronisations, denoted FedPBCD) and activation/gradient compression (deterministic uniform 4-bit quantisation and top-10\,\% magnitude sparsification with straight-through estimators, without error feedback) on MILK10k LoRA DINOv2-B (C-Split, no label sharing) and on frozen bottlenecks across four configurations on three benchmarks (Table~\ref{tab:commvfl}). On frozen bottlenecks, C-VFL~\cite{castiglia2022cvfl} is run with shared labels (a weaker confidentiality assumption than C-Split). On MILK10k LoRA, $\mu{=}0.1$ was selected on validation loss in a pilot before running all five folds. Byte counts cover all party--server traffic per training sample over the full run including validation passes (hence \scCommMlSpKiB\,KiB/sample for SplitNN vs.\ 60\,KiB in the main run excluding validation); for frozen bottlenecks, Panel~B displays the MILK10k DINOv2-g message and byte counts alongside scores on all four configurations. Local-update methods (FedPBCD and $Q{=}5$ compressed variants) hold the total optimisation-step budget fixed across $Q$ and reuse the same augmented mini-batch over the $Q$ local steps.

\begin{table}[tbp]
\caption{Communication-efficient interactive VFL (means over 5 folds; traffic per training sample including validation passes). Panel~A: MILK10k LoRA DINOv2-B ($\Delta$F1: macro-F1 difference vs.\ SplitNN $Q{=}1$). Panel~B: frozen-feature bottleneck (VB: VertiBench accuracy; WS: WorldStrat macro F1; MILK10k: DINOv2-g / DINOv2-B macro F1; messages and traffic shown for MILK10k DINOv2-g). C-VFL uses shared labels; C-Split does not. $^a$The bottleneck architecture of the interactive rows, trained by the server on uploaded frozen features; it is a weaker recipe than the reference FedOnce-FM heads of Table~\ref{tab:samefolds} (WorldStrat: \wpClipLFOne\,\% macro F1 with CLIP-L), so it is a control for the interactive rows, not the FedOnce-FM baseline. All runs in this table are exploratory: the proximal weight $\mu$ was chosen on the validation data of fold~0.}\label{tab:commvfl}
\centering\scriptsize
\setlength{\tabcolsep}{3pt}
\textbf{Panel A: MILK10k LoRA DINOv2-B}\\[2pt]
\begin{adjustbox}{max width=\linewidth}
\begin{tabular}{@{}lrrrrr@{}}
\toprule
Method & Msgs & Traffic & Macro F1 (\%) & Acc.\ (\%) & $\Delta$F1\\
\midrule
SplitNN ($Q{=}1$, fp16) & 1{,}010 & 70.0\,KiB & 60.9$\pm$3.0 & 71.7 & -- \\
FedPBCD ($Q{=}2$, $\mu{=}0.1$) & 510 & 40.0\,KiB & 63.1$\pm$2.1 & 73.3 & +2.1 \\
FedPBCD ($Q{=}5$, $\mu{=}0.1$) & 210 & 22.0\,KiB & 54.3$\pm$1.9 & 64.2 & $-$6.6 \\
C-Split (q4 up, $Q{=}1$) & 1{,}010 & 40.2\,KiB & 61.4$\pm$3.8 & 72.0 & +0.5 \\
C-Split (top-10\% up, $Q{=}1$) & 1{,}010 & 38.0\,KiB & 59.3$\pm$1.5 & 71.0 & $-$1.6 \\
C-Split (q4 bi., $Q{=}1$) & 1{,}010 & 17.9\,KiB & 61.8$\pm$1.9 & 72.9 & +0.9 \\
C-Split (q4 bi., $Q{=}5$, $\mu{=}0.1$) & 210 & 5.6\,KiB & 55.9$\pm$2.3 & 64.0 & $-$5.1 \\
 
\bottomrule
\end{tabular}
\end{adjustbox}
\vspace{6pt}

\textbf{Panel B: Frozen-feature bottleneck (four configurations across three benchmarks)}\\[2pt]
\begin{adjustbox}{max width=\linewidth}
\begin{tabular}{@{}lrrrrr@{}}
\toprule
Method & Msgs & Traffic & VB Acc.\ (\%) & WS F1 (\%) & MILK g/B F1 (\%)\\
\midrule
Same bottleneck, trained centrally ($1$ msg)$^a$ & 1 & 8.0\,KiB & 80.5 & 51.2 & 53.3 / 51.0 \\
SplitNN ($Q{=}1$) & 2{,}020 & 46.7\,KiB & 80.4 & 50.3 & 53.6 / 50.1 \\
FedPBCD ($Q{=}5$) & 420 & 14.7\,KiB & 77.7 & 57.0 & 57.4 / 56.3 \\
C-VFL (q4, $Q{=}5$, shared labels) & 420 & 134\,KiB & 78.9 & 55.3 & 57.4 / 56.2 \\
C-Split (q4 bi., $Q{=}1$) & 2{,}020 & 12.4\,KiB & 79.7 & 49.1 & 53.7 / 51.1 \\
C-Split (q4 bi., $Q{=}5$) & 420 & 3.9\,KiB & 78.3 & 55.8 & 57.4 / 56.1 \\
 
\bottomrule
\end{tabular}
\end{adjustbox}
\end{table}

\paragraph{Local unsupervised adaptation on MILK10k.}
Each image party adapts its own DINOv2-B encoder (LoRA rank 16 on query/value projections) on its own photographs without labels or server communication using SimCLR~\cite{chen2020simclr}, either strictly inductively (training-fold images only) or transductively (all unlabelled images including test). Our primary variant anchors embeddings to the frozen DINOv2-B features (cosine loss weight $1.0$); the unanchored ablation sets this weight to $0$. After adaptation, each party uploads features once for late-fusion or concatenation head training (1-view or 8-view rotation/flip averaging). Table~\ref{tab:milkssl} reports five-fold macro F1, AUC and paired difference versus frozen 8-view late fusion (corrected resampled $t$-test~\cite{nadeau2003inference}). The point estimate of unanchored inductive SimCLR recovers about \scSslPlainRecoveryPct\,\% of the observed same-backbone LoRA gain in one message (though equivalence with supervised LoRA is not established: $\scSslPlainVsLora$, CI $\scSslPlainVsLoraCi$, $p\scSslPlainVsLoraPOp$, \scSslPlainVsLoraWins/5 folds).

\begin{table}[tbp]
\caption{Local unsupervised DINOv2-B adaptation before one upload on MILK10k (5 lesion folds; $\Delta$: paired macro-F1 difference vs.\ frozen 8-view late fusion, with corrected resampled $t$-test $p$-value). Unanchored rows: first adaptation seed; mean of \krSslSeeds{} seeds in the text and Table~\ref{tab:keyresults}.}\label{tab:milkssl}
\centering\scriptsize
\setlength{\tabcolsep}{3pt}
\begin{adjustbox}{max width=\linewidth}
\begin{tabular}{@{}lrrrr@{}}
\toprule
Method & Msgs & Macro F1 (\%) & AUC (\%) & $\Delta$ vs.\ frz. ($p$)\\
\midrule
Frozen DINOv2-B (8-view, late) & 1 & 58.9$\pm$1.8 & 91.1 & ref. \\
Inductive SimCLR, anchored (8-view, late; primary) & 1 & 60.5$\pm$1.4 & 91.8 & +1.6 ($0.056$) \\
Transductive SimCLR, anchored (8-view, late) & 1 & 60.4$\pm$1.9 & 91.8 & +1.5 ($0.154$) \\
Inductive SimCLR, plain (8-view, concat.; ablation) & 1 & 59.8$\pm$2.8 & 91.4 & +0.8 ($0.506$) \\
Inductive SimCLR, plain (1-view, late; ablation) & 1 & 61.9$\pm$1.8 & 92.0 & +3.0 ($<0.001$) \\
Inductive SimCLR, plain (8-view, late; ablation) & 1 & 63.0$\pm$2.1 & 92.2 & +4.0 ($0.002$) \\
\midrule
Supervised LoRA split (DINOv2-B) & 1{,}013 & 63.5$\pm$3.2 & 92.6 & +4.6 ($0.023$) \\
 
\bottomrule
\end{tabular}
\end{adjustbox}
\end{table}

\paragraph{Strongly complementary views (CIFAR-100 quadrants).}
As a controlled test where parties hold complementary pieces of the same image ($K{=}4$ non-overlapping quadrants resized to $224{\times}224$), we run a $2{\times}3$ design crossing one quadrant (1q, bottom-right) versus all four quadrants (4q) with FedOnce-FM, frozen split learning (pre-extracted augmented views transferable in one message rather than requiring interactive split training) and LoRA split learning (3 seeds; learning rate selected strictly on 4q validation loss in a 2-LR pilot), for both CLIP-B/16 and DINOv2-B/14 (Table~\ref{tab:cifarcomp}). For DINOv2-B/14 4q LoRA, seed~0 came from the initial pilot run and seeds~1--2 from a split completion run at the same pinned commit and hyperparameters. The interaction contrast $\Delta=(\text{LoRA}_{4\text{q}}-\text{Frz}_{4\text{q}})-(\text{LoRA}_{1\text{q}}-\text{Frz}_{1\text{q}})$ tests whether adaptation gains amplify when views are strongly complementary; descriptively across three seeds, it differs in sign between the two encoders, being positive for CLIP-B/16 ($\Delta=\scCompClipInter\pm\scCompClipInterSd$\,pp) and small and negative for DINOv2-B/14 ($\Delta=\scCompDinoInter\pm\scCompDinoInterSd$\,pp), with LoRA on four quadrants reaching \scCompClipLoraFourQ\,\% vs.\ \scCompClipFull\,\% (CLIP-B/16) and \scCompDinoLoraFourQ\,\% vs.\ \scCompDinoFull\,\% (DINOv2-B/14) for full-image FedOnce-FM. Recipe shifts (frozen split minus FedOnce-FM) are $\scCompClipRecipeOneQ$ / $\scCompClipRecipeFourQ$\,pp for CLIP-B/16 (1q / 4q) and $\scCompDinoRecipeOneQ$ / $\scCompDinoRecipeFourQ$\,pp for DINOv2-B/14. \emph{Local SimCLR} (CLIP-B/16 only): each party adapts its encoder with unanchored SimCLR (the MILK10k recipe: LoRA rank 16 on the query and value projections of every block, 5 epochs, temperature 0.2) on the training images of its own quadrant, without labels, then uploads clean features once; the heads are those of the FedOnce-FM cells. Four quadrants reach \scCifarSslFourQ$\pm$\scCifarSslFourQSd\,\% and one quadrant \scCifarSslOneQ$\pm$\scCifarSslOneQSd\,\%, recovering \scCifarSslShareFourQ\,\% and \scCifarSslShareOneQ\,\% of the gap between FedOnce-FM and LoRA split learning, below the reading threshold of one half fixed before the run; complementarity after local adaptation is $\scCifarSslComp$ points.

\begin{table}[tbp]
\caption{CIFAR-100 $K{=}4$ quadrants complementary-view control (test accuracy \%, mean$\pm$sd over 3 seeds; local SimCLR: one adaptation seed per party, 3 head seeds, CLIP-B/16 only). Local SimCLR: each party adapts its encoder on its own quadrant without labels before one upload. Full: full-image FedOnce-FM reference; $\Delta$: adaptation$\times$complementarity interaction $(\text{LoRA}_{4\text{q}}-\text{Frz}_{4\text{q}})-(\text{LoRA}_{1\text{q}}-\text{Frz}_{1\text{q}})$ in percentage points.}\label{tab:cifarcomp}
\centering\scriptsize
\setlength{\tabcolsep}{3pt}
\begin{adjustbox}{max width=\linewidth}
\begin{tabular}{@{}lcccccc@{}}
\toprule
Encoder (views) & FedOnce-FM & Local SimCLR & Frozen split & LoRA split & Full & Interaction $\Delta$\\
\midrule
CLIP-B/16 (1q) & 39.8$\pm$1.3 & 45.1$\pm$0.05 & 41.2$\pm$0.3 & 55.5$\pm$0.3 & -- & -- \\
CLIP-B/16 (4q) & 56.6$\pm$0.6 & 64.1$\pm$0.3 & 60.6$\pm$0.3 & 77.8$\pm$0.2 & 80.0$\pm$0.3 & +2.9$\pm$0.8 \\
DINOv2-B/14 (1q) & 56.2$\pm$0.4 & -- & 54.8$\pm$0.6 & 65.9$\pm$1.1 & -- & -- \\
DINOv2-B/14 (4q) & 78.4$\pm$0.2 & -- & 76.3$\pm$0.2 & 86.8$\pm$0.3 & 88.8$\pm$0.03 & $-$0.6$\pm$0.4 \\
 
\bottomrule
\end{tabular}
\end{adjustbox}
\end{table}

\FloatBarrier

\section{Detailed results}\label{app:details}
This appendix gives the full account of the comparisons summarised in Sec.~\ref{sec:frontier}. On the grouped folds, fold $f$ is the test set, fold $f{+}1$ the validation set and the other three the training set, so the corrected resampled $t$-test~\cite{nadeau2003inference} uses a test-to-training ratio of $1/3$; when a method has several seeds per fold, its per-fold score is the mean over seeds before the difference is taken.
\subsection{Same folds}
\paragraph{VertiBench, folds grouped by site.}
Without siblings in training, the reproduced SplitNN reaches \sfSnAcc\,\% accuracy, against \auSnNoSib\,\% on the official test tiles without a sibling. FedOnce-FM with CLIP-L features reaches \sfClipAcc\,\%, \sfClipDelta{} points more (95\,\% interval $[\sfClipLo,\sfClipHi]$; $[\flVbClipSnLo,\flVbClipSnHi]$ with training variance included, five folds of five). Compressed to 64 bytes per sample (DINOv2-g, PCA-16, 2 bits, fixed on the official split), FedOnce-FM reaches \sfPrimAcc\,\%: an accuracy gain of \sfPrimDelta{} points ($[\sfPrimLo,\sfPrimHi]$; $[\flVbPrimSnLo,\flVbPrimSnHi]$ at the fold level), hence non-inferior, and a macro-F1 difference of $\sfPrimDeltaFOne$ points ($[\sfPrimFOneLo,\sfPrimFOneHi]$), hence no established gain. The 2\,KiB budget chosen inside each training fold reaches \sfTwokAcc\,\%. FedOnce with encoders trained by the parties stays below SplitNN (Noise As Targets: \sxNatAcc\,\%, $\sxNatDelta$, $[\sxNatLo,\sxNatHi]$; SimCLR: \sxSimclrAcc\,\%, $\sxSimclrDelta$, $[\sxSimclrLo,\sxSimclrHi]$), and split learning from ImageNet ResNet-18 does not beat it either (\sxRinAcc\,\%, $\sxRinDelta$, $[\sxRinLo,\sxRinHi]$, after about \sxRinMsgs{} sequential messages). More messages with frozen features do not beat the upload: logit heads reach \sxLgClipAcc\,\% with CLIP-L after about \sxLgClipMsgs{} sequential messages, below FedOnce-FM with the same features, and \sxLgGAcc\,\% with DINOv2-g. In our runs, adapting the encoder does not change the picture, even when it is CLIP-L itself. Split learning with LoRA reaches \sxLoraAcc\,\% with CLIP-B bottoms ($+\sxLoraDelta$ over SplitNN, $[\sxLoraLo,\sxLoraHi]$) and \sxLoraLAcc\,\% with CLIP-L bottoms ($+\sxLoraLDelta$, $[\sxLoraLLo,\sxLoraLHi]$), after about \sxLoraLMsgs{} sequential messages. The latter is \sxLoraLVsUpAbs{} points below FedOnce-FM with the same frozen CLIP-L features under the site bootstrap ($[\sxLoraLVsUpLo,\sxLoraLVsUpHi]$) and level with it in macro F1 ($+\sxLoraLVsUpFOne$, $[\sxLoraLVsUpFOneLo,\sxLoraLVsUpFOneHi]$); with training variance included, the accuracy deficit is no longer established ($[\flVbLoraLUpLo,\flVbLoraLUpHi]$). Its validation loss is lowest within the first three epochs on every fold, so we also ran a lower LoRA rate ($10^{-4}$, 5 epochs; App.~\ref{app:repro}). It reaches \sxLoraLrAcc\,\% after about \sxLoraLrMsgs{} messages, $+\sxLoraLrVsUp$ points over FedOnce-FM ($[\sxLoraLrVsUpLo,\sxLoraLrVsUpHi]$; $[\flVbLoraLrUpLo,\flVbLoraLrUpHi]$ with training variance), level with it in macro F1 ($+\sxLoraLrVsUpFOne$, $[\sxLoraLrVsUpFOneLo,\sxLoraLrVsUpFOneHi]$): adapting CLIP-L gains at most about two accuracy points over FedOnce-FM with its features. A matched frozen-augmented split control (Table~\ref{tab:faug}, App.~\ref{app:sc1}) matches FedOnce-FM within \scFaugVbMaxVsUpAbs{} points on the primary augmentation seed (\scFaugVbBAcc\,\% for CLIP-B, \scFaugVbLTenAcc\,\% and \scFaugVbLFiveAcc\,\% for CLIP-L), so the adaptation difference is $\scFaugVbLFiveLoraDelta$ accuracy points under the lower-rate recipe (site-bootstrap 95\,\% CI $[\scFaugVbLFiveLoraCiLo,\scFaugVbLFiveLoraCiHi]$; fold-level $p\scFaugVbLFiveLoraNbPOp$) and negative under the 10-epoch recipe ($\scFaugVbBLoraDelta$ and $\scFaugVbLTenLoraDelta$ points).

\paragraph{WorldStrat, two sensors.}
On the IPCC task, five folds over \wpNSites{} sites, the VertiBench split-learning recipe given both sensors is the strongest method without a foundation encoder: \wpSplitVbFOne\,\% macro F1 and \wpSplitVbAcc\,\% accuracy, after about \wpSplitVbMsgs{} sequential messages and \wpSplitVbKiB\,KiB per training sample. Split learning from scratch or ImageNet ResNet-18 and FedOnce stay below it (\wpSplitRinFOne{} to \wpNatFOne\,\%). FedOnce-FM with CLIP-L features, 4\,KiB per sample, reaches \wpClipLFOne\,\% macro F1, \wpClipLDFOne{} points more than the recipe ($[\wpClipLDFOneLo,\wpClipLDFOneHi]$ under the site bootstrap): non-inferior on the primary metric by the criterion set before the runs (margin 2 points). Once training variance is included, this is no longer established: the upload leads on four folds of five, but the fold-level interval is $[\flWsClipVbLo,\flWsClipVbHi]$ (fold level). It is not shown non-inferior on accuracy either ($\wpClipLDAcc$ points, $[\wpClipLDAccLo,\wpClipLDAccHi]$, margin 1 point). The best single party, chosen on validation data (the Sentinel-2 revisits in four folds of five), already reaches \wpBestSingleFOne\,\%: with frozen CLIP-L features, the SPOT party adds little. Logit heads bring no established gain over FedOnce-FM (\wpLogitsFOne\,\%, a paired difference of \wpLogitsVsUpFOne{} points, $[\wpLogitsVsUpFOneLo,\wpLogitsVsUpFOneHi]$); a 2\,KiB compressed upload scores close (\wpNestedTwokFOne\,\%), and 64 bytes cost about two points (\wpNestedFOne\,\%). Split learning that adapts CLIP-B with LoRA reaches \wpLoraFOne\,\% (\wpLoraAcc\,\% accuracy) after about \wpLoraMsgs{} sequential messages and \wpLoraKiB\,KiB per training sample: above FedOnce-FM with CLIP-B features (\wpClipBFOne\,\%), but $\wpLoraVsUpFOne$ macro-F1 points from FedOnce-FM with CLIP-L features ($[\wpLoraVsUpFOneLo,\wpLoraVsUpFOneHi]$). Adapting CLIP-L itself reaches \wpLoraLFOne\,\% (\wpLoraLAcc\,\% accuracy), level with FedOnce-FM with its frozen features ($+\wpLoraLVsUpFOne$ macro-F1 points, $[\wpLoraLVsUpFOneLo,\wpLoraLVsUpFOneHi]$); at the fold level, the interval, $[\flWsLoraLUpLo,\flWsLoraLUpHi]$, is too wide to rule out a gain or a loss of several points. Here its validation loss is lowest at epoch 5 or 6 on every fold, so the recipe does not stop early on this benchmark. Under the matched frozen-augmented split control (Table~\ref{tab:faug}), frozen bottoms sit slightly below FedOnce-FM ($\scFaugWsBVsUpAcc$ accuracy points for CLIP-B, $\scFaugWsLVsUpAcc$ for CLIP-L), so LoRA adds $\scFaugWsBLoraDeltaAcc$ (fold-level $p\scFaugWsBLoraNbPOp$) and $\scFaugWsLLoraDeltaAcc$ ($p\scFaugWsLLoraNbPOp$) accuracy points over the augmented frozen baseline; in macro F1, both site-bootstrap intervals include zero ($\scFaugWsBLoraDeltaFOne$ $\scFaugWsBLoraFOneCi$ and $\scFaugWsLLoraDeltaFOne$ $\scFaugWsLLoraFOneCi$).

\paragraph{MILK10k.}
Split learning that adapts DINOv2-B with LoRA reaches \frMilkBest\,\% macro F1, the best score, against \frMilkBestOneShot\,\% for the best frozen single-encoder upload and \frMilkBestNonFound\,\% for split learning from ImageNet ResNet-18. Interaction with frozen features does not close the gap: logit heads reach \frMilkLogitBest\,\% after \frMilkLogitBestRounds{} messages, above FedOnce-FM with the same DINOv2-g features with a concatenation head (\mkLogitSameEncUpload\,\%) but below the best frozen upload. Nor does local adaptation in a few rounds: in \rdLastRounds{} rounds the server sends each party targets for its embeddings, which the party regresses with LoRA before uploading again, and the DINOv2-B upload moves from \rdZeroFOne{} to \rdLastFOne\,\% (App.~\ref{app:milk}). Our four-round protocol thus does not recover the LoRA gain, which split learning reaches after \milkRdSplitMsgs{} sequential messages (\rdSplitFOne\,\% in this experiment's re-run of the same recipe). On folds grouped by age, sex and skin tone, the ordering is unchanged: FedOnce-FM with DINOv2-g features (three parties with the metadata, concatenation head: the configuration run on both fold sets) reaches \mdHeadGFOne\,\% macro F1 (\mdHeadGLesFOne\,\% on lesion folds), split learning from ImageNet ResNet-18 \mdSplitRinFOne\,\% (\mdSplitRinLesFOne\,\%) and from scratch \mdSplitRFOne\,\% (\mdSplitRLesFOne\,\%), and LoRA split learning \mdSplitFOne\,\% (\mdSplitLesFOne\,\%). Every method scores higher on these folds than on the lesion folds, so they are not a harder test: they check that the ordering does not depend on how lesions are split, not that the lesions of one patient stay on one side.

\subsection{VertiBench, official split: compression and interaction}\label{sec:frontier-vb}\phantomsection\label{sec:exp-main}
\paragraph{Compression: a few bytes reach SplitNN's mean accuracy.}
Without compression, FedOnce-FM with CLIP-L features, computed from the RGB bands only, reaches \vbClipAcc\,\% with 32\,KiB per sample, against \reproAcc\,\% for the reproduced SplitNN, which uses all 13 bands and exchanges 1.56\,MiB. Each party can shrink its upload with its own PCA: with DINOv2-g, \frVbReachSplitNNFoundBytes{} per sample reach a mean accuracy comparable to SplitNN's, and \selTwokBytes{} reach \selTwokAcc\,\%, beyond which more bytes buy little (App.~\ref{app:pca}). Frozen ImageNet ResNet-50 features compressed the same way reach SplitNN's mean with \frVbReachSplitNNResnetBytes{}, but the foundation encoder is better at every budget (at \frVbBestNonFoundBytes, \frVbPcaGTwoKiB{} against \frVbResnetTwoKiB\,\%): the encoder, not the compression, makes the difference. Training the encoders does not close the gap: our split-learning recipe reaches SplitNN's mean only from ImageNet weights (\splitPTAcc\,\%), and FedOnce's self-supervised encoders reach \natAcc{} to \sslAllAcc\,\%.

\paragraph{How sure are these gains?}
Table~\ref{tab:summary} compares means over seeds. To test a difference on the same test images, we average each method's predictions over three seeds and pair them (App.~\ref{app:audit}): CLIP-L then leads SplitNN by $\pairSnClipDiff$ points ($[\pairSnClipLo,\pairSnClipHi]$). Among the \holmN{} such comparisons against SplitNN (FedOnce-FM heads, logit heads and foundation split learning; App.~\ref{app:audit}), the intervals exclude zero for all but DINOv2-g's FedOnce-FM head and frozen CLIP-B split learning. Averaging predictions over seeds favours unstable methods: it raises LoRA split learning by \ensGainLora{} points over its mean seed, SplitNN by \ensGainSn{} and the CLIP-B upload head by \ensGainClipB. Seed by seed, LoRA split learning leads SplitNN by $\seedPairLoraSnMin$ to $+\seedPairLoraSnMax$ points (mean $+\seedPairLoraSnMean$), so its lead rests partly on the ensemble.

\paragraph{More interaction brings no significant gain here.}
Logit heads keep the features at the parties: each party trains a small MLP to the 4 class logits, and the server adds them. With CLIP-L, DINOv2-g and CLIP-B (purple diamonds), they reach \lgClipAcc, \lgGAcc{} and \lgClipBAcc\,\%: as accurate as one uncompressed upload, less than the \selTwokBytes{} one, after \frVbLogitRoundsMin{} to \frVbLogitRoundsMax{} sequential messages; their interest is what the server sees (Sec.~\ref{sec:server}). Split learning that adapts CLIP-B bottoms with LoRA averages \vbSplitLoraAcc\,\% over \vbSplitLoraN{} seeds, from \seedLoraMin{} to \seedLoraMax\,\% (one seed collapses), against \vbSplitFrozenAcc\,\% for the same recipe with frozen bottoms. That frozen run uses the same features as the FedOnce-FM CLIP-B head (\vbClipBAcc\,\%), so its deficit comes from the training recipe (augmented images, schedule); LoRA recovers it more than it adds to the head. Seed by seed, LoRA split learning differs from the FedOnce-FM CLIP-B head by $\seedPairLoraClipBMin$ to $+\seedPairLoraClipBMax$ points (mean $\seedPairLoraClipBMean$); the three-seed ensembles differ by $\pairLoraHeadDiff$ points ($[\pairLoraHeadLo,\pairLoraHeadHi]$), an interval that includes zero. It exchanges \vbSplitLoraUp{} per sample over 10 synchronised epochs instead of one 24\,KiB upload.

\subsection{MILK10k: FedOnce-FM, logit heads, adaptation}\label{sec:frontier-milk}\phantomsection\label{sec:exp-freeze}
\paragraph{FedOnce-FM.}
Uncompressed DINOv2-g features give \frMilkLogitBestRef\,\% macro F1 with one MLP on the concatenated features, \mfGLate\,\% with late fusion (Sec.~\ref{sec:setup}), and \frMilkBestOneShot\,\% when each party also averages the features of 8 rotations and flips of its photograph, for \frMilkBestOneShotBytes{} per sample: our best FedOnce-FM point with one encoder per party (DINOv2-g and MONET features side by side reach \mfGMLate\,\% with late fusion, App.~\ref{app:milk}). Compressed, the concatenated MLP reaches \frMilkKnee\,\% with \frMilkKneeBytes, the knee of its compression curve. A \frMilkBeatNonFoundBytes{} DINOv2-B upload (\frMilkBeatNonFound\,\%) already beats the best point without a foundation encoder, split learning from ImageNet ResNet-18 (\frMilkBestNonFound\,\% at \frMilkBestNonFoundBytes).

\paragraph{Logit heads.}
For \frMilkLogitNAboveRef{} of the \frMilkLogitN{} encoders, logit heads match or beat the MLP on concatenated features, but stay below the best FedOnce-FM point (DINOv2-g: \frMilkLogitBest\,\% after \frMilkLogitBestRounds{} sequential messages).

\paragraph{Adaptation is the accuracy end.}
Split learning that adapts DINOv2-B with LoRA reaches the best score, \frMilkBest\,\% at \frMilkBestBytes{}, ahead of the best single-encoder FedOnce-FM point on all \fzLoraOverBestWins{} folds, by $\fzLoraOverBest\pm\fzLoraOverBestSd$ points. This spread understates the uncertainty: the five runs share three quarters of the lesions they train and validate on, and lesions of one patient can fall on both sides of a fold, since MILK10k has no patient identifiers. The corrected resampled $t$-test~\cite{nadeau2003inference} gives $p=\fzLoraOverBestNBp$ (95\,\% interval $[\fzLoraOverBestNBLo,\fzLoraOverBestNBHi]$). The gain is consistent across folds, and LoRA split learning also ranks first on the demographic folds, but the gain over DINOv2-g frozen is not established at the 5\,\% level. Adaptation and federation both contribute (Table~\ref{tab:milkfour}, App.~\ref{app:milk}). With one encoder, DINOv2-B, they add up: the clinical party adds \rdSecondFrozen{} points to FedOnce-FM on the dermoscopic party (\rdFrozenDermB{} to \fzViewsB\,\%) and \rdSplitDermOnlyGap{} to LoRA split learning (\rdSplitDermOnlyFOne{} to \rdSplitFOne\,\%; \rdSplitDermOnlyWins{} of 5 folds, $p=\rdSplitDermOnlyGapP$), while adapting the encoder adds \rdAdaptOne{} points with one party and \rdAdaptTwo{} with two. Split learning with the dermoscopic party alone thus already exceeds the best frozen two-party upload, by \rdSplitDermOnlyOverBest{} points (\rdSplitDermOnlyOverBestWins{} of 5 folds, $p=\rdSplitDermOnlyOverBestP$). Against FedOnce-FM with late fusion and the same backbone, LoRA gains \fzGapViewsCb{} points with CLIP-B and \fzGapViewsB{} with DINOv2-B (\rdAdaptTwo{} in the re-run of Table~\ref{tab:milkfour}; App.~\ref{app:milk} lists the runs of this recipe). Full fine-tuning does no better, and the gain over frozen bottoms depends on the training recipe (App.~\ref{app:milk}). The price is that every party must backpropagate through its encoder and stay online for the whole training. The metadata party (C) is studied in App.~\ref{app:milk}; the comparisons above use the two image parties. Why adaptation helps on dermatology images and not on Sentinel-2 composites is open; that dermoscopy is further from web-scale pre-training data is a hypothesis. Domain encoders do not close the gap: SSL4EO-S12 stays below CLIP-L on VertiBench, and BiomedCLIP and MONET below DINOv2-g on MILK10k (App.~\ref{app:vb} and~\ref{app:milk}).

\paragraph{Local unsupervised adaptation.}
To test whether parties need labels from the server to adapt a foundation encoder on dermatology, each party adapts its own DINOv2-B encoder locally with SimCLR~\cite{chen2020simclr} (LoRA rank 16, no labels, no server interaction) before uploading features once (Table~\ref{tab:milkssl}, App.~\ref{app:sc1}). Under an inductive split (training-fold images only), our primary anchored variant reaches \scSslAnchFOne\,\%$\pm$\scSslAnchFOneSd\,\% macro F1 ($\scSslAnchVsFrz$ vs.\ frozen 8-view late fusion, \scSslAnchVsFrzWins/5 folds, $p\scSslAnchVsFrzPOp$; $\scSslAnchVsLora$ vs.\ LoRA split learning, $p\scSslAnchVsLoraPOp$), and adding unlabelled test images (transductive) gives \scSslTransFOne\,\% ($\scSslTransVsFrz$ vs.\ frozen, $p\scSslTransVsFrzPOp$). The unanchored ablation (plain SimCLR, 8-view late fusion) reaches \scSslPlainFOne\,\%$\pm$\scSslPlainFOneSd\,\% macro F1 (\scSslPlainAcc\,\% accuracy, \scSslPlainAuc\,\% AUC): $\scSslPlainVsFrz$ points above frozen DINOv2-B (\scSslFrzRefFOne\,\%, \scSslPlainVsFrzWins/5 folds, $p\scSslPlainVsFrzPOp$), and $\scSslPlainVsLora$ points vs.\ supervised LoRA split learning (\scSslLoraRefFOne\,\%, 95\,\% CI $\scSslPlainVsLoraCi$, \scSslPlainVsLoraWins/5 folds, $p\scSslPlainVsLoraPOp$). These numbers are for the first adaptation seed. Over \krSslSeeds{} adaptation seeds (seed standard deviation \krPlainSeedSd{} points), the unanchored variant reaches \krPlainFOne\,\%, $\krMkPlainLora$ points from LoRA split learning averaged over its two runs (\krLoraFOne\,\%; $[\krMkPlainLoraLo,\krMkPlainLoraHi]$, Table~\ref{tab:keyresults}), and \krPlainFixedFOne\,\% with late fusion at the fixed weight 0.5 of the frozen points of Fig.~\ref{fig:frontier}, where it is plotted. Even with one view, plain SimCLR gains $\scSslPlainOneViewVsFrz$ points over frozen 8-view late fusion ($p\scSslPlainOneViewVsFrzPOp$); anchoring yields a lower mean F1 than plain SimCLR.

\paragraph{Communication-efficient interactive baselines (exploratory).}
To measure how much local updates (FedBCD~\cite{liu2022fedbcd} with proximal damping, denoted FedPBCD) or activation/gradient compression (C-VFL~\cite{castiglia2022cvfl} on frozen bottlenecks with shared labels, and C-Split without label sharing) lower interactive traffic, Table~\ref{tab:commvfl} (App.~\ref{app:sc1}) compares them on MILK10k LoRA DINOv2-B and on frozen bottlenecks across four configurations on three benchmarks (not plotted in Fig.~\ref{fig:frontier}). On MILK10k LoRA (accounting includes validation passes, hence \scCommMlSpKiB\,KiB/sample for SplitNN), FedPBCD ($Q{=}2$, $\mu{=}0.1$) nearly halves messages (\scCommMlSpMsgs{} to \scCommMlPbTwoMsgs) and trims traffic (\scCommMlSpKiB{} to \scCommMlPbTwoKiB\,KiB/sample) at \scCommMlPbTwoFOne\,\% macro F1 ($\scCommMlPbTwoVsUp$ over frozen DINOv2-B, $p\scCommMlPbTwoVsUpPOp$; $\scCommMlPbTwoVsSp$ vs.\ SplitNN, $p\scCommMlPbTwoVsSpPOp$). Bidirectional 4-bit compression (C-Split q4 bi., $Q{=}1$) cuts traffic $\scCommMlBiRatio\times$ (\scCommMlCqBiKiB\,KiB/sample) at \scCommMlCqBiFOne\,\% macro F1 ($\scCommMlCqBiVsSp$ vs.\ SplitNN). Pushing to $Q{=}5$ lowers macro F1 sharply (\scCommMlPbFiveFOne\,\% for FedPBCD, \scCommMlCqBiFiveFOne\,\% for C-Split q4 bi.\ at \scCommMlCqBiFiveKiB\,KiB/sample). On the frozen MILK10k DINOv2-g bottleneck, $Q{=}5$ with 4-bit compression cuts traffic about $\scCommFrMilkGRatio\times$ (\scCommFrMilkGBiFiveFOne\,\% vs.\ \scCommFrMilkGSpFOne\,\% macro F1; Table~\ref{tab:commvfl}). The proximal weight $\mu$ was chosen on the validation data of fold~0, whose lesions are the test data of fold~1, so these runs are exploratory.

\subsection{Messages, party compute and exposure}\label{sec:frontier-other}
On the other axes (Fig.~\ref{fig:frontier-axes}, App.~\ref{app:vb}), every one-upload method sends one sequential message, since all parties upload in parallel, against hundreds for logit heads, \frVbRoundsSplitNN{} (VertiBench) or \frMilkRoundsSplitNN{} (MILK10k) for ResNet split learning, and about a thousand for ViT split learning, which trains for 10 epochs. Party compute is the one axis where foundation encoders are not always cheaper: a DINOv2-g forward pass costs more than training a SplitNN bottom, but smaller encoders beat the best ResNet split learning with far less compute (DINOv2-S on VertiBench, \frVbGflopsMatchAcc\,\% with \frVbGflopsRatio{} times fewer GFLOPs; compressed CLIP-B on MILK10k, \frMilkGflopsMatchAcc\,\% with \frMilkGflopsRatio{} times fewer), and on VertiBench ImageNet ResNets with PCA hold \frVbNParetoGflopsNonFound{} of the \frVbNParetoGflops{} points of the compute envelope. Exposure is described, not ranked (Sec.~\ref{sec:server}): PCA reduces the accuracy cost of DP, and the encrypted ridge, which decrypts no individual feature vector, reaches up to \frVbHeBest\,\% on VertiBench and \frMilkHeBest\,\% on MILK10k.

\FloatBarrier

\section{Reproducibility}\label{app:repro}

This appendix lists the code, data, compute and training details behind every result of the paper.

\paragraph{Code, data and compute.}
All code, configurations, raw result files and the scripts that generate every table, figure and quoted number from them are in the accompanying repository\footnote{\url{https://github.com/xavierxav/Simple-VFL}, directories \texttt{paper\_experiments} and \texttt{paper\_results}.}. All data sets are public and used under their terms; MILK10k is distributed without patient identifiers, and we collected no new data. Each frozen head trains in seconds to minutes on one GPU; the experiments were executed on Google Colab (L4 and A100 GPUs) and Kaggle (T4 GPUs) instances.

\paragraph{Encoders and features.}
All encoders are used through their pooled output token at their native 224\,px input: DINOv2 ViT-S/B/L/g~\cite{oquab2024dinov2}, CLIP ViT-B/16 and ViT-L/14~\cite{radford2021clip}, SigLIP ViT-B/16~\cite{zhai2023siglip}, a supervised ImageNet ResNet-50 and a randomly initialised ViT-B; SSL4EO-S12 ViT-S/16~\cite{wang2023ssl4eo} on all 13 Sentinel-2 bands; BiomedCLIP~\cite{zhang2023biomedclip} and MONET~\cite{kim2024monet} for MILK10k. Satellite images are standardised per band with statistics of the released data (on WorldStrat, estimated on 200 random areas of all folds, without labels) and fed as RGB or as false-colour composites (B8-B4-B3, B12-B8A-B4) to expose the infrared bands to RGB encoders; the SPOT image is encoded at its own pixel count (1050, 518, 266 and 168\,px for 1.5, 3, 6 and 10\,m). Natural images use each model's own normalisation. Features are extracted once in half precision; a party holding several images of an entity (revisits, views) averages their features.

\paragraph{Heads.}
The reference head is a two-layer MLP ($Kd\to1000\to C$, batch normalisation, ReLU; 24.6\,M weights for 16 DINOv2-g parties, 3.1\,M for two). \emph{Late fusion} trains one MLP per party and averages their log-probabilities with a weight $w$ (chosen on the validation fold, or fixed to $\tfrac12$). A \emph{branch} head projects each party to 512 dimensions (linear, LayerNorm, GELU), classifies their concatenation, adds one auxiliary classifier per party (loss weight $\tfrac12$) and, with modality dropout, zeroes one random party in 30\,\% of the training samples. A \emph{pooling} head normalises each party's vector (LayerNorm), averages them over the parties present and applies the MLP; it requires all parties to share an encoder and feature space. A \emph{set} head applies one weight-shared MLP to each of the vectors of a party that holds several images and pools them by attention before the classifier. All reference heads on frozen features use Adam (learning rate $10^{-3}$, batch 512), at most 50 epochs, \texttt{ReduceLROnPlateau} and early stopping on the unweighted validation loss; the best validation checkpoint is tested (Table~\ref{tab:milkreg} checks two other stopping rules). On the imbalanced WorldStrat and MILK10k labels the loss is class-balanced and macro F1 is the primary metric.

\paragraph{Seeds, folds and tests.}
On VertiBench the public split is used as is (3{,}142 training and 785 test samples); 15\,\% of the training samples are held out for validation with the seed, so seeds change the initialisation and the validation subset, not the test set. We report mean\,$\pm$\,sample standard deviation over five seeds (VertiBench, unless noted), three seeds (CIFAR, ModelNet40; five for the protocol of Sun et al.) or five stratified cross-validation folds (WorldStrat, grouped by site; MILK10k, over lesions), where fold $f$ is the test set and fold $f{+}1$ the validation set. On the fixed VertiBench test set, comparisons use paired bootstrap intervals on test predictions from seed-averaged probabilities (App.~\ref{app:audit}); WorldStrat and MILK10k comparisons are paired by fold. On MILK10k, the age imputation and standardisation of the metadata party are computed on all lesions, without labels. The non-inferiority margins of the site-grouped comparisons (1 accuracy point, 2 macro-F1 points on WorldStrat) are set in the analysis scripts of stages 26 and 28, committed before their first result; the repository history records the order (margins in commits 9693461, 7aeedff and ecf3526; first results in ab5675b and bf9b34f). The fold-level tests (Table~\ref{tab:keyresults}) were added afterwards, in response to the training-variance question.

\paragraph{Baselines.}
\emph{VertiBench recipe}: our re-implementation of the published SplitNN configuration (one ResNet-18 per party with a $9\times9$ stride-2 input convolution, MLP aggregation, Adam with learning rate $10^{-5}$, step decay, batch 32, 50 epochs, last epoch tested, 16 bottoms run sequentially) on the 13 bands. \emph{SplitNN, our recipe}: standard ResNet-18 bottoms~\cite{he2016resnet}, from scratch or ImageNet weights, and the same MLP top model as our head (Adam, one-cycle schedule, 40 epochs, batch 64, flips, best validation checkpoint). \emph{FedOnce}~\cite{wu2022fedonce}: every party trains a ResNet-18 on its unlabelled training images (on this official split; on all entities in the same-fold comparisons) with Noise As Targets~\cite{bojanowski2017nat} (64-d targets, Hungarian re-assignment every 3 epochs, 100 epochs) or SimCLR~\cite{chen2020simclr} and uploads its output once; each party's encoder is pre-trained once and the five seeds re-train the head only, so the standard deviation of these rows is conditional on that pre-training. \emph{Same-backbone split learning}: frozen and LoRA-adapted CLIP ViT-B/16 bottoms on VertiBench; frozen, LoRA-adapted and (for DINOv2) fully fine-tuned CLIP ViT-B/16 and DINOv2 ViT-B/14 bottoms on MILK10k, with ResNet-18 baselines from scratch and from ImageNet weights. LoRA~\cite{hu2022lora} uses rank 16 (scaling 1, no dropout) on the attention query and value projections of every block. The ViT runs use the top model of our head (Linear--BatchNorm--ReLU--Linear, 1{,}000 hidden units, on the concatenated embeddings), AdamW (weight decay $10^{-4}$) with a one-cycle schedule (15\,\% warm-up), peak learning rates $5\cdot10^{-4}$ for LoRA, $2\cdot10^{-5}$ for full fine-tuning and $10^{-3}$ for the top, 10 epochs, flips and random resized crops, the checkpoint with the lowest validation loss, and a class-balanced loss on MILK10k and WorldStrat; batches of 64 entities (32 on VertiBench), at 224\,px. On VertiBench's site-grouped folds, the 16 CLIP-L bottoms share one copy of the frozen weights, each with its own LoRA factors, and recompute their activations in chunks during the backward pass, which leaves the gradients unchanged (checked against plain backpropagation). There, the validation loss of the CLIP-L LoRA runs was lowest within the first three epochs on every fold, so we ran one other recipe, with a peak LoRA rate of $10^{-4}$ and 5 epochs, everything else unchanged; its validation loss is still lowest at the first or second epoch. Both are reported; no other rate was tried. These baselines follow published or standard recipes without extensive hyper-parameter search.

\end{document}